\documentclass[a4paper,fleqn]{cas-sc}

\usepackage[authoryear]{natbib}

\usepackage{amsthm}
\usepackage{mathtools}
\usepackage{nicefrac}
\usepackage[expansion=false]{microtype}
\graphicspath{{figures/phase1b/}}
\usepackage{subcaption}
\usepackage{cleveref}
\usepackage{enumitem}
\usepackage{algorithm}
\usepackage{algorithmic}

\newtheorem{proposition}{Proposition}
\newtheorem{corollary}{Corollary}

\newtheorem{definition}{Definition}
\newtheorem{remark}{Remark}

\newcommand{\PF}{P_{\mathrm{F}}}
\newcommand{\PB}{P_{\mathrm{B}}}
\newcommand{\traj}{\tau}
\newcommand{\Rew}{R}
\newcommand{\Zpart}{Z}
\newcommand{\Aset}{\mathcal{A}}
\newcommand{\Sset}{\mathcal{S}}
\newcommand{\Rset}{\mathcal{R}}

\newcommand{\revtwo}[1]{\textcolor{black}{#1}} 

\usepackage{tikz}
\usetikzlibrary{arrows.meta, positioning, calc}
\usepackage{pgfplots}
\pgfplotsset{compat=1.18}

\begin{document}

\shorttitle{Route Choice as Generative Modeling}
\shortauthors{Choi}

\title[mode=title]{Route Choice as Generative Modeling: On the Equivalence and Generalization of Logit Route Choice via Generative Flow Networks}

\author[1]{Seongjin Choi}[orcid=0000-0001-7140-537X]
\ead{chois@umn.edu}
\credit{Conceptualization, Methodology, Software, Validation, Formal Analysis, Writing - Original Draft}

\address[1]{Department of Civil, Environmental, and Geo-Engineering, University of Minnesota, 500 Pillsbury Dr. SE, Minneapolis, MN 55455, USA}


\begin{abstract}
We show that Generative Flow Networks (GFlowNets) recover the exact logit route choice distribution under link-additive costs and the Boltzmann reward $\Rew(\traj) = \exp(-\theta \cdot C_\traj)$. By combining the established GFlowNet-MaxEnt RL equivalence with the known MaxEnt RL-Recursive Logit connection, we consolidate a three-way equivalence linking generative modeling, reinforcement learning, and transportation science. Each GFlowNet training objective maps to a classical traffic assignment counterpart at matched mathematical granularity: Flow Matching to flow conservation, Detailed Balance to Dial's STOCH, Trajectory Balance to path-based logit loading. Beyond the additive case, GFlowNet supports non-additive reward functions that capture route-level features. Eight controlled experiments validate the theoretical findings and applicability of GFlowNet for route choice modeling.
\end{abstract}



\maketitle

\section{Introduction}\label{sec:introduction}

How do travelers choose routes through an urban road network? This question is foundational to transportation science. The answer determines traffic flow patterns, guides infrastructure investment, and shapes the travel demand models used in every metropolitan planning organization worldwide. For nearly five decades, the dominant answer has been the logit route choice model \citep{daganzo1977stochastic, sheffi1985urban}: travelers choose routes with probability proportional to $\exp(-\theta \cdot C_r)$, where $C_r$ is the route cost and $\theta$ governs the degree of randomness. This model, the stochastic network loading step within the broader Stochastic User Equilibrium (SUE) framework, implemented computationally through Dial's STOCH algorithm \citep{dial1971probabilistic} or the Recursive Logit framework \citep{fosgerau2013link}, remains the workhorse of traffic assignment.
Yet it carries well-known limitations: the restriction to additive and parametric cost functions, susceptibility to the overlapping-routes problem \citep{cascetta1996modified, benakiva1999discrete}, and the inability to condition on rich contextual features beyond the OD pair.

In a separate and largely independent development, the machine learning community has introduced Generative Flow Networks (GFlowNets) \citep{bengio2021flow, bengio2023gflownet}, generative models that construct discrete, compositional objects by sampling from a directed acyclic graph (DAG) with probability proportional to a reward function: $P(\traj) \propto \Rew(\traj)$. GFlowNets have found application in molecular design \citep{jain2022biological}, Bayesian structure learning \citep{deleu2022bayesian}, and combinatorial optimization (\citealp{zhang2023let}; \citealp{zhang2025agfn}), but have not previously been connected to the transportation science literature.

This paper establishes that these two lines of research study the same mathematical object. 
We show that logit route choice is a special case of GFlowNet, a result that follows directly from the GFlowNet sampling property.
We consolidate a three-way equivalence linking GFlowNet, entropy-regularized RL, and Recursive Logit by chaining two established results \citep{tiapkin2024gflownet, zimmermann2020tutorial}. Our central theoretical contribution is the objective-by-objective structural correspondence between GFlowNet training losses and classical stochastic network loading methods (Proposition~\ref{prop:objective_map}). 
The containment is strict: non-additive route-level rewards place GFlowNet outside the additive-cost logit family, though the logit functional form itself is retained. Contextual conditioning adds no representational power but amortizes a family of context-specific models in one network. 
We validate these results through eight controlled experiments, from the Braess network to the Sioux Falls benchmark, achieving numerically exact distributional recovery. This equivalence also provides theoretical grounding for generative trajectory modeling \citep{choi2021trajgail, wang2026trajgptr}, showing that reward-proportional generation \emph{recovers} the classical route choice distribution rather than approximating it.

The motivation for bringing GFlowNet to route choice is not that classical loading is inefficient. Under link-additive costs with known parameters on a fixed network, Dial's STOCH is exact and training-free, and no learned sampler can improve on it. The motivation is that three situations arising routinely in practice fall outside those premises. First, the cost function is rarely known and must instead be estimated from observed trajectories, so that estimation and network loading become two stages whose errors compound. Second, empirically important route attributes are not link-additive. Travel-time reliability is the standard case: the standard deviation of a route's travel time is not the sum of its links' standard deviations \citep{jackson1982value, carrion2012value}, so in general no single per-link cost vector reproduces a reliability-based route distribution (Corollary~\ref{cor:sf_infeasibility} certifies this for the Sioux Falls targets). Third, route choice varies with driver type, time of day, and prevailing conditions, and a classical loading must be re-solved from scratch for every such context. GFlowNet meets all three within one framework, because its reward is specified on the complete route rather than on individual links and its policy can be conditioned on context: learned and non-additive costs enter without changing the generation process, and a single trained model amortizes over many loadings. 

We summarize our contributions as follows:
\begin{enumerate}
    \item We establish an \textbf{objective-by-objective structural correspondence} between GFlowNet training losses and classical stochastic network loading methods (Flow Matching $\leftrightarrow$ node-level flow conservation, Detailed Balance $\leftrightarrow$ Dial's STOCH \citep{dial1971probabilistic}, and Trajectory Balance $\leftrightarrow$ path-based logit loading \citep{fisk1980developments, bekhor2005path}). The correspondences hold at matched granularities (node, edge, and path level), although the optimization procedures differ (Proposition~\ref{prop:objective_map}). 

    \item We present the \textbf{first application of GFlowNet to behavioral route choice modeling} and validate it in controlled experiments on the Braess network, grid networks up to $25 \times 25$ ($3.2 \times 10^{13}$ routes), and the Sioux Falls benchmark. The experiments cover exact recovery of the logit route choice distribution, the fixed point reached under each training objective, non-additive rewards, contextual conditioning across driver types, and a data-driven pipeline from observed trajectories to recovered route choice distributions via inverse reinforcement learning.

    \item We \textbf{consolidate the equivalences that anchor this bridge}. Under the Boltzmann reward $R(\tau) = \exp(-\theta \cdot C_\tau)$ with link-additive costs, the GFlowNet terminal distribution is exactly the logit route choice distribution (Proposition~\ref{thm:sue_gflownet}). Chaining the GFlowNet-MaxEnt RL equivalence of \citet{tiapkin2024gflownet} with the MaxEnt RL-Recursive Logit connection \citep{fosgerau2013link, zimmermann2020tutorial} yields a three-way equivalence, which we state in route-choice terms (Corollary~\ref{thm:threeway}). Beyond formal consolidation, the equivalence is an interpretive bridge, identifying the route choice models that recent deep generative trajectory methods implicitly estimate and helping explain their empirical success.

    \item We show that GFlowNet's framework \textbf{strictly contains the additive-cost logit family} at the distributional level (Proposition~\ref{thm:strict}). Non-additive rewards (turn penalties, road-class diversity penalties, travel-time reliability) produce distributions outside this family, which we validate under controlled conditions where exact target distributions are computable, and contextual conditioning amortizes a family of context-specific models in one network. 
    
\end{enumerate}

\paragraph{Scope and assumptions.}
Our theoretical results (Proposition~\ref{thm:sue_gflownet}, Corollary~\ref{thm:threeway}, Proposition~\ref{prop:objective_map}) hold on any finite DAG with positive terminal rewards.
Empirically, we validate on networks where exact analytical solutions are computable: the Braess network, grid DAGs up to $20 \times 20$ ($3.5 \times 10^{10}$ routes), extended to $25 \times 25$ ($3.2 \times 10^{13}$ routes) in the scaling study of Experiment~2d, where a residual test stands in for the exact divergence as the convergence check, and the 24-node Sioux Falls benchmark with BPR costs.
All eight experiments assume static (non-congested) link costs and enforce acyclicity via Dial's reasonable link restriction, addressing the \emph{stochastic network loading} subproblem: computing route choice probabilities given fixed link costs.
\section{Related Work}\label{sec:related_work}

Our work bridges three largely independent literatures: traffic assignment theory, generative models for urban trajectory data, and Generative Flow Networks. We review each in turn, organized from the most established to the most recent, and highlight the gap that our framework fills.

\subsection{Traffic Assignment and Route Choice}\label{sec:rw_dta}

The logit route choice model \citep{daganzo1977stochastic} inherits the Independence of Irrelevant Alternatives (IIA) property, systematically inflating the probability of overlapping routes.
IIA corrections (C-logit \citep{cascetta1996modified}, Path-Size Logit \citep{benakiva1999discrete, frejinger2009sampling}, subnetwork models \citep{frejinger2007capturing}, nested Recursive Logit \citep{mai2015nested}) address this through additive utility corrections or nesting structures.
Mixed logit \citep{mcfadden2000mixed} resolves IIA more fundamentally via taste heterogeneity and can approximate any RUM, but requires specifying the mixing distribution a priori and simulation-based estimation.
All of these approaches address IIA through \emph{model specification}.
Our analysis (\cref{sec:theory}) offers a complementary perspective: by learning non-additive reward functions, GFlowNet produces distributions outside the additive-cost logit family without explicitly specifying the correction form.
We note that non-additive Boltzmann rewards still yield a logit-form distribution (and therefore retain IIA); the departure is from the \emph{additive-cost parameterization}, not from the logit functional form.

The following table classifies each extension of the logit route choice model by whether GFlowNet resolves the underlying limitation at the representation level, addresses it through a different mechanism, or does not resolve it.

\begingroup
\medskip
\small
\noindent
\begin{tabular}{@{}p{0.3\linewidth}p{0.18\linewidth}p{0.45\linewidth}@{}}
\toprule
\textbf{Extension} & \textbf{Limitation it targets} & \textbf{Verdict relative to GFlowNet} \\
\midrule
Path-Size Logit / C-logit \newline \citep{cascetta1996modified, benakiva1999discrete} & Route overlap under additive costs & \emph{Subsumed at the representation level}: the correction terms are route-level (non-additive) utilities, hence special cases of Proposition~\ref{thm:sue_gflownet}'s reward class. IIA itself is \emph{not} resolved: any Boltzmann reward retains the logit form. \\
\addlinespace
Mixed Logit - observed heterogeneity \newline \citep{mcfadden2000mixed} & Systematic taste variation with observed covariates & \emph{Addressed via a different mechanism}: contextual conditioning amortizes context-specific logit models in a single network (Experiment~8, \Cref{sec:exp_context}). \\
\addlinespace
Mixed Logit - latent taste mixing  \newline
\citep{mcfadden2000mixed} & Unobserved taste heterogeneity, approximating any RUM & \emph{Not resolved}: a converged GFlowNet with a fixed reward yields a single logit-form distribution, not a mixture over latent tastes. Our framework has no counterpart to the mixing distribution or the approximate-any-RUM property. \\
\addlinespace
State-augmented Recursive Logit \newline
\citep{fosgerau2013link} & Non-additive costs via explicit state expansion & \emph{Representationally equivalent}: both realize non-additive targets on an augmented state space. GFlowNet's advantage is computational (amortized neural function approximation vs.\ manual, combinatorially growing state design), not representational (Experiment~2b, \Cref{sec:exp_4b}). \\
\bottomrule
\end{tabular}
\medskip
\endgroup

\paragraph{Link-based models.}
The Recursive Logit model \citep{fosgerau2013link} eliminates path enumeration by decomposing route choice into sequential link decisions governed by a Bellman-type value function, but it retains the Markov property and restricts utility to parametric forms. The Markov-chain representation of logit loading itself is classical: \citet{akamatsu1996cyclic} characterized stochastic assignment as a Markov process, and \citet{baillon2008markovian} formulated the Markovian traffic equilibrium. In a parallel development, \citet{ziebart2008maximum} proposed Maximum Entropy IRL for route prediction, yielding a Boltzmann distribution $P(\traj) \propto \exp(\boldsymbol{\theta}^\top \mathbf{f}(\traj))$ over trajectories, but computing the intractable partition function and generating diverse samples remain open challenges. While \citet{koch2021limitations} connected Recursive Logit with IRL for bicycle route choice, no prior work has linked either framework to GFlowNet.

\paragraph{Route completion and trajectory inference.}
A closely related problem is reconstructing complete routes from sparse or partial observations, e.g., low-frequency GPS traces that capture only a subset of traversed links. Hidden Markov Model (HMM)-based map matching \citep{newson2009hidden} formulates this as a most-likely-state-sequence problem on the road network, using the Viterbi algorithm to find the single best-matching path. Extensions to sparse data include the path inference filter \citep{hunter2014path}, which combines a routing model with Bayesian filtering to infer paths from temporally distant observations, and shortest-path interpolation methods \citep{rahmani2013path} that bridge gaps between observed points using network-constrained shortest paths. More recent work applies sequence-to-sequence Transformers to path inference from sparse trajectories \citep{qiu2024routesformer}. A common limitation across these approaches is that they seek a single most-likely completion (or a small $k$-best set), rather than a distribution over plausible completions. GFlowNet's reward-proportional sampling offers a natural alternative: given partial observations of a trajectory, it can in principle sample diverse completions with probability proportional to reward, naturally providing distributional uncertainty over the unobserved segments.

\subsection{Trajectory Generation}\label{sec:rw_trajgen}

Generative trajectory modeling has progressed through several paradigmatic shifts, each addressing limitations of prior approaches while introducing new ones. 
%
%
The earliest approaches use first-order Markov chains \citep{korolyuk1975semi} that estimate link-to-link transition probabilities from observed data. While computationally simple and topologically valid, the memoryless property precludes conditioning on origin-destination (OD) pairs or contextual features, producing high distributional divergence on real-world datasets \citep{wang2026trajgptr}. Recurrent neural networks trained on link sequences capture longer histories when predicting a vehicle's future path on an urban road network \citep{choi2018network, choi2019attention}, but they address prediction rather than the generation of route distributions. Deep generative models were introduced to overcome this limitation \citep[see][for more details]{choi2025gentle}, but each framework brings a structural mismatch with the discrete, graph-constrained nature of road network trajectories. TrajGAIL \citep{choi2021trajgail} formulated the problem as generative adversarial imitation learning, capturing richer sequential structure and projected cumulative returns but suffering from adversarial training instability and mode collapse. TrajVAE \citep{chen2021trajvae} encodes trajectories into a continuous Gaussian latent space; the Kullback-Leibler regularization encourages mode-covering behavior at the cost of blurry outputs that average over modes rather than sharply matching any specific travel pattern. Discrete diffusion models \citep{austin2021d3pm} offer stable training but require many iterative denoising steps and struggle to encode hard topological constraints, producing near-maximum distributional divergence on structured road network data \citep{wang2026trajgptr}. Continuous diffusion approaches \citep{zhu2023difftraj, zhu2024controltraj} generate smoother GPS-level outputs but require post-hoc map matching that distorts the generated distribution, and Diff-RNTraj \citep{wei2024diffrntraj} generates road-segment sequences directly, at the cost of iterative denoising in a continuous embedding of the discrete sequence.

The current state of the art, TrajGPT-R \citep{wang2026trajgptr}, combines a Decision Transformer architecture \citep{chen2021decision} with IQ-Learn-based reward modeling \citep{garg2021iqlearn} and reward-model fine-tuning, achieving the best reported performance on both fidelity and diversity metrics simultaneously. However, the two-phase pipeline, with its separately trained reward model, introduces substantial engineering complexity, the autoregressive generation process suffers from exposure drift over long trajectories (accumulated errors from teacher-forced training), and the framework lacks any connection to the rich theoretical tradition of traffic assignment. None of these methods ties diversity to the fixed point of its training objective, whereas GFlowNet's terminal distribution is reward-proportional by construction at convergence.

Viewed through the equivalences established in this paper, this literature has been estimating route choice models without naming them as such. TrajGAIL \citep{choi2021trajgail} belongs to the generative-adversarial imitation-learning family, which shares the maximum-entropy foundation of the MaxEnt IRL underlying Recursive Logit \citep{ziebart2008maximum, fosgerau2013link, zimmermann2020tutorial}, and autoregressive transformers such as TrajGPT-R \citep{wang2026trajgptr} fit sequential next-link choice policies. Their empirical success is therefore expected, as they estimate route choice models of exactly the kind transportation science has specified and validated for decades. Corollary~\ref{thm:threeway} in \Cref{sec:theory} makes this correspondence precise, and only for GFlowNet is it exact and provable rather than approximate or implicit.

\subsection{Generative Flow Networks}\label{sec:rw_gflownet}

Generative Flow Networks (GFlowNets) learn a stochastic policy to construct discrete compositional objects with probability proportional to a reward function: $P(x) = \Rew(x) / \Zpart$ \citep{bengio2021flow}. Unlike standard reinforcement learning, which maximizes expected reward and collapses to a single mode, GFlowNet samples \emph{diversely} from a target distribution by construction. Several training objectives have been proposed (Flow Matching \citep{bengio2021flow}, Detailed Balance \citep{bengio2023gflownet}, Trajectory Balance \citep{malkin2022trajectory}, and Sub-Trajectory Balance \citep{madan2023learning}), progressing from local to global credit assignment; we review these formally in \Cref{sec:bg_gflownet}.


GFlowNet has been applied to biological sequence and molecular design \citep{jain2022biological, jain2023multiobjective}, Bayesian structure learning \citep{deleu2022bayesian}, and combinatorial optimization on graphs \citep{zhang2023let}. In the routing domain, several recent works apply GFlowNet to vehicle routing problem (VRP) \emph{optimization}: AGFN \citep{zhang2025agfn} uses adversarial training, GFACS \citep{kim2024gfacs} combines GFlowNet with ant colony optimization, and Hybrid-Balance \citep{zhang2025hybrid} merges TB and DB losses.

\subsection{Positioning}\label{sec:rw_positioning}

Our work bridges these three literatures by applying GFlowNet to behavioral route choice modeling for the first time. We distinguish our contribution from GFlowNet-based combinatorial optimization \citep{zhang2025agfn, kim2024gfacs, zhang2025hybrid}, which seeks minimum-cost solutions given a known objective, whereas we seek to reproduce the diverse route choices of real travelers from observed data. Furthermore, we assemble a three-way equivalence (GFlowNet $\equiv$ MaxEnt RL $\equiv$ Recursive Logit) from results established separately in each community \citep{tiapkin2024gflownet, fosgerau2013link, zimmermann2020tutorial}. To our knowledge, this chain has not previously been drawn end to end or interpreted in traffic assignment terms. This equivalence, formalized in \cref{sec:theory}, reveals that classical logit route choice is a special case of GFlowNet, while GFlowNet strictly generalizes the \emph{additive-cost} logit family by supporting learned reward functions and non-additive route costs, and amortizes context-dependent generation in one network. This claim concerns the cost parameterization, not the resolution of IIA or the subsumption of every logit extension. State-augmented Recursive Logit, Mixed Logit, and path-based loading with non-additive utilities also represent distributions outside the additive-cost family, and the table in \Cref{sec:rw_dta} records, for each, what GFlowNet resolves, what it addresses through a different mechanism, and what it does not resolve.
\section{Background}
\label{sec:background}

We briefly review two foundational frameworks that our method unifies: stochastic traffic assignment from transportation science, and Generative Flow Networks from machine learning.
We establish notation here that carries through Sections~\ref{sec:method} and~\ref{sec:theory}.

\subsection{Traffic Assignment and Route Choice}
\label{sec:bg_dta}

Consider a road network $G = (N, A)$ with node set $N$ and link set $A$.
For an OD pair $w = (o, d)$, let $\mathcal{R}_w$ denote the set of routes on the DAG induced by Dial's reasonable link restriction, and let $C \colon \mathcal{R}_w \to \mathbb{R}$ be a route cost function, with $C_r$ denoting the total cost of route $r$. We place no structural restriction on $C$ at this point. The classical models reviewed below operate under the following assumption, which we invoke explicitly wherever it is used.

\medskip
\noindent\textbf{Assumption~1} (Link-additive route costs)\textbf{.} \emph{There exist link costs $\{c_a\}_{a \in A}$ such that $C_r = \sum_{a \in r} c_a$ for every $r \in \mathcal{R}_w$.}
\medskip

The logit route choice model of Eq.~\eqref{eq:sue}, Dial's STOCH, and the Recursive Logit model are classically stated under Assumption~1, but the GFlowNet framework of \Cref{sec:bg_gflownet} does not require it. We develop this distinction in \Cref{sec:theory}.

\paragraph{Logit route choice.}
Under the logit specification \citep{daganzo1977stochastic, dial1971probabilistic} and Assumption~1, the logit route choice probability is:
\begin{equation}
\label{eq:sue}
P_{\mathrm{logit}}(r \mid w) = \frac{\exp(-\theta \cdot C_r)}{\displaystyle\sum_{r' \in \Rset_w} \exp(-\theta \cdot C_{r'})}, \quad r \in \Rset_w,
\end{equation}
where $\theta > 0$ is a scale parameter (we follow the convention of \citet{boyles2025transportation}; $\theta$ corresponds to the inverse of the dispersion parameter $\mu$ used elsewhere).
\revtwo{The logarithm of the normalizing constant $\Zpart_w = \sum_{r'} \exp(-\theta \cdot C_{r'})$ is the accessibility of OD pair $w$, $A_w = \log \Zpart_w$, also called the expected maximum utility, logsum, or inclusive value \citep{benakiva1999discrete}. It is in utility units, with route utilities $-\theta C_r$ at unit scale. In cost units, $A_w/\theta$ is the negative of the expected minimum perceived route cost \citep{sheffi1985urban}.}
We note the distinction between the logit route choice model (Eq.~\ref{eq:sue}), which computes route probabilities given fixed costs, and the full Stochastic User Equilibrium (SUE), which additionally requires that link costs $c_a = t_a(x_a)$ be consistent with the aggregate flows induced by the route choice probabilities \citep{fisk1980developments, boyles2025transportation}. The former is the \emph{stochastic network loading} subproblem; the latter requires an iterative algorithm such as the Method of Successive Averages. This paper addresses the loading problem exclusively.

\paragraph{Dial's STOCH and Recursive Logit.}
Dial's STOCH \citep{dial1971probabilistic} computes logit route choice flows without path enumeration by restricting flow to reasonable links (guaranteeing a DAG) and loading via a forward-backward pass with Markov splitting at each node.

The Recursive Logit model \citep{fosgerau2013link} reformulates route choice as a sequential decision process:
\begin{equation}
\label{eq:recursive_logit}
V(s) = \log \sum_{a \in \Aset(s)} \exp\!\big(v(s, a) + V(s'_a)\big),
\end{equation}
with link choice probability $P(a \mid s) = \exp(v(s,a) + V(s'_a) - V(s))$.
Both methods are Markov (memoryless at each node) and operate under Assumption~1 with parametric utility specifications.
\citet{fisk1980developments} reformulated the logit assignment problem as entropy-regularized optimization. This is structurally the closest classical counterpart to the GFlowNet objective (\Cref{sec:theory}).

\subsection{Generative Flow Networks}
\label{sec:bg_gflownet}

Generative Flow Networks (GFlowNets) are a class of generative models that construct discrete, compositional objects through a sequence of decisions, sampling each complete object with probability proportional to a given reward function \citep{bengio2021flow, bengio2023gflownet}.
The framework is best understood through a flow analogy: probability mass originates at a single source state and flows through a network of intermediate states to multiple terminal states, with the total flow arriving at each terminal state proportional to its reward, much like water flowing through a river network, where the volume reaching each estuary is determined by a downstream ``attractiveness'' score.
\Cref{fig:gflownet_dag} illustrates the core components.

\begin{figure}[width=.99\linewidth,cols=4,pos=t]
\centering
\begin{subfigure}[b]{0.48\textwidth}
\centering
\begin{tikzpicture}[
    state/.style={circle, draw, thick, minimum size=8mm, font=\small},
    terminal/.style={state, double, fill=blue!8},
    source/.style={state, fill=green!12},
    flow/.style={-{Stealth[length=2.5mm]}, thick},
    label/.style={font=\scriptsize, fill=white, inner sep=1pt},
    scale=0.85
]
    \node[source] (s0) at (0, 0) {$s_0$};
    \node[state] (s1) at (-1.5, -1.4) {$s_1$};
    \node[state] (s2) at (1.5, -1.4) {$s_2$};
    \node[state] (s3) at (-2.2, -2.8) {$s_3$};
    \node[state] (s4) at (0, -2.8) {$s_4$};
    \node[state] (s5) at (2.2, -2.8) {$s_5$};
    \node[terminal] (x1) at (-2.2, -4.2) {$x_1$};
    \node[terminal] (x2) at (0, -4.2) {$x_2$};
    \node[terminal] (x3) at (2.2, -4.2) {$x_3$};
    \draw[flow, blue!70!black] (s0) -- (s1);
    \draw[flow, blue!70!black] (s0) -- (s2);
    \draw[flow, blue!70!black] (s1) -- (s3);
    \draw[flow, blue!70!black] (s1) -- (s4);
    \draw[flow, blue!70!black] (s2) -- (s4);
    \draw[flow, blue!70!black] (s2) -- (s5);
    \draw[flow, blue!70!black] (s3) -- (x1);
    \draw[flow, blue!70!black] (s4) -- (x1);
    \draw[flow, blue!70!black] (s4) -- (x2);
    \draw[flow, blue!70!black] (s5) -- (x2);
    \draw[flow, blue!70!black] (s5) -- (x3);
    \node[above=2mm of s0, font=\small\bfseries, green!50!black] {Source};
    \node[below=2mm of x1, font=\small, blue!70!black] {$\Rew(x_1)$};
    \node[below=2mm of x2, font=\small, blue!70!black] {$\Rew(x_2)$};
    \node[below=2mm of x3, font=\small, blue!70!black] {$\Rew(x_3)$};
\end{tikzpicture}
\caption{Forward policy $\PF(s'|s)$: constructs objects by sampling transitions from source to terminal states. Note that $s_4$ has two parents ($s_1, s_2$), illustrating the DAG (not tree) structure.}
\label{fig:gflownet_forward}
\end{subfigure}
\hfill
\begin{subfigure}[b]{0.48\textwidth}
\centering
\begin{tikzpicture}[
    state/.style={circle, draw, thick, minimum size=8mm, font=\small},
    terminal/.style={state, double, fill=blue!8},
    source/.style={state, fill=green!12},
    bflow/.style={-{Stealth[length=2.5mm]}, thick, dashed},
    label/.style={font=\scriptsize, fill=white, inner sep=1pt},
    scale=0.85
]
    \node[source] (s0) at (0, 0) {$s_0$};
    \node[state] (s1) at (-1.5, -1.4) {$s_1$};
    \node[state] (s2) at (1.5, -1.4) {$s_2$};
    \node[state] (s3) at (-2.2, -2.8) {$s_3$};
    \node[state] (s4) at (0, -2.8) {$s_4$};
    \node[state] (s5) at (2.2, -2.8) {$s_5$};
    \node[terminal] (x1) at (-2.2, -4.2) {$x_1$};
    \node[terminal] (x2) at (0, -4.2) {$x_2$};
    \node[terminal] (x3) at (2.2, -4.2) {$x_3$};
    \draw[bflow, red!70!black] (s1) -- (s0);
    \draw[bflow, red!70!black] (s2) -- (s0);
    \draw[bflow, red!70!black] (s3) -- (s1);
    \draw[bflow, red!70!black] (s4) -- (s1);
    \draw[bflow, red!70!black] (s4) -- (s2);
    \draw[bflow, red!70!black] (s5) -- (s2);
    \draw[bflow, red!70!black] (x1) -- (s3);
    \draw[bflow, red!70!black] (x1) -- (s4);
    \draw[bflow, red!70!black] (x2) -- (s4);
    \draw[bflow, red!70!black] (x2) -- (s5);
    \draw[bflow, red!70!black] (x3) -- (s5);
    \node[above=2mm of s0, font=\small\bfseries, green!50!black] {Source};
    \node[below=2mm of x1, font=\small, red!70!black] {$\Rew(x_1)$};
    \node[below=2mm of x2, font=\small, red!70!black] {$\Rew(x_2)$};
    \node[below=2mm of x3, font=\small, red!70!black] {$\Rew(x_3)$};
\end{tikzpicture}
\caption{Backward policy $\PB(s|s')$: deconstructs objects by tracing from terminal states back to the source. Used in training objectives (DB, TB).}
\label{fig:gflownet_backward}
\end{subfigure}
\caption{\textbf{GFlowNet DAG structure.} Probability mass flows from the source $s_0$ through two layers of intermediate states to the terminal states $\{x_1, x_2, x_3\}$ (double circles). This is a DAG and not a tree: $s_4$ has two parents, and $x_1$ is reachable by more than one path. (a)~The forward policy $\PF(s'|s)$. (b)~The backward policy $\PB(s|s')$.}
\label{fig:gflownet_dag}
\end{figure}

\subsubsection{DAG and state space.}
A GFlowNet operates on a pointed directed acyclic graph (DAG) $\mathcal{G} = (\Sset, \mathcal{E})$, where $\Sset$ is a finite set of states and $\mathcal{E} \subseteq \Sset \times \Sset$ is the set of directed edges representing allowed transitions.
There is a distinguished \emph{initial state} $s_0$ (the source) and a set of \emph{terminal states} $\mathcal{X} \subset \Sset$ (the sinks).
Each state represents a partial construction of the target object; terminal states represent complete objects.
The DAG structure ensures that construction proceeds without cycles, so that every trajectory from $s_0$ to a terminal state has finite length.
In route generation, the DAG structure arises naturally from Dial's reasonable link restriction: each state corresponds to a partially constructed route. Under history augmentation each terminal state is a complete origin-to-destination path. Under the link-compressed construction of \Cref{sec:method:mdp}, distinct routes share terminal states and the generated object is the trajectory (\Cref{sec:method:training}).

\subsubsection{Forward and backward policies.}
As illustrated in \Cref{fig:gflownet_dag}, a GFlowNet employs two policies that operate in opposite directions on the DAG. The forward policy determines the transition probabilities, and at convergence the terminal distribution satisfies $P(x) = \Rew(x)/\Zpart$; the backward policy gives a distribution over parent states and enters the Detailed Balance and Trajectory Balance objectives. In route generation the source is the trip origin, the intermediate states are partially constructed routes, and the terminal states are complete paths.
The \emph{forward policy} $\PF(s' \mid s)$ (\Cref{fig:gflownet_forward}) is a learned stochastic policy that, at each intermediate state $s$, selects the next state $s'$ from the set of children of $s$.
A trajectory $\traj = (s_0, s_1, \ldots, s_T)$ is generated by sequentially sampling from $\PF$, tracing a path from the source $s_0$ to a terminal state $s_T \in \mathcal{X}$.
In our route generation setting, $\PF$ chooses the next road segment at each intersection; it is, in effect, the route choice probability at each decision point.
The \emph{backward policy} $\PB(s \mid s')$ (\Cref{fig:gflownet_backward}) defines a distribution over parents of $s'$, tracing from terminal states back toward the source; it is used during training for credit assignment but plays no role at generation time.

\subsubsection{Flow, reward, and the partition function.}
A \emph{flow function} $F : \mathcal{E} \to \mathbb{R}_{\geq 0}$ assigns a non-negative flow to each edge of the DAG.
The total outgoing flow from the source equals the \emph{partition function}:
\begin{equation}
\label{eq:partition}
\Zpart = \sum_{x \in \mathcal{X}} \Rew(x),
\end{equation}
where $\Rew : \mathcal{X} \to \mathbb{R}_{> 0}$ is a given reward function on terminal states.
At convergence, the forward policy induces a distribution over terminal states that satisfies the fundamental GFlowNet property:
\begin{equation}
\label{eq:gflownet_property}
P(x) = \frac{\Rew(x)}{\Zpart}, \quad \forall\, x \in \mathcal{X}.
\end{equation}
That is, objects are sampled with probability exactly proportional to their reward.
This property is the defining characteristic of GFlowNet and the source of its guaranteed diversity: every terminal state with positive reward receives positive probability mass, with higher-reward objects sampled more frequently.
We note that if $\Rew(x) = \exp(-\theta \cdot C(x))$ for some cost function $C$, then \Cref{eq:gflownet_property} reduces to the Boltzmann (logit) distribution; this is precisely the logit route choice distribution in \Cref{eq:sue}.
We formalize this observation in \Cref{sec:theory}.

\subsubsection{Training objectives.}
GFlowNet is trained by enforcing flow consistency conditions on the DAG.
Three principal objectives have been developed, each imposing the consistency constraint at a different granularity (see \Cref{fig:gflownet_objectives}).

\begin{figure}[width=.99\linewidth,cols=4,pos=t]
\centering
\begin{subfigure}[b]{0.30\textwidth}
    \centering
    \begin{tikzpicture}[
        nd/.style={circle, draw, thick, minimum size=7mm, font=\scriptsize},
        hl/.style={nd, fill=orange!25, draw=orange!70!black, thick},
        ar/.style={-{Stealth[length=2mm]}, thick},
        scale=0.8
    ]
        \node[nd] (A) at (0, 1.5) {$s_0$};
        \node[nd] (B) at (-1.2, 0) {$s_1$};
        \node[hl] (C) at (1.2, 0) {$s$};
        \node[nd] (D) at (0, -1.5) {$x$};
        \draw[ar] (A) -- (B);
        \draw[ar, orange!70!black, very thick] (A) -- node[right, font=\tiny] {} (C);
        \draw[ar] (B) -- (D);
        \draw[ar, orange!70!black, very thick] (C) -- node[right, font=\tiny] {} (D);
        \draw[ar, orange!70!black, very thick] (B) -- (C);
        \node[below=8mm of D, font=\scriptsize, text width=3.2cm, align=center] {
            $\sum_{s' \to s} F(s'{\to}s)$ \\[2pt]
            $= \sum_{s \to s''} F(s{\to}s'')$ \\[2pt]
            \textcolor{gray}{\emph{Node-level}}
        };
    \end{tikzpicture}
    \caption{Flow Matching (FM): flow conservation at each node.}
    \label{fig:obj_fm}
\end{subfigure}
\hfill
\begin{subfigure}[b]{0.30\textwidth}
    \centering
    \begin{tikzpicture}[
        nd/.style={circle, draw, thick, minimum size=7mm, font=\scriptsize},
        ar/.style={-{Stealth[length=2mm]}, thick},
        scale=0.8
    ]
        \node[nd, fill=purple!15] (A) at (0, 1.5) {$s$};
        \node[nd] (B) at (-1.2, 0) {$s_1$};
        \node[nd, fill=purple!15] (C) at (1.2, 0) {$s'$};
        \node[nd] (D) at (0, -1.5) {$x$};
        \draw[ar] (A) -- (B);
        \draw[ar, purple!70!black, line width=1.5pt] (A) -- node[left, font=\tiny, fill=white, inner sep=0.5pt] {$\PF$} (C);
        \draw[ar] (B) -- (D);
        \draw[ar] (C) -- (D);
        \draw[ar] (B) -- (C);
        \draw[-{Stealth[length=2mm]}, dashed, red!60!black] (C) to[bend right=25] node[right, font=\tiny, fill=white, inner sep=0.5pt] {$\PB$} (A);
        \node[below=8mm of D, font=\scriptsize, text width=3.2cm, align=center] {
            $F(s)\!\cdot\!\PF(s'|s)$ \\[2pt]
            $= F(s')\!\cdot\!\PB(s|s')$ \\[2pt]
            \textcolor{gray}{\emph{Edge-level}}
        };
    \end{tikzpicture}
    \caption{Detailed Balance (DB): consistency on each edge (= Dial's STOCH).}
    \label{fig:obj_db}
\end{subfigure}
\hfill
\begin{subfigure}[b]{0.30\textwidth}
    \centering
    \begin{tikzpicture}[
        nd/.style={circle, draw, thick, minimum size=7mm, font=\scriptsize},
        ar/.style={-{Stealth[length=2mm]}, thick},
        scale=0.8
    ]
        \node[nd, fill=teal!15] (A) at (0, 1.5) {$s_0$};
        \node[nd] (B) at (-1.2, 0) {$s_1$};
        \node[nd, fill=teal!15] (C) at (1.2, 0) {$s_2$};
        \node[nd, fill=teal!15, double] (D) at (0, -1.5) {$x$};
        \draw[ar, gray!50] (A) -- (B);
        \draw[ar, teal!70!black, line width=1.5pt] (A) -- (C);
        \draw[ar, gray!50] (B) -- (D);
        \draw[ar, teal!70!black, line width=1.5pt] (C) -- (D);
        \draw[ar, gray!50] (B) -- (C);
        \node[below=8mm of D, font=\scriptsize, text width=3.2cm, align=center] {
            $\Zpart\!\cdot\!\prod_t \PF(s_{t+1}|s_t)$ \\[2pt]
            $= \Rew(\traj)\!\cdot\!\prod_t \PB(s_t|s_{t+1})$ \\[2pt]
            \textcolor{gray}{\emph{Trajectory-level}}
        };
    \end{tikzpicture}
    \caption{Trajectory Balance (TB): constraint on complete paths (= path-based logit loading).}
    \label{fig:obj_tb}
\end{subfigure}
\caption{\textbf{Three GFlowNet training objectives} and their transportation analogs. (a)~FM enforces flow conservation at each node. (b)~DB constrains forward/backward consistency at each edge. (c)~TB evaluates complete trajectories.}
\label{fig:gflownet_objectives}
\end{figure}

\emph{Flow Matching (FM)} \citep{bengio2021flow} requires that flow is conserved at every intermediate state:
\begin{equation}
\label{eq:fm}
\sum_{s' \to s} F(s' \to s) = \sum_{s \to s''} F(s \to s''), \quad \forall\, s \in \Sset \setminus (\{s_0\} \cup \mathcal{X}).
\end{equation}
This is a node-local condition: incoming flow equals outgoing flow at each non-terminal state.
Boundary conditions $F(s_0) = \Zpart$ at the source and $F(x) = \Rew(x)$ at each terminal state tie the flow to the reward. Without them, \eqref{eq:fm} alone admits degenerate solutions unrelated to $\Rew$.
The FM loss penalizes violations of this conservation law:
\begin{equation}
\label{eq:fm_loss_bg}
\mathcal{L}_{\text{FM}}(s) = \left(\log \sum_{s' \to s} F(s' \to s) - \log \sum_{s \to s''} F(s \to s'')\right)^{\!2}.
\end{equation}

\emph{Detailed Balance (DB)} \citep{bengio2023gflownet} imposes consistency on each individual edge:
\begin{equation}
\label{eq:db}
F(s) \cdot \PF(s' \mid s) = F(s') \cdot \PB(s \mid s'),
\end{equation}
where $F(s)$ denotes the total flow through state $s$, subject to the same terminal boundary condition $F(x) = \Rew(x)$.
DB is an edge-local condition that ensures forward and backward transition probabilities are consistent with the state flows.
It implies FM but is strictly stronger.
Under \revtwo{Assumption~1} the reward $\Rew(r) = e^{-\theta C_r}$ is a product of link factors, so we place each factor on its edge, $F(s) \cdot \PF(s' \mid s) = e^{-\theta c_{s \to s'}} F(s') \cdot \PB(s \mid s')$. The flow at the destination is held constant and the backward policy is fixed rather than learned. Multiplying this condition along a route gives $\PF(r) \propto \Rew(r) \prod_t \PB(s_t \mid s_{t+1})$, so the fixed point is the route distribution only when the trajectory product of $\PB$ is the same for every route. This leaves two ways to form DB. The uniform backward policy 
\begin{equation}
    \PB(s \mid s') = 1/|\mathrm{pred}(s')|
\end{equation}
is the common default, and its trajectory product varies with the route, so DB converges to a distorted distribution. The path-count backward policy 
\begin{equation}
    \PB(s \mid s') = N(s)/N(s'), 
\end{equation}
with $N(s)$ the number of origin-to-$s$ paths, has trajectory product $1/|\Rset_w|$ on every route, so DB converges to the target.
The DB loss penalizes violations on each edge:
\begin{equation}
\label{eq:db_loss_bg}
\mathcal{L}_{\text{DB}}(s, s') = \left(\log F(s) + \log \PF(s' \mid s) \revtwo{{}+ \theta c_{s \to s'}} - \log F(s') - \log \PB(s \mid s')\right)^{\!2},
\end{equation}
\revtwo{where $\theta c_{s \to s'}$ is the negative log of the edge reward $e^{-\theta c_{s \to s'}}$.}

\emph{Trajectory Balance (TB)} \citep{malkin2022trajectory} is a global constraint on complete trajectories:
\begin{equation}
\label{eq:tb}
\Zpart \cdot \prod_{t=0}^{T-1} \PF(s_{t+1} \mid s_t) = \Rew(\traj) \cdot \prod_{t=0}^{T-1} \PB(s_t \mid s_{t+1}),
\end{equation}
where $\traj = (s_0, \ldots, s_T)$ is a complete trajectory from source to terminal state.
Unlike FM and DB, TB evaluates the entire path (route) at once, enabling effective credit assignment for long sequences where the reward signal is available only at the terminal state.
The TB loss is:
\begin{equation}
\label{eq:tb_loss_bg}
\mathcal{L}_{\text{TB}}(\traj) = \left(\log \Zpart + \sum_{t=0}^{T-1} \log \PF(s_{t+1} \mid s_t) - \log \Rew(\traj) - \sum_{t=0}^{T-1} \log \PB(s_t \mid s_{t+1})\right)^{\!2}.
\end{equation}
The path-level evaluation in TB is analogous to path-based traffic assignment, where route choice probabilities depend on complete route costs rather than local link attributes.
We formalize this correspondence in \Cref{sec:theory}.

\subsubsection{Contrast with RL and GANs.}
Standard reinforcement learning maximizes expected cumulative reward, driving the policy toward a single high-reward mode.
GFlowNet instead \emph{samples proportionally} to reward, preserving all modes of the target distribution.
Route choice modeling aims to reproduce the full distribution of traveler behavior, not to find the single best route.
GAN-based generators \citep{choi2021trajgail} also aim for distributional matching, but achieve it through adversarial min-max optimization that is prone to mode collapse and training instability.
GFlowNet's flow-matching objectives are regression losses (\Cref{eq:tb_loss_bg}), avoiding the adversarial dynamics entirely.
\citet{tiapkin2024gflownet} proved that GFlowNet with terminal reward $\Rew(x)$ converges to the same policy as entropy-regularized RL on a constructed MDP whose rewards combine the terminal log-reward $\log \Rew(x)$ with intermediate log-backward-policy terms $\log \PB(s \mid s')$, at unit temperature ($\alpha = 1$). When the log-reward decomposes additively (as in our Boltzmann setting), this reduces to per-step rewards matching the link utilities.

This equivalence connects GFlowNet to the MaxEnt IRL framework of \citet{ziebart2008maximum} and, through it, to the Recursive Logit model \citep{fosgerau2013link}, a three-way connection we formalize in \Cref{sec:theory}.
\section{GFlowNet for Route Generation}
\label{sec:method}

We formulate route generation as a GFlowNet problem on a directed acyclic subgraph of the road network.
Given an origin-destination (OD) pair and contextual features, the GFlowNet learns a forward policy $\PF$ that samples route trajectories with probability proportional to a reward function:
$P(\traj) \propto \Rew(\traj)$.
%
The GFlowNet framework ensures that the local decisions composing a route produce globally consistent route choice probabilities (\Cref{sec:bg_gflownet}). %

\subsection{Sequential Construction DAG}
\label{sec:method:mdp}

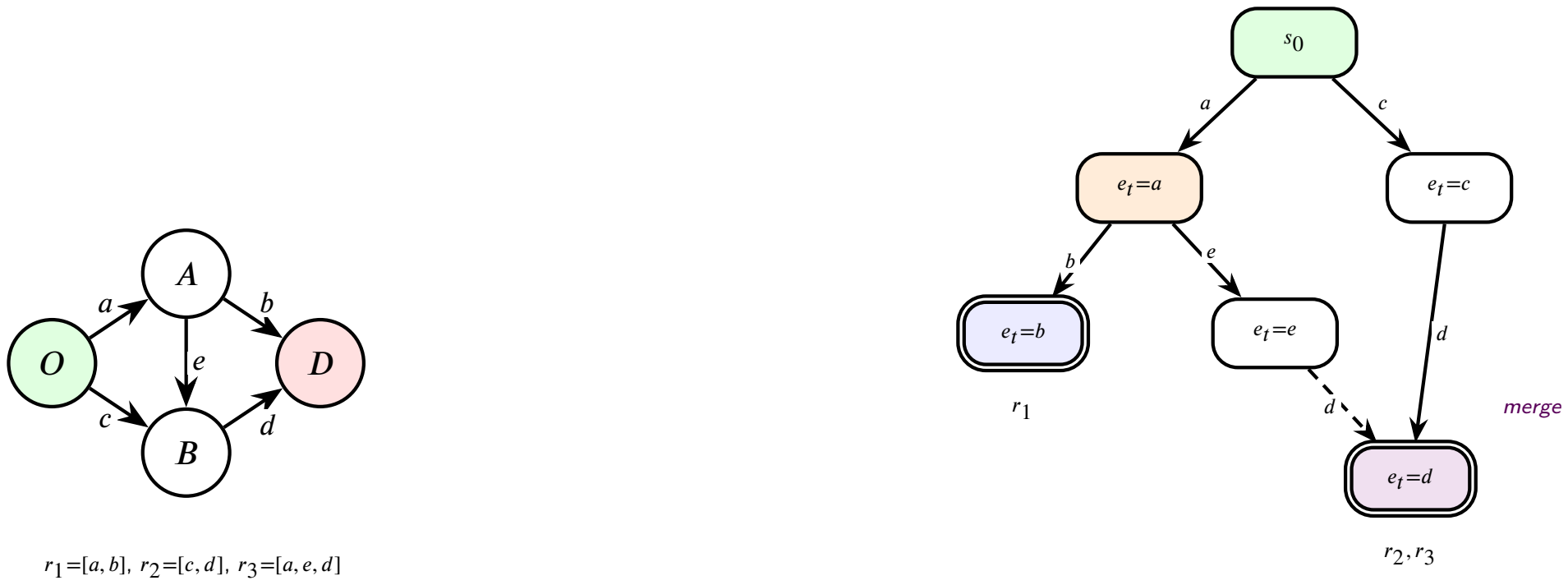
\begin{figure}[width=.99\linewidth,cols=4,pos=t]
\centering
\begin{subfigure}[b]{0.40\textwidth}
    \centering
    \begin{tikzpicture}[
        nd/.style={circle, draw, thick, minimum size=7mm, font=\footnotesize},
        el/.style={font=\scriptsize, fill=white, inner sep=1pt},
        >={Stealth[length=2.5mm]},
        scale=0.72
    ]
        \node[nd, fill=green!12] (O) at (0, 0) {$O$};
        \node[nd] (A) at (1.5, 1) {$A$};
        \node[nd] (B) at (1.5, -1) {$B$};
        \node[nd, fill=red!12] (D) at (3, 0) {$D$};
        \draw[->, thick] (O) -- node[el, above left] {$a$} (A);
        \draw[->, thick] (O) -- node[el, below left] {$c$} (B);
        \draw[->, thick] (A) -- node[el, above right] {$b$} (D);
        \draw[->, thick] (B) -- node[el, below right] {$d$} (D);
        \draw[->, thick] (A) -- node[el, right] {$e$} (B);
    \end{tikzpicture}
    \vspace{2mm}

    {\tiny $r_1{=}[a,b]$, $r_2{=}[c,d]$, $r_3{=}[a,e,d]$}
    \caption{Braess network}
    \label{fig:diamond_network}
\end{subfigure}
\hfill
\begin{subfigure}[b]{0.55\textwidth}
    \centering
    \begin{tikzpicture}[
        state/.style={rectangle, rounded corners=2mm, draw, thick,
            minimum width=10mm, minimum height=5.5mm, font=\tiny, inner sep=1.5pt},
        terminal/.style={state, double, fill=blue!8},
        source/.style={state, fill=green!12},
        shared/.style={state, fill=orange!15},
        merge/.style={state, double, fill=violet!12},
        ar/.style={-{Stealth[length=2mm]}, thick},
        elabel/.style={font=\tiny, fill=white, inner sep=1pt},
        scale=0.78
    ]
        \node[source] (s0) at (0, 0) {$s_0$};
        \node[shared] (sa) at (-1.6, -1.5) {$e_t{=}a$};
        \node[state] (sc) at (1.6, -1.5) {$e_t{=}c$};
        \node[terminal] (sb) at (-2.8, -3.0) {$e_t{=}b$};
        \node[state] (se) at (-0.2, -3.0) {$e_t{=}e$};
        \node[merge] (sd) at (1.2, -4.5) {$e_t{=}d$};
        \draw[ar] (s0) -- node[elabel, above left] {$a$} (sa);
        \draw[ar] (s0) -- node[elabel, above right] {$c$} (sc);
        \draw[ar] (sa) -- node[elabel, left] {$b$} (sb);
        \draw[ar] (sa) -- node[elabel, right, pos=0.4] {$e$} (se);
        \draw[ar] (sc) -- node[elabel, right] {$d$} (sd);
        \draw[ar, densely dashed] (se) -- node[elabel, left] {$d$} (sd);
        \node[below=1.5mm of sb, font=\tiny] {$r_1$};
        \node[below=1.5mm of sd, font=\tiny] {$r_2, r_3$};
        \node[font=\tiny, text=violet!70!black, anchor=west] at (2.0, -3.8) {\emph{merge}};
    \end{tikzpicture}
    \caption{Sequential construction DAG}
    \label{fig:seq_dag}
\end{subfigure}
\caption{\textbf{Sequential construction on the Braess network.} (a)~The network: five links $a$-$e$ and three routes. (b)~The construction DAG after Markov reduction to the current link $e_t$, links placed left to right. Orange: the state $e_t{=}a$ shared by $r_1$ and $r_3$. Violet: the state $e_t{=}d$ with two parents, where $r_2$ and $r_3$ merge.}
\label{fig:construction_dag}
\end{figure}

We represent the sequential route construction process as a directed acyclic graph (DAG) using a \textbf{link-by-link construction} (\Cref{fig:construction_dag}), where edges are placed left to right.
The agent builds a route link by link from origin to destination, consistent with the Recursive Logit model \citep{fosgerau2013link} and MaxEnt IRL \citep{ziebart2008maximum}.
The state at step $t$ is a Markov state $s_t = (e_t, o, d, \mathbf{z})$, consisting of the current link plus trip context.
This Markov reduction collapses the construction tree (unique partial vectors) into a DAG over link states, where routes sharing a link converge at the same state (\Cref{fig:seq_dag}).
The action selects the next link from topologically valid downstream links:
\begin{equation}
    \Aset(s_t) = \{e' \in A \mid \text{head}(e_t) = \text{tail}(e')\} \setminus A_{\text{unreasonable}}
\end{equation}
This mirrors a traveler choosing the next link at each intersection.
Each trajectory maps one-to-one to a terminal route, enabling a forward-only TB loss without a backward policy (\Cref{sec:method:training}).
The Markov reduction is exact under Assumption~1. When Assumption~1 fails, state augmentation is required to recover route-level information (Remark~\ref{rem:strict_generalization}(ii)).

\subsubsection{Illustration on the Braess Network}
\label{sec:method:comparison}

\Cref{fig:construction_dag} illustrates the sequential construction on the Braess network with four nodes, five links $a$-$e$, and three routes: $r_1 = [a, b]$, $r_2 = [c, d]$, $r_3 = [a, e, d]$.
Routes $r_1$ and $r_3$ share first link~$a$; routes $r_2$ and $r_3$ share link~$d$ (though at different positions).
The Markov reduction collapses the state to the current link $e_t$, and links are placed left to right.
The resulting state graph is a DAG: the terminal state $e_t{=}d$ (violet) has two parents, reached via link~$c$ (route $r_2$) and via link~$e$ (route $r_3$).
The orange state $e_t{=}a$ branches to both $r_1$ and $r_3$, encoding their shared first link.
Each route maps one-to-one to a trajectory through the DAG.

\subsubsection{Reward.}
The terminal reward $\Rew(\traj)$ is a function of the complete route.
In our experiments, we use two reward forms:
\begin{enumerate}[leftmargin=*]
    \item \textbf{Additive reward}: $\Rew(\traj) = \exp(-\theta \sum_{t} c_{e_t})$, where $c_{e_t}$ is the travel cost of link $e_t$ and $\theta > 0$ is a scale parameter.
    Under this reward, the GFlowNet's terminal distribution is exactly the logit route choice distribution (\cref{thm:sue_gflownet}).
    This form is used in Experiments~1 and 3-8, with link costs either specified a priori or inferred via inverse reinforcement learning.

    \item \textbf{Non-additive reward}: $\Rew(\traj) = \exp(-\theta \sum_{t} c_{e_t} - \lambda \cdot g(\traj))$, where $g(\traj)$ captures route-level features such as the number of turns.
    This breaks the additive structure $C_r = \sum_a c_a$ required by classical link-based models, producing distributions outside the additive-cost logit family (\cref{thm:strict}).
    This form is used in Experiment~2.
\end{enumerate}
The framework supports richer reward structures, including learned per-transition rewards (recovering Recursive Logit with learned utilities) and sequence-level reward networks, but we defer data-driven reward learning to future work with real trajectory data.

\subsection{Architecture}
\label{sec:method:arch}

The architecture consists of a state encoder and a forward policy network, designed for the controlled networks used in our experiments.
On these networks (at most 625 nodes, on the $25 \times 25$ grid of Experiment~2d), one-hot state encodings suffice; scaling to large networks would require learned link embeddings and richer state representations.

\subsubsection{State representation and forward policy.}
In the single-OD setting, the state at step $t$ is encoded as the concatenation of two one-hot vectors:
\begin{equation}
    \mathbf{s}_t = [\text{onehot}(e_t) \| \text{onehot}(d)] \in \mathbb{R}^{2n}
\end{equation}
where $e_t$ is the current link, represented by its head node, $d$ is the destination, and $n$ is the number of nodes in the DAG.
Although \Cref{sec:method:mdp} formulates states over links, encoding the current node is equivalent here, since on the Dial-restricted DAG with additive costs the feasible next links and all downstream costs depend only on the current node.
In the multi-OD setting (Experiment~3), the origin is appended: $\mathbf{s}_t = [\text{onehot}(e_t) \| \text{onehot}(o) \| \text{onehot}(d)] \in \mathbb{R}^{3n}$, so that a single shared policy serves all OD pairs.
The forward policy $\PF$ is a 2-layer MLP with ReLU activations and 64 or 128 hidden units (\Cref{tab:hyperparams}):
\begin{equation}
    \log \PF(e' \mid s_t) = \text{MaskedLogSoftmax}\!\left(\text{MLP}(\mathbf{s}_t),\; \Aset(s_t)\right)
\end{equation}
where the masked log-softmax sets logits of invalid actions to $-\infty$ before normalization, ensuring $\PF$ only assigns probability to topologically valid next links.
Because the trip context $(o, d, \mathbf{z})$ is fixed along a trajectory, choosing the next link $e' = e_{t+1}$ is the same as choosing the next state $s_{t+1} = (e_{t+1}, o, d, \mathbf{z})$, and we write this probability as $\PF(s_{t+1} \mid s_t)$ from here on.
For non-additive rewards requiring state augmentation (Experiment~2), the input is extended with a one-hot encoding of the arrival direction (Experiment~2a), the previous edge's class together with a bitmask of the classes seen so far (Experiment~2b), or the accumulated travel-time variance along the route so far (Experiments~2c and~2d).

\subsubsection{Log partition function.}
In the single-OD setting, $\log \Zpart$ is a single learnable scalar parameter, initialized at zero and optimized jointly with the policy.
In the multi-OD setting (Experiment~3), $\log \Zpart$ is parameterized as a small MLP of the OD context: $\log \Zpart(o, d) = \text{MLP}([\text{onehot}(o) \| \text{onehot}(d)])$.
The learned $\log \Zpart$ has a direct transportation interpretation as a \revtwo{data-driven estimate of the accessibility $A_w = \log \sum_r \exp(-\theta C_r)$ of} discrete choice theory (\Cref{sec:theory}).

\subsection{Training}
\label{sec:method:training}

\subsubsection{Trajectory balance loss.}
Because each trajectory maps one-to-one to a terminal route under the sequential construction, the trajectory balance (TB) loss~\citep{malkin2022trajectory} takes a \emph{forward-only} form that does not require a backward policy $\PB$:
\begin{equation}
    \label{eq:tb_loss_fwd}
    \mathcal{L}_{\mathrm{TB}}(\traj) = \left(\log \Zpart + \sum_{t=0}^{T-1} \log \PF({s_{t+1}} \mid s_t) - \log \Rew(\traj)\right)^2
\end{equation}

\subsubsection{Consistency.}
We call a GFlowNet \emph{consistent} when the distribution it induces over complete trajectories equals the normalized reward,
\begin{equation}
    \label{eq:consistency}
    P(\traj) = \prod_{t=0}^{T-1} \PF(s_{t+1} \mid s_t) = \frac{\Rew(\traj)}{\Zpart}, \qquad \Zpart = \sum_{\traj'} \Rew(\traj'),
\end{equation}
for every complete trajectory $\traj$, which on the sequential construction means for every route. The term follows \citet{bengio2021flow}, who call a flow consistent when it satisfies the flow consistency equations, conservation of flow at every state with the reward drained at the terminal states, and who show that the induced policy then samples terminal states with probability proportional to the reward. \citet{bengio2023gflownet} state the same conditions as the flow matching conditions of a Markovian flow. Because each route is one complete trajectory here, \eqref{eq:consistency} is the trajectory balance constraint of \citet{malkin2022trajectory} holding on every trajectory, so a GFlowNet is consistent exactly when its forward-only TB loss \eqref{eq:tb_loss_fwd} is zero on every trajectory. Consistency is a property of the trained model and is unrelated to the statistical consistency of an estimator. The results of \Cref{sec:theory} are stated at consistency.

\begin{algorithm}[t]
\caption{GFlowNet Training (Trajectory Balance)}
\label{alg:training_seq}
\begin{algorithmic}[1]
\REQUIRE Road network $\mathcal{G}$, OD pair $(o, d)$, reward $\Rew(\traj)$, steps $N$, batch size $B$
\ENSURE Trained forward policy $\PF$, learned $\log \Zpart$
\STATE Initialize policy parameters $\phi$, $\log \Zpart$ parameter $\psi$
\STATE Set exploration schedule $\epsilon: 0.3 \to 0.05$
\FOR{$n = 1$ \TO $N$}
    \FOR{$b = 1$ \TO $B$}
        \STATE $s_0 \gets o$ \COMMENT{Start at origin}
        \STATE $\traj \gets (s_0)$, $\ell \gets 0$
        \WHILE{$s_t \neq d$}
            \STATE With prob.\ $\epsilon$: $s_{t+1} \sim \text{Uniform}(\text{successors}(s_t))$
            \STATE Otherwise: $s_{t+1} \sim \PF(\cdot \mid s_t; \phi)$
            \STATE $\ell \gets \ell + \log \PF(s_{t+1} \mid s_t; \phi)$
            \STATE Append $s_{t+1}$ to $\traj$
        \ENDWHILE
        \STATE $\mathcal{L}_b \gets (\log \Zpart_\psi + \ell - \log \Rew(\traj))^2$ \COMMENT{TB loss (\cref{eq:tb_loss_fwd})}
    \ENDFOR
    \STATE Update $\phi, \psi$ via Adam on $\frac{1}{B}\sum_b \mathcal{L}_b$
\ENDFOR
\end{algorithmic}
\end{algorithm}

\subsubsection{Exploration.}
During training, trajectories are sampled using $\epsilon$-greedy exploration: with probability $\epsilon$, a uniformly random valid action is taken; otherwise, the action is sampled from $\PF$.
The exploration rate $\epsilon$ is linearly annealed from 0.3 to 0.05 over training.

\subsubsection{Flow conservation by construction.}
The forward policy $\PF$ defines a proper probability distribution over complete routes on the DAG.
The masked softmax ensures valid transition probabilities at each node ($\sum_{s'} \PF(s'|s) = 1$).
The acyclic structure guarantees termination: since no state can be revisited, every trajectory traverses a strictly decreasing sequence in the DAG's topological order, and Dial's reasonable link restriction ensures that every reachable non-terminal state has at least one outgoing edge toward the destination (no dead ends).
Together, these properties ensure that every trajectory reaches the destination in at most $|N|$ steps.
Route probabilities $P(r) = \prod_t \PF(s_{t+1} \mid s_t)$ therefore sum to unity, and sampling-based network loading assigns exactly 100\% of OD demand regardless of the accuracy of the learned $\log \Zpart$.
This contrasts with methods that separately compute a numerator $\Rew(r)$ and denominator $\Zpart$ and divide: underestimating $\Zpart$ would overload demand, while enumerating only a subset of routes would underload it.
In GFlowNet, $\log \Zpart$ serves a different role: it is a learnable scalar in the TB loss (\Cref{eq:tb_loss_fwd}) that absorbs the normalization gap between $\prod_t \PF$ (which sums to 1 over routes) and $\Rew(\traj)$ (which generally does not).
At convergence, $\log \Zpart \approx \log \sum_r \Rew(r)$, recovering the \revtwo{accessibility $A_w$} (\Cref{sec:theory}).
Inaccurate $\log \Zpart$ degrades training convergence but does not affect flow conservation: at inference, only $\PF$ is used.

\subsubsection{Optimization.}
We use Adam with separate learning rates: $10^{-3}$ for the forward policy and $10^{-2}$ for the $\log \Zpart$ parameters, following standard GFlowNet practice of allowing $\Zpart$ to adapt faster \citep{malkin2022trajectory}.
The total training objective over a minibatch $\mathcal{B}$ of sampled trajectories is $\frac{1}{|\mathcal{B}|}\sum_{\traj \in \mathcal{B}} \mathcal{L}_{\text{TB}}(\traj)$.

\subsection{Generation}
\label{sec:method:generation}

At inference, routes are generated by ancestral sampling from the forward policy $\PF$ without exploration noise (\Cref{alg:generation}).
Generation starts from the origin $o$ and samples ${s_{t+1}} \sim \PF(\cdot \mid s_t)$ at each step until reaching the destination $d$.
Each trajectory requires at most $|N|$ forward passes through the policy MLP, and the reward-proportional sampling property ensures diversity without requiring temperature tuning or nucleus sampling.

\begin{algorithm}[t]
\caption{Route Generation (Inference)}
\label{alg:generation}
\begin{algorithmic}[1]
\REQUIRE Trained policy $\PF$, OD pair $(o, d)$, number of routes $M$
\ENSURE Set of routes $\{r_1, \ldots, r_M\}$ sampled with $P(r) \propto \Rew(r)$
\FOR{$m = 1$ \TO $M$}
    \STATE $s_0 \gets o$, $r_m \gets (s_0)$
    \WHILE{$s_t \neq d$}
        \STATE $s_{t+1} \sim \PF(\cdot \mid s_t; \phi)$ \COMMENT{No exploration noise}
        \STATE Append $s_{t+1}$ to $r_m$
    \ENDWHILE
\ENDFOR
\RETURN $\{r_1, \ldots, r_M\}$
\end{algorithmic}
\end{algorithm}

An alternative \emph{position-filling} construction, where edges are placed at arbitrary positions rather than sequentially, could enable conditional generation from partial route observations (e.g., ``route inpainting'' by fixing observed links and sampling the rest); we defer its development to future work.

\section{Theoretical Analysis: GFlowNet Recovers and Generalizes Logit Route Choice}
\label{sec:theory}

The results below establish that logit route choice and GFlowNet, developed independently in two separate communities, are instances of the same mathematical framework.
Under additive costs, the two are equivalent; beyond additive costs, GFlowNet produces route choice distributions that no additive-cost logit model can replicate.
We state the main results here and defer all proofs to Appendix~\ref{sec:appendix_proofs}.

Proposition~\ref{thm:sue_gflownet} is a direct consequence of the consistency condition $P(\traj_r) = \Rew(r)/\Zpart$ on complete trajectories (\Cref{sec:method:training}), which the forward-only Trajectory Balance objective enforces directly. We state it for completeness because it anchors the identifications used throughout the paper.

\begin{proposition}[GFlowNet Recovers Logit Route Choice]
\label{thm:sue_gflownet}
Let $G = (N, A)$ be a road network and let $C \colon \Rset_w \to \mathbb{R}$ be a route cost function as defined in \Cref{sec:bg_dta}, with scale parameter $\theta > 0$. Assumption~1 is \emph{not} required. Define a GFlowNet with terminal reward $\Rew(r) = \exp(-\theta \cdot C_r)$ on the sequential construction DAG (\Cref{sec:method:mdp}), using the history-augmented state space when Assumption~1 fails, so that the target distribution is realizable (\Cref{def:dag}). Then, at consistency, the GFlowNet distribution over routes satisfies
\begin{equation}
\label{eq:sue_gflownet}
P_{\mathrm{GFlowNet}}(r \mid w) = \frac{\exp(-\theta \cdot C_r)}{\sum_{r' \in \Rset_w} \exp(-\theta \cdot C_{r'})} \quad \forall\, r \in \Rset_w.
\end{equation}
Under Assumption~1, this recovers exactly the logit route choice distribution \citep{daganzo1977stochastic}:

\noindent $P_{\mathrm{GFlowNet}}(r \mid w) = P_{\mathrm{logit}}(r \mid w)$.
\end{proposition}

\noindent\textit{Proof sketch.}
At consistency, $\Zpart \cdot P(\traj_r) = \Rew(r)$ for every route. Summing over routes gives $\Zpart = \sum_r \Rew(r)$, so $P(r) = \Rew(r)/\Zpart$ for \emph{any} positive reward function. Substituting $\Rew(r) = \exp(-\theta \cdot C_r)$ yields \eqref{eq:sue_gflownet} directly. The identification does not require $C$ to decompose as a sum of link costs; however, attaining zero loss requires a state space on which the target is realizable. The Markov construction suffices when Assumption~1 holds, while costs for which Assumption~1 fails require history augmentation (Experiment~2). When $C$ is additive, the partition function $\Zpart = \sum_{r'} \exp(-\theta \sum_{a \in r'} c_a)$ reduces to the logit route choice denominator. Full proof in Appendix~\ref{sec:appendix_proofs}. \hfill$\square$

\medskip
\noindent\textbf{Theorem (\citealp{tiapkin2024gflownet}, restated).} Let a GFlowNet with terminal reward $\Rew$ and fixed backward policy $\PB$ be defined on a finite DAG. Construct an MDP on the same DAG whose per-step reward is $\log \PB(s \mid s')$ for each intermediate transition $s \to s'$ and whose terminal step collects $\log \Rew(x)$. Then entropy-regularized RL on this constructed MDP at unit temperature ($\alpha = 1$) is equivalent to GFlowNet training: the soft-optimal policy coincides with the forward policy $\PF$ of the converged GFlowNet, and the optimal soft value satisfies $V(s) = \log F(s)$, the logarithm of the state flow.

Corollary~\ref{thm:threeway} follows by chaining this result with the MaxEnt RL-Recursive Logit equivalence formalized by \citet{zimmermann2020tutorial}, building on \citet{fosgerau2013link}. Our contribution is to state the composite in route-choice terms. The only technical step Corollary~\ref{thm:threeway} adds is bookkeeping between the flow and value conventions. In the constructed MDP of \citet{tiapkin2024gflownet}, the $\log \PB$ correction terms yield the identity $\log F = V$, whereas under the standard flow convention used here the converged state flow factorizes as $F(s) = U(s) \cdot W(s)$ into upstream and downstream weights (Proposition~\ref{prop:db_stoch}), and the Recursive Logit value function corresponds to the forward-looking factor alone, $\log W(s) = V_{\mathrm{soft}}(s)$. The two coincide only where $U(s) = 1$, e.g., at the origin.

\begin{corollary}[Three-Way Equivalence: GFlowNet $\equiv$ MaxEnt RL $\equiv$ Recursive Logit]
\label{thm:threeway}
Consider the sequential construction DAG satisfying the acyclicity assumption (enforced via reasonable link restriction \citep{dial1971probabilistic,fosgerau2013link} or state augmentation) with additive link utilities $v(s,a) \in \mathbb{R}$ (Assumption~1). The following three frameworks produce identical route choice distributions at convergence:
\begin{enumerate}
    \item \textbf{GFlowNet} with reward $\Rew(\traj) = \exp\!\bigl(\sum_{t} v(s_t, a_t)\bigr)$, trained to consistency (\Cref{sec:method:training});
    \item \textbf{MaxEnt RL} \citep{ziebart2008maximum} with per-step reward $r(s,a) = v(s,a)$, discount $\gamma = 1$, and temperature $\alpha = 1$;
    \item \textbf{Recursive Logit} \citep{fosgerau2013link} with instantaneous utility $v(s,a)$.
\end{enumerate}
Specifically, at convergence: $\log W(s) = V_{\mathrm{soft}}(s) = V_{\mathrm{RL}}(s)$ and $\PF(a \mid s) = \pi^*_{\mathrm{MaxEnt}}(a \mid s) = P_{\mathrm{RL}}(a \mid s)$, where $W(s) = \sum_{\traj:\, s \to d} \exp(\sum_t v(s_t, a_t))$ is the downstream route weight; the state flow factorizes as $F(s) = U(s) \cdot W(s)$ with upstream weight $U(s)$ (Proposition~\ref{prop:db_stoch}), so the value function corresponds to the forward-looking factor $W$, not to the state flow $F$ itself.
\end{corollary}

\noindent\textit{Proof sketch.}
\emph{Step~1 (MaxEnt RL $\equiv$ Recursive Logit):} Setting $\gamma = \alpha = 1$ in the soft Bellman equation yields $V_{\mathrm{soft}}(s) = \log \sum_a \exp(v(s,a) + V_{\mathrm{soft}}(s'_a))$, which is identical to the Recursive Logit value function \citep{fosgerau2013link}. Uniqueness follows from the DAG structure (backward induction).
\emph{Step~2 (GFlowNet $\equiv$ MaxEnt RL):} The downstream weight $W$ satisfies the same backward recursion and terminal condition as $V_{\mathrm{soft}}$, so $\log W = V_{\mathrm{soft}}$ by uniqueness on a DAG. From the $U$-$W$ factorization of converged flows (Proposition~\ref{prop:db_stoch}), $\PF(a \mid s) = e^{v(s,a)}\, W(s'_a)/W(s) = \pi^*_{\mathrm{MaxEnt}}(a \mid s)$. This is consistent with \citet{tiapkin2024gflownet}, whose identity $\log F = V$ holds in a constructed MDP whose per-step rewards include $\log \PB$ terms; under the standard flow convention used here, the value corresponds to $W$. Transitivity completes the proof. Full details in Appendix~\ref{sec:appendix_proofs}. \hfill$\square$

\paragraph{Convergence and function approximation.}
The distributional equivalences in Proposition~\ref{thm:sue_gflownet} and Corollary~\ref{thm:threeway} hold at the fixed point of the training objective.
With tabular policies on finite DAGs and a fixed backward policy, the TB loss vanishes only at the correct flow, so any zero-loss solution samples the target exactly \citep{malkin2022trajectory}. That result concerns the fixed point, not the optimizer's path to it.
With neural function approximation (MLP policies), the optimization landscape is nonconvex, and global convergence is not guaranteed in general.
Our experiments demonstrate that standard SGD reliably finds the global optimum on the networks we test, reaching the numerical floor (KL $< 10^{-7}$) on route sets up to roughly $10^{4}$ routes and the $\mathrm{KL} < 10^{-4}$ convergence check through $3.5 \times 10^{10}$ routes within $5{,}000$ steps (Experiment~5), while more concentrated targets need the extended budget ($12{,}000$ steps) of Experiment~4, but this empirical success does not constitute a general convergence proof for neural GFlowNets, a distinction that the results of Experiments~1-8 make precise.
The same distinction applies at large $\theta$ (Experiment~4). As the target concentrates, on-policy samples rarely visit the few routes that carry probability mass, and the stochastic gradient of the TB objective loses its signal. This difficulty lies in the training distribution rather than in the fixed point, which remains the exact logit distribution at every $\theta$.

\begin{proposition}[Training Objective Correspondences]
\label{prop:objective_map}
Each GFlowNet training objective has a structural counterpart in classical stochastic network loading, as shown in \Cref{tab:objective_map}. These correspondences hold under the identification of GFlowNet edge flows with traffic link flows and share the same mathematical granularity (node, edge, or path level), though the optimization procedures differ (stochastic gradient descent vs.\ gradient projection or fixed-point iteration).
\end{proposition}

\begin{table}[width=.99\linewidth,cols=4,pos=b]\centering
\caption{Structural correspondence between GFlowNet training objectives and stochastic network loading methods. Each pair shares the same mathematical granularity and analogous constraint structure, though optimization procedures differ.}
\label{tab:objective_map}
\small
\begin{tabular}{@{}lll@{}}
\toprule
\textbf{GFlowNet Objective} & \textbf{Network Loading Method} & \textbf{Scope} \\
\midrule
Flow Matching & Flow conservation & Node-level \\
Detailed Balance & Dial's STOCH \citep{dial1971probabilistic} & Edge-level (Markov) \\
\makecell[l]{Trajectory Balance\\\citep{malkin2022trajectory}} & \makecell[l]{Path-based logit loading\\\citep{fisk1980developments, bekhor2005path}} & Path-level \\
\midrule
$\log \Zpart$ & \revtwo{Accessibility $A_w$} & Scalar per OD pair \\
\bottomrule
\end{tabular}
\end{table}

\noindent\textit{Proof sketch.}
(i)~Flow Matching enforces $\sum_{s' \to s} F(s' \to s) = \sum_{s \to s''} F(s \to s'')$ at each intermediate state, which is the node-level flow conservation condition $\sum_j q_{ji} = \sum_k q_{ik}$ under flow identification.
(ii)~Detailed Balance $F(s) \cdot \PF(s'|s) = F(s') \cdot \PB(s|s')$, when marginalized over parents, yields Dial's forward loading $F(s') = \sum_s F(s) \cdot \PF(s'|s)$. Both are Markov.
(iii)~Trajectory Balance evaluates the full path, matching path-based logit loading. 
(iv)~At convergence, $\Zpart = \sum_r \exp(-\theta C_r)$\revtwo{, so $\log \Zpart$ equals the accessibility $A_w$ \citep{benakiva1999discrete, sheffi1985urban}. In conditional GFlowNet, $\log \Zpart(c)$ provides a learned, context-dependent accessibility measure.}
Full proofs appear in Appendix~\ref{sec:appendix_proofs}. \hfill$\square$

\noindent The DB-STOCH correspondence (row~2 of \Cref{tab:objective_map}) admits a particularly precise formalization: in any consistent GFlowNet on a DAG with additive Boltzmann reward, the forward policy at convergence evaluates to $\PF(s' \mid s) = \exp(-\theta\, c_{s \to s'}) \cdot W(s') \big/ \sum_{s''} \exp(-\theta\, c_{s \to s''}) \cdot W(s'')$, where $W(s') = \sum_{\traj:\, s' \to d} \exp(-\theta\, C_\traj)$ is the downstream route weight. This is identical, term by term, to Dial's~\citeyearpar{dial1971probabilistic} STOCH link loading formula. Moreover, the flow-consistent backward policy $\PB(s \mid s') = F(s {\to} s') / F(s')$ at the DB fixed point corresponds to Dial's backward-pass flow disaggregation. The full derivation is given in Proposition~\ref{prop:db_stoch} (Appendix~\ref{sec:appendix_proofs}). This Markov-chain structure of logit loading is classical: \citet{akamatsu1996cyclic} characterized stochastic assignment as a Markov process and \citet{baillon2008markovian} developed the Markovian traffic equilibrium; Proposition~\ref{prop:db_stoch} shows that the consistent GFlowNet recovers exactly this structure and adds the backward-policy reading of Dial's backward pass.

\paragraph{On cost structure and the logit form.}
Any Boltzmann reward $\Rew(r) = \exp(-\theta C_r)$ yields a logit distribution $P(r) \propto \exp(-\theta C_r)$ whether or not Assumption~1 holds. The relevant distinction is not the logit form but the cost \emph{parameterization}. When Assumption~1 holds ($C_r = \sum_a c_a$), we recover the classical additive-cost logit route choice distribution \citep{daganzo1977stochastic}. When Assumption~1 fails, that is, when costs depend on the full trajectory (e.g., turn penalties, road-class transitions), the resulting distributions retain the logit form but lie outside the additive-cost family (Proposition~\ref{thm:strict}).

\begin{remark}[GFlowNet Generalizes the Additive-Cost Logit Route Choice Family]
\label{rem:strict_generalization}
The logit-recovery result above shows that GFlowNet targets $P(r) \propto \exp(-\theta C_r)$ for \emph{any} cost function $C$. As a result, the class of GFlowNet terminal distributions strictly contains the additive-cost logit family (Proposition~\ref{thm:strict}, proof in Appendix~\ref{sec:proof_strict}). Three capabilities follow.
\begin{itemize}
    \item[(i)] \emph{Learned rewards.} $\Rew(\traj)$ can be any positive function learned from data (e.g., via IRL or a discriminator) rather than a specified $\exp(-\theta C)$. 
    
    \item[(ii)] \emph{Non-additive costs.} $\Rew(\traj)$ can depend on the full route (turn penalties, road-class diversity, travel-time reliability), breaking the additive structure $C_r = \sum_a c_a$ required by link-based loading. The subsection ``When does GFlowNet add value?'' (\Cref{sec:exp_value}) quantifies when this flexibility matters.
    
    \item[(iii)] \emph{Contextual conditioning.} A single conditional GFlowNet $P(\traj \mid c)$ produces distinct route choice distributions per context $c$ without separate model instances. 
    
\end{itemize}
\emph{Qualifications.} The containment is a \emph{theoretical} statement about representable distribution classes. The proof of Proposition~\ref{thm:strict} (Appendix~\ref{sec:proof_strict}) constructs a road-class transition reward whose logarithm cannot be written as a sum of per-link costs. The containment is also specific to the additive-cost logit class. State-augmented Recursive Logit, Mixed Logit with flexible mixing distributions \citep{mcfadden2000mixed}, and path-based logit loading with non-additive utilities \citep{fisk1980developments} can also represent distributions outside this class. GFlowNet's advantage over these alternatives is not purely representational but \emph{computational}: it handles augmented state spaces through neural function approximation without explicit state enumeration or path generation, and amortizes inference across contexts through conditional training rather than requiring separate model instances.
\end{remark}

\noindent The comparison table in \Cref{sec:rw_dta} records, for Path-Size Logit/C-logit, Mixed Logit, and state-augmented Recursive Logit, which limitations GFlowNet resolves, which it addresses through a different mechanism, and which it does not.

\paragraph{Testable predictions.}
The theoretical results yield concrete empirical predictions that we verify in \Cref{sec:experiments}:
\begin{enumerate}
    \item \textbf{Logit recovery and three-way equivalence} (Proposition~\ref{thm:sue_gflownet}, Corollary~\ref{thm:threeway}): On a network with known link costs, GFlowNet with $\Rew = \exp(-\theta C)$ should recover the exact logit route choice distribution ($\mathrm{KL} \to 0$), and the three frameworks (GFlowNet, MaxEnt RL, Recursive Logit) should produce identical distributions.
    \item \textbf{Training objectives} (\Cref{prop:objective_map}, \Cref{sec:bg_gflownet}): forward-only TB should recover the logit distribution. DB should recover it with the path-count backward policy and converge to $P(r) \propto \Rew(r) \prod_t \PB(s_t \mid s_{t+1})$ with the uniform one. FM, whose loss on the sequential construction carries no reward term because the shared terminal state carries only the total demand, should not converge to the target at any budget.
    \item \textbf{GFlowNet generalizes beyond additive costs} (Remark~\ref{rem:strict_generalization}, Proposition~\ref{thm:strict}): Since GFlowNet's reward $\Rew(\traj)$ is not restricted to the additive form $\exp(-\theta \sum_a c_a)$, it can target distributions outside the additive-cost logit family. 
    \item \textbf{Multi-OD generalization with learned accessibility} (Proposition~\ref{prop:objective_map}): A single shared GFlowNet conditioned on origin-destination should simultaneously recover correct route distributions for multiple OD pairs, and the learned $\log \hat{Z}(o,d)$ should approximate the \revtwo{analytical accessibility $\log Z^* = \log \sum_r \exp(-\theta C_r)$}.
\end{enumerate}
\section{Experiments}
\label{sec:experiments}

We validate the theoretical framework through eight experiments that progress from minimal toy networks (where exact analytical solutions enable evaluation at the numerical floor) to the Sioux Falls benchmark with realistic BPR costs and a data-driven IRL pipeline.
On small networks (Braess, grid DAGs), every route can be enumerated and the exact logit route choice distribution computed in closed form, enabling exact KL measurement against the theoretical target.
Experiments~1-2 test specific theoretical predictions; Experiments~3-8 extend these results to practical settings including multi-OD learning, scalability, and data-driven route choice.

\begin{figure}[width=.99\linewidth,cols=4,pos=t]
\centering
\begin{subfigure}[b]{0.32\linewidth}
    \centering
    \begin{tikzpicture}[
        node distance=2cm,
        every node/.style={circle, draw, thick, minimum size=8mm, font=\footnotesize},
        edge label/.style={font=\scriptsize, fill=white, inner sep=1pt},
        >={Stealth[length=3mm]}
    ]
        \node (O) {$O$};
        \node (1) [above right=1.2cm and 2cm of O] {$1$};
        \node (2) [below right=1.2cm and 2cm of O] {$2$};
        \node (D) [above right=1.2cm and 2cm of 2] {$D$};

        \draw[->, thick] (O) -- node[edge label, above left] {$c=1$} (1);
        \draw[->, thick] (O) -- node[edge label, below left] {$c=2$} (2);
        \draw[->, thick] (1) -- node[edge label, above right] {$c=2$} (D);
        \draw[->, thick] (2) -- node[edge label, below right] {$c=1$} (D);
        \draw[->, thick, dashed] (1) -- node[edge label, right] {$c=0.5$} (2);
    \end{tikzpicture}
    \vspace{3mm}

    {\footnotesize
    \begin{tabular}{@{}lcc@{}}
    Route & Cost & $P_{\mathrm{logit}}$ \\ \hline
    $r_1{=}[O,1,D]$ & 3.0 & 0.274 \\
    $r_2{=}[O,2,D]$ & 3.0 & 0.274 \\
    $r_3{=}[O,1,2,D]$ & 2.5 & 0.452 \\
    \end{tabular}}
    \caption{Braess network.}
    \label{fig:braess_network}
\end{subfigure}
\hfill
\begin{subfigure}[b]{0.32\linewidth}
    \centering
    \begin{tikzpicture}[
        every node/.style={circle, draw, thick, minimum size=6mm, font=\tiny, inner sep=0pt},
        >={Stealth[length=2mm]},
        scale=0.85
    ]
        \foreach \r in {0,...,3} {
            \foreach \c in {0,...,3} {
                \node (\r\c) at (\c*1.4, -\r*1.4) {};
            }
        }
        \node[fill=blue!20, font=\tiny\bfseries] at (00) {$O$};
        \node[fill=red!20, font=\tiny\bfseries] at (33) {$D$};

        \foreach \r in {0,...,3} {
            \foreach \c [evaluate=\c as \nc using int(\c+1)] in {0,...,2} {
                \draw[->, thick, blue!50!black] (\r\c) -- (\r\nc);
            }
        }
        \foreach \r [evaluate=\r as \nr using int(\r+1)] in {0,...,2} {
            \foreach \c in {0,...,3} {
                \draw[->, thick, red!50!black] (\r\c) -- (\nr\c);
            }
        }
    \end{tikzpicture}
    \vspace{3mm}

    \caption{Grid DAG ($K{\times}K$; $4{\times}4$ shown).}
    \label{fig:grid_network}
\end{subfigure}
\hfill
\begin{subfigure}[b]{0.32\linewidth}
    \centering
    \includegraphics[width=\linewidth]{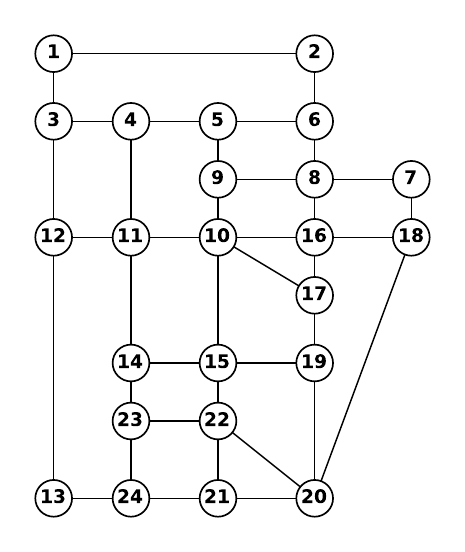}
    \caption{Sioux Falls network.}
    \label{fig:sioux_falls_network}
\end{subfigure}
\caption{\textbf{Test networks for controlled experiments.} (a)~The Braess network is the minimal network with significant route overlap; the table gives its three routes under $\theta=1$. (b)~Grid DAGs provide progressively larger route sets with uniform path depth. (c)~The Sioux Falls benchmark, with node positions and numbering in the standard benchmark layout. Network sizes, cost specifications and route counts are given in the text.}
\label{fig:toy_networks}
\end{figure}
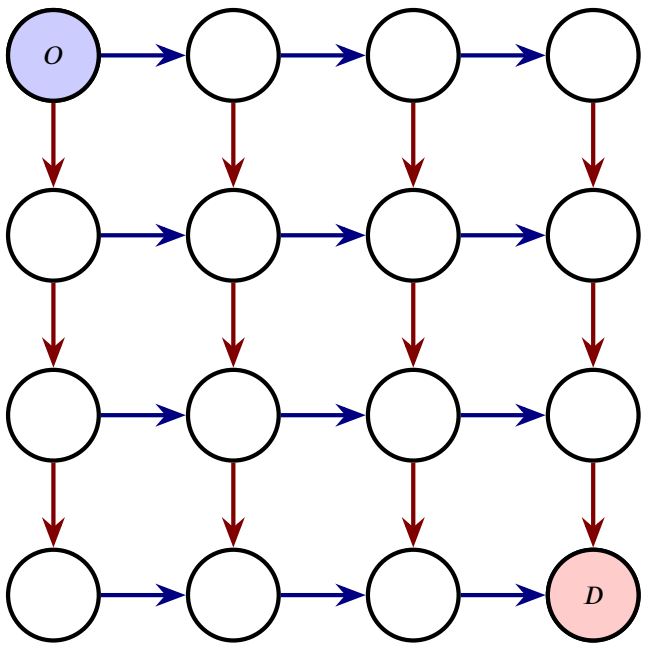
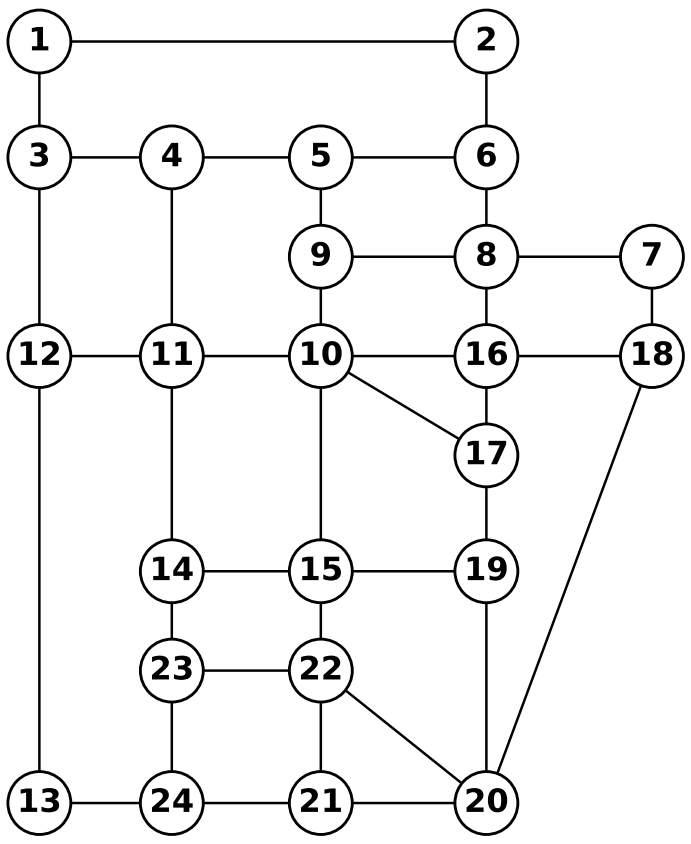

\paragraph{Experimental design.}
We use three complementary test networks.
The \textbf{Braess network} (4 nodes, 5 edges, 3 routes) is the smallest network with significant route overlap: two of its three routes share a common link, providing a minimal test case for the convergence analysis of \Cref{sec:theory}.
The overlap comes from the dashed ``Braess link'' $1 {\to} 2$: routes $r_1 {=} [O,1,D]$ and $r_3 {=} [O,1,2,D]$ share link $O {\to} 1$, and $r_2 {=} [O,2,D]$ and $r_3$ share link $2 {\to} D$.
The \textbf{grid DAGs} ($K \times K$ with all four cardinal directions; Dial's reasonable link restriction ensures DAG structure per OD pair; $K = 3$: 6 routes, $K = 5$: 70 routes for corner-to-corner pairs) provide progressively larger route sets to test scalability of convergence.
For the corner-to-corner pair $(0,0) \to (K{-}1,K{-}1)$ the efficient links are right and down, so the route count is $\binom{2(K{-}1)}{K{-}1}$, and edge costs are drawn $c_e \sim \mathrm{Unif}(0.5, 2.0)$.
The \textbf{Sioux Falls network}~\citep{leblanc1975efficient} (24 nodes, 76 directed links) is the canonical test instance in traffic assignment research~\citep{sheffi1985urban}. Unlike the toy networks it carries realistic Bureau of Public Roads (BPR) link costs, $c_a(x_a) = t_a^0[1 + 0.15(x_a/\mathrm{cap}_a)^4]$ with link-specific free-flow times and capacities, and we use the same eight OD pairs (2-12 reasonable paths after Dial's restriction) wherever it appears. Node positions and numbering in \Cref{fig:sioux_falls_network} follow the standard layout of the Transportation Networks for Research distribution (\Cref{sec:appendix_experiments}), and OD pairs are identified by those node numbers throughout. 
\Cref{fig:toy_networks} illustrates all three: the two toy networks in panels~(a) and~(b), and the Sioux Falls topology in panel~(c).

\paragraph{Computing environment.}
All experiments run on one machine with an AMD EPYC 7643 CPU and a single NVIDIA RTX 6000 Ada Generation GPU ($48$\,GB). Training timings are CPU-only, taken strictly sequentially with PyTorch restricted to one thread, so that objectives and methods are compared under identical conditions. The exceptions are Experiment~8, which uses PyTorch's default threading without controlling background load, so its wall-clock figures are indicative only, and Experiment~2d, whose exact enumeration and accompanying GFlowNet runs use the GPU, the enumeration under a $40$\,GB VRAM budget on the $48$\,GB card and, where it is also timed on the CPU, $32$ threads under a $100$\,GB RAM budget. Individual experiments state only what departs from this.
All experiments use a 2-layer MLP forward policy (hidden width 64 or 128, scaled with network size; Appendix~\ref{sec:appendix_experiments}), trained with the forward-only trajectory balance (TB) loss (\Cref{eq:tb_loss_fwd}) and $\varepsilon$-greedy exploration annealed from 0.3 to 0.05 (0.01 for Experiment~1, which also tests DB and FM).
Route probabilities are evaluated \emph{exactly}: for each enumerated path $r = (s_0, \ldots, s_T)$, we compute $P_{\mathrm{GFlowNet}}(r) = \prod_t \PF(s_{t+1} | s_t)$ directly from the policy network, with no sampling noise.
The evaluation is free of sampling noise but not of arithmetic noise. The KL is accumulated in single precision over the enumerated routes, and once the true divergence is small the sum loses its significant digits to cancellation: measured against a double-precision reference, it is accurate to better than $25\%$ down to ${\approx}10^{-7}$, and below that it returns values of either sign around a floor of ${\approx}4 \times 10^{-8}$. We therefore report a converged run as $\mathrm{KL} < 10^{-7}$ rather than quoting digits the evaluator cannot resolve, and read such entries as ``indistinguishable from the exact target'' rather than as exact zeros.
Full hyperparameters are given in Appendix~\ref{sec:appendix_experiments}.

\begin{enumerate}[leftmargin=*]
    \item \textbf{Experiment~1} tests whether GFlowNet can recover the exact logit route choice distribution (Proposition~\ref{thm:sue_gflownet}), verifies the three-way equivalence (Corollary~\ref{thm:threeway}), and compares training objectives (TB vs.\ DB vs.\ FM) (Proposition~\ref{prop:objective_map});
    \item \textbf{Experiment~2} validates that GFlowNet generalizes beyond additive costs (Remark~\ref{rem:strict_generalization}, Proposition~\ref{thm:strict}): non-additive rewards (turn penalties, road-class diversity) produce distributions outside the additive-cost logit family, and state augmentation is necessary for exact recovery. Experiment~2c adds a non-additive cost drawn from the empirical value-of-reliability literature, travel-time reliability on Sioux Falls, rather than a construction of our own, and Experiment~2d follows that cost up the scale axis to the enumeration frontier, beyond which exact classical loading takes longer than training the sampler;
    \item \textbf{Experiment~3} tests multi-OD generalization (Proposition~\ref{prop:objective_map}): a single shared GFlowNet should simultaneously recover correct distributions for multiple OD pairs, with the learned $\log \hat{Z}(o,d)$ approximating the analytical \revtwo{accessibility};
    \item \textbf{Experiment~4} characterizes the practical operating range of GFlowNet by sweeping the scale parameter $\theta$, measuring how the training budget a target requires grows with its concentration;
    \item \textbf{Experiment~5} tests whether GFlowNet's convergence quality scales gracefully as the route set grows from 6 to $3.5 \times 10^{10}$ routes across progressively larger grid networks;
    \item \textbf{Experiment~6} tests whether logit recovery (Proposition~\ref{thm:sue_gflownet}) extends beyond toy networks to the \textbf{Sioux Falls benchmark} (24 nodes, 76 links, BPR cost functions), the standard test network in traffic assignment research, verifying distributional match on 8 OD pairs and validating the learned $\log Z$ as an accessibility measure;
    \item \textbf{Experiment~7} tests the full data-driven pipeline: observed trajectories $\to$ MaxEnt IRL cost recovery $\to$ logit route generation, comparing feature-based and neural cost parameterizations on both distribution recovery and cost identifiability;
    \item \textbf{Experiment~8} tests contextual conditioning across driver types, comparing a single conditional GFlowNet trained jointly over three driver-type contexts against independently trained per-context models under a matched compute budget (\Cref{sec:exp_context}).
\end{enumerate}

\subsection{Experiment 1: Logit Route Choice Recovery and Cross-Framework Equivalence}
\label{sec:exp_1}

\paragraph{Research question.}
Does a GFlowNet trained from sampled trajectories converge to the exact logit route choice distribution (Proposition~\ref{thm:sue_gflownet}), and do GFlowNet, Soft Value Iteration, and Recursive Logit produce identical distributions as predicted by the three-way equivalence (Corollary~\ref{thm:threeway})?

\paragraph{Setup.}
We train GFlowNet (TB) on the Braess network (3 routes) and the $5 \times 5$ grid DAG (70 routes) with $\theta = 1$, using 3 random seeds.
We also compute route probabilities via five independent methods (Exact Logit by path enumeration, Soft Value Iteration, MaxEnt RL, Recursive Logit, and Path-Size Logit) and measure pairwise KL divergences.

\begin{figure}[width=.99\linewidth,cols=4,pos=t]
\centering
\begin{subfigure}[b]{0.48\textwidth}
    \centering
    \includegraphics[width=\textwidth]{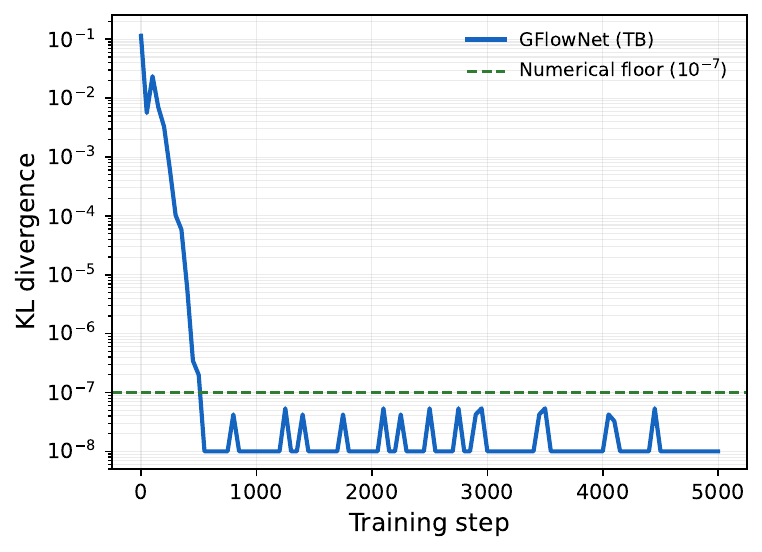}
    \caption{Braess network (3 routes)}
    \label{fig:v1_braess}
\end{subfigure}
\hfill
\begin{subfigure}[b]{0.48\textwidth}
    \centering
    \includegraphics[width=\textwidth]{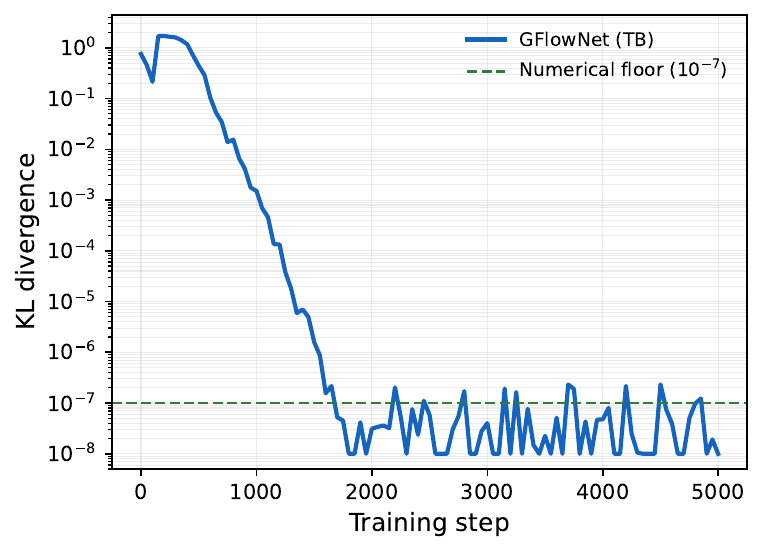}
    \caption{$5 \times 5$ grid DAG (70 routes)}
    \label{fig:v1_grid}
\end{subfigure}
\caption{\textbf{Experiment~1: Logit Route Choice Recovery.} KL divergence from the exact logit route choice distribution over training steps (TB loss). GFlowNet converges to the numerical floor on both networks.}
\label{fig:v1_convergence}
\end{figure}

\paragraph{Results.}
\Cref{fig:v1_convergence} shows KL convergence: GFlowNet reaches the numerical floor on both networks within the first two thousand steps (final values in \Cref{tab:v2_kl}).
The learned $\log \hat{Z}$ matches the analytical value to four significant digits on both networks.
\Cref{tab:v2_kl} confirms the three-way equivalence: Soft VI, MaxEnt RL, Recursive Logit and GFlowNet are all indistinguishable from the exact logit distribution at the numerical floor ($\mathrm{KL} < 10^{-7}$).
Path-Size Logit produces a \emph{different} distribution ($\mathrm{KL} = 1.3 \times 10^{-2}$ on Braess, \revtwo{$1.0 \times 10^{-1}$} on the grid), confirming that it defines a distinct target, not a different computation of the same model.

\begin{table}[width=.99\linewidth,cols=4,pos=b]
\centering
\caption{\textbf{Experiment~1: KL divergence from Exact Logit.} Soft VI, MaxEnt RL, Recursive Logit and GFlowNet all recover the logit route choice distribution (Corollary~\ref{thm:threeway}); PSL defines a distinct distribution. PSL is reported as $\mathrm{KL}(\mathrm{PSL}\,\|\,\mathrm{logit})$, the model-to-target direction used for every method. 
}
\label{tab:v2_kl}
\small
\begin{tabular}{@{}lcc@{}}
\toprule
Method & Braess (3 routes) & $5 \times 5$ Grid (70 routes) \\
\midrule
Soft VI & $< 10^{-7}$ & $< 10^{-7}$ \\
MaxEnt RL & $< 10^{-7}$ & $< 10^{-7}$ \\
Recursive Logit & $< 10^{-7}$ & $< 10^{-7}$ \\
GFlowNet (TB) & $< 10^{-7}$ & $< 10^{-7}$ \\
\midrule
Path-Size Logit & $1.3 \times 10^{-2}$ & $1.0 \times 10^{-1}$ \\
\bottomrule
\end{tabular}
\end{table}

\begin{figure}[width=.99\linewidth,cols=4,pos=t]
\centering
\begin{subfigure}[b]{0.32\textwidth}
    \centering
    \includegraphics[width=\textwidth]{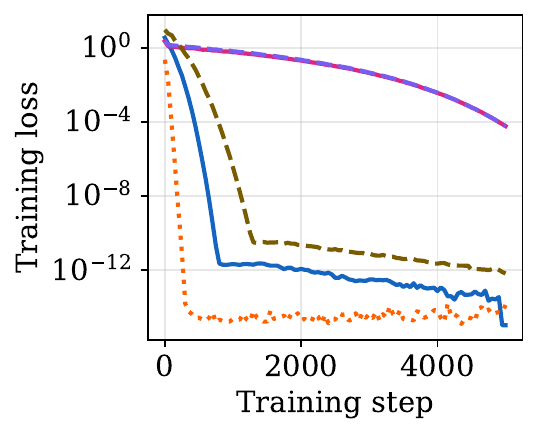}
    \caption{Training loss}
    \label{fig:v3_loss}
\end{subfigure}
\hfill
\begin{subfigure}[b]{0.32\textwidth}
    \centering
    \includegraphics[width=\textwidth]{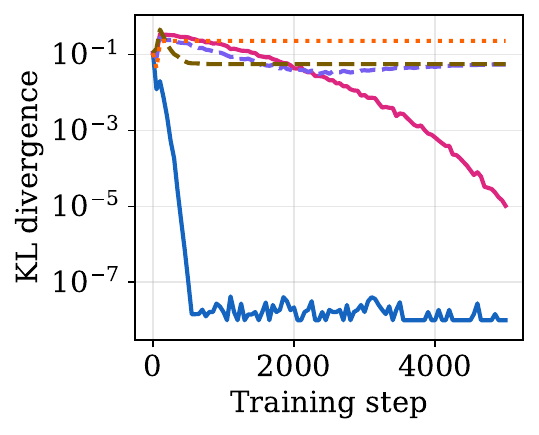}
    \caption{KL divergence}
    \label{fig:v3_kl}
\end{subfigure}
\hfill
\begin{subfigure}[b]{0.32\textwidth}
    \centering
    \includegraphics[width=\textwidth]{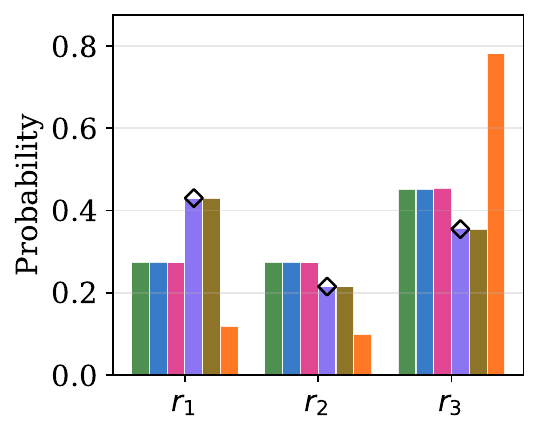}
    \caption{Route probabilities}
    \label{fig:v3_probs}
\end{subfigure}
\\[0.4ex]
\includegraphics[width=0.92\textwidth]{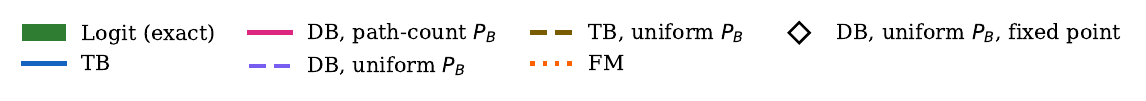}
\caption{\textbf{Experiment~1: Training objectives on the Braess network.} Mean of 5 seeds: TB (forward-only), DB with the path-count backward policy, DB with the uniform backward policy, TB with the uniform backward policy, and FM. (a)~Training loss, each objective's own residual. (b)~KL divergence from the exact logit distribution, floored at $10^{-8}$ for display. (c)~Learned route probabilities against the exact logit distribution. Hollow diamonds mark the closed-form fixed point of DB with the uniform backward policy (\Cref{sec:bg_gflownet}).}
\label{fig:v3_objectives}
\end{figure}

\paragraph{Training objectives on the sequential construction.}
On the Braess network we compare trajectory balance (TB), detailed balance (DB), and flow matching (FM), each with 5 seeds (\Cref{fig:v3_objectives}). TB converges to the logit distribution on every seed. DB with the uniform backward policy converges too, but to the fixed point of \Cref{sec:bg_gflownet}, whose closed form matches the learned route probabilities to within $0.003$ (\Cref{fig:v3_probs}), at a KL of $0.056$ from the logit target against $0.055$ for the closed form. Two controls locate the cause in the backward policy rather than in the locality of DB's gradient. DB with the path-count backward policy reaches the logit target, and TB with the uniform backward policy kept in its loss plateaus where DB did. FM, whose loss on the sequential construction carries no reward term because the shared terminal state carries only the total demand (Appendix~\ref{sec:appendix_per_exp}), drives its loss to zero at a KL far from the target. The result concerns FM on this state space, not flow matching with a reward-carrying boundary in general. A learned backward policy does not help, since any forward policy admits a backward policy and a state flow that satisfy DB on every edge (Appendix~\ref{sec:appendix_unidentified}).
The same holds on the $5 \times 5$ grid (70 routes) and the Sioux Falls OD pair $(5,21)$ (12 routes), with three learning rates and three seeds each. TB reaches the numerical floor in every configuration. DB with the uniform backward policy settles at its closed-form fixed point on both networks, on Sioux Falls only once the extended budget of Appendix~\ref{sec:appendix_extended_db} (60{,}000 steps) lets it arrive there, and DB with the path-count backward policy reaches the target, on Sioux Falls likewise beyond the standard budget (6{,}000 steps). TB with the uniform backward policy plateaus where DB did, and FM does not approach the target at either budget. \Cref{tab:objective_timing} lists the best KL each objective reached and its per-iteration cost, which the backward policy does not change.
A related contrast between link- and route-organized computation is long standing in numerical traffic assignment, where algorithms organized by route, origin, or segment drive the equilibrium gap orders of magnitude lower at a fixed budget than link-flow averaging, although no ordering holds uniformly across networks~\citep{dial2006path, perederieieva2015framework}. The parallel to Experiment~1 is structural. A link-organized formulation carries no route-level quantity and reproduces a route distribution only through added structure, Dial's backward pass there and the path-count backward policy here. It ranks neither formulation, since link-based models with downstream value functions, notably Recursive Logit~\citep{fosgerau2013link}, are themselves an advance over path enumeration. Appendix~\ref{sec:appendix_proofs} develops the analogy for path-based gradient projection.

\paragraph{Computational cost of the three objectives.}
Iterations alone are not an engineering comparison. DB and FM optimize local residuals, so their per-update cost is in principle lower than TB's full-trajectory update, and a recommendation of TB should rest on measured cost. \Cref{tab:objective_timing} therefore reports seconds per iteration, time to fixed KL thresholds, and time to best KL for TB, DB with the uniform and with the path-count backward policy, and FM on the $5 \times 5$ grid and the Sioux Falls OD pair $(5,21)$, with identical batch size and evaluation cadence at the standard budget (8{,}000 steps on the grid, 6{,}000 on Sioux Falls). DB with the uniform policy and FM are also rerun at the extended budget of Appendix~\ref{sec:appendix_extended_db} (80{,}000 and 60{,}000 steps) to verify that their plateaus are not budget artifacts, and the path-count DB run on Sioux Falls continues to the same extended budget (60{,}000 steps). 

\begin{figure}[width=.99\linewidth,cols=4,pos=t]
\centering
\begin{subfigure}[b]{0.48\textwidth}
    \centering
    \includegraphics[width=\textwidth]{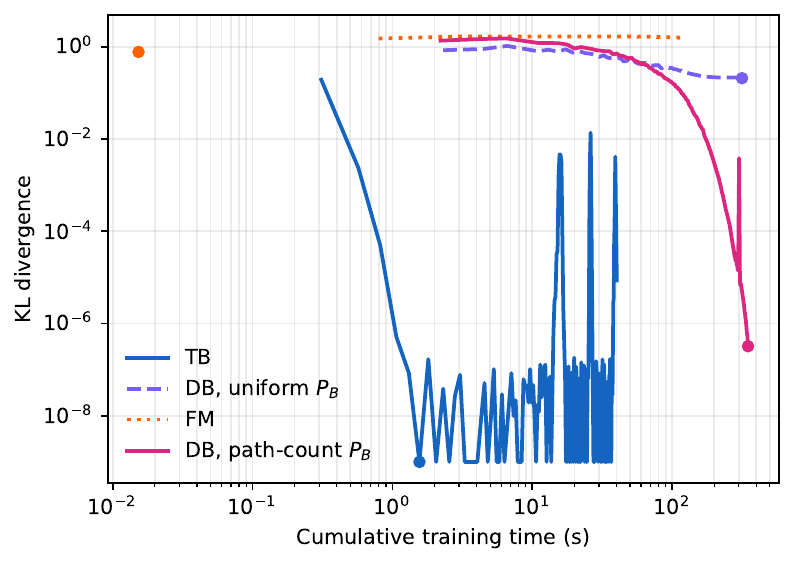}
    \caption{$5 \times 5$ grid}
    \label{fig:objective_timing_grid}
\end{subfigure}
\hfill
\begin{subfigure}[b]{0.48\textwidth}
    \centering
    \includegraphics[width=\textwidth]{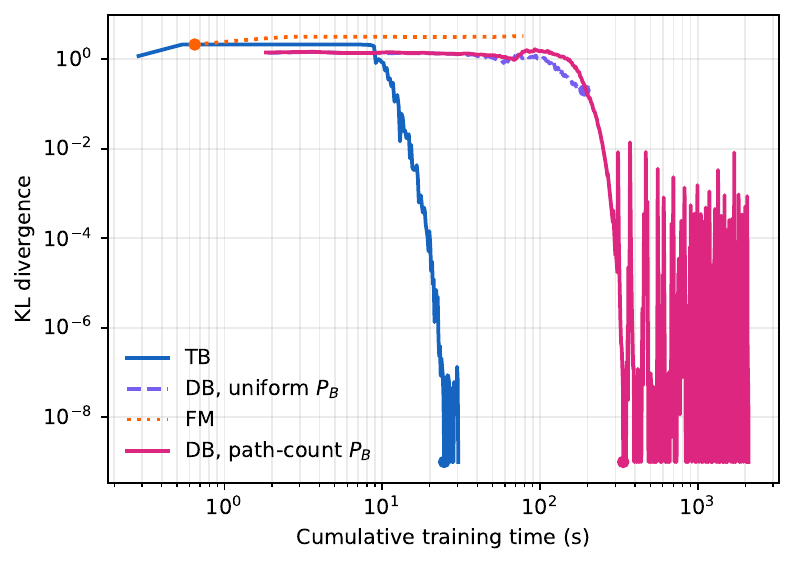}
    \caption{Sioux Falls OD pair $(5,21)$}
    \label{fig:objective_timing_sf}
\end{subfigure}
\caption{\textbf{KL divergence versus cumulative training time.} The sequential timing runs behind \Cref{tab:objective_timing} (best-tuned TB, DB with the uniform and with the path-count backward policy, and FM, one CPU thread) on (a)~the $5 \times 5$ grid and (b)~Sioux Falls OD $(5,21)$, log-log. Markers: each objective's time to its best KL. The Sioux Falls run of DB with the path-count policy continues to the extended budget (60{,}000 iterations). Exact zeros are clipped to $10^{-9}$.}
\label{fig:objective_timing}
\end{figure}

Measured on this benchmark, the per-iteration ordering reverses the naive expectation. TB is the cheapest of the three per iteration, DB costs several times more with either backward policy, and FM sits in between. TB is also the fastest to every KL threshold and reaches the numerical floor within seconds on both networks, whereas DB with the uniform policy and FM never reach even $\mathrm{KL} < 10^{-2}$ at either budget. DB with the path-count policy does converge, and the seconds show what that costs. It needs about two orders of magnitude more wall-clock time than TB on the grid and one order more on Sioux Falls, where it crosses the last thresholds only beyond the standard budget (6{,}000 steps). Measuring in seconds therefore preserves, and strengthens, the ordering by iterations. \Cref{fig:objective_timing} plots the same runs as KL divergence against cumulative training time. Once at the floor, TB's exact KL fluctuates from one evaluation to the next under its fixed learning rate, more on the grid than on Sioux Falls.

\begin{table}[width=.99\linewidth,cols=4,pos=b]
\centering
\caption{\textbf{Computational cost of the three training objectives.} Standard budgets: $8{,}000$ grid iterations, $6{,}000$ on Sioux Falls. ``Iters (s) to KL $\leq \cdot$'' is the iteration, and cumulative second, at which each threshold is first crossed. ``at init.''\ was already satisfied at the first evaluation, ``n.r.''\ not reached. ``Best KL'' is $< 10^{-7}$ below the numerical floor. A $\ddagger$ marks a threshold crossed beyond the standard budget ($6{,}000$ iterations), in the Sioux Falls run of DB with the path-count backward policy, which continues to the extended budget (60{,}000 iterations).}
\label{tab:objective_timing}
\footnotesize
\setlength{\tabcolsep}{3pt}
\begin{tabular}{@{}llrccccrr@{}}
\toprule
 & & \textbf{Median} & \multicolumn{4}{c}{\textbf{Iters (s) to KL $\leq$}} & & \textbf{Time to} \\
\cmidrule(lr){4-7}
\textbf{Network} & \textbf{Obj.} & \textbf{s/iter} & $1$ & $10^{-1}$ & $10^{-2}$ & $10^{-4}$ & \textbf{Best KL} & \textbf{best (s)} \\
\midrule
$5 \times 5$ grid & TB & $0.0050$ & at init. & 100 ($0.57$) & 100 ($0.57$) & 150 ($0.82$) & $< 10^{-7}$ & $1.56$ \\
 & DB, uniform $P_B$ & $0.043$ & at init. & n.r. & n.r. & n.r. & $0.208$ & $316$ \\
 & DB, path-count $P_B$ & $0.043$ & at init. & 2{,}650 ($118$) & 3{,}950 ($175$) & 5{,}950 ($263$) & $3.2 \times 10^{-7}$ & $349$ \\
 & FM & $0.015$ & at init. & n.r. & n.r. & n.r. & $0.77$ & at init. \\
\midrule
Sioux Falls $(5,21)$ & TB & $0.0051$ & 1{,}850 ($9.1$) & 2{,}550 ($12.7$) & 3{,}000 ($15.0$) & 3{,}900 ($19.6$) & $< 10^{-7}$ & $24.7$ \\
 & DB, uniform $P_B$ & $0.035$ & 1{,}450 ($53.3$) & n.r. & n.r. & n.r. & $0.200$ & $191$ \\
 & DB, path-count $P_B$ & $0.035$ & 1{,}850 ($68.4$) & 5{,}850 ($213$) & 7{,}000 ($253$)$^{\ddagger}$ & 8{,}250 ($296$)$^{\ddagger}$ & $< 10^{-7}$ & $337$ \\
 & FM & $0.013$ & n.r. & n.r. & n.r. & n.r. & $2.13$ & $0.6$ \\
\bottomrule
\end{tabular}
\end{table}

\paragraph{Takeaway.}
Proposition~\ref{thm:sue_gflownet}, the three-way equivalence (Corollary~\ref{thm:threeway}), and the objective correspondence (Proposition~\ref{prop:objective_map}) are confirmed. GFlowNet with forward-only TB recovers the exact logit distribution. DB recovers it with the path-count backward policy and converges to $\Rew(r) \prod_t \PB(s_t \mid s_{t+1}) / \Zpart$ with the uniform one. FM, whose boundary on this construction carries no route-level reward, does not recover it at any budget.

\subsection{Experiment 2: Non-Additive Rewards}
\label{sec:exp_4}

Where does true departure from the additive-cost logit family come from, and can GFlowNet capture it?
The answer lies in \emph{reward expressiveness}: non-additive cost structures produce target distributions that lie outside the additive-cost logit family, and GFlowNet's trajectory-level training provides a natural mechanism to recover them.
We test this claim with three progressively harder non-additive features, pairwise turn penalties (Experiment~2a), route-level road-class diversity (Experiment~2b), and travel-time reliability on Sioux Falls (Experiment~2c), and then follow the reliability cost to grids of up to $25 \times 25$, where its exact classical loading is the bottleneck (Experiment~2d).

\subsubsection{Experiment 2a: Pairwise Non-Additivity (Turn Penalties)}
\label{sec:exp_4a}

\paragraph{Research question.}
GFlowNet's reward is not restricted to additive costs (Remark~\ref{rem:strict_generalization}, Proposition~\ref{thm:strict}).
Can GFlowNet recover non-additive target distributions that depend on consecutive link pairs, and how does it compare to Recursive Logit with link-pair conditioning, which was designed for exactly this structure?

\paragraph{Setup.}
We add a turn penalty $\lambda \cdot n_{\mathrm{turns}}(\traj)$ to the cost, producing a non-additive reward $\Rew(\traj) = \exp(-\theta C_\traj - \lambda \cdot n_{\mathrm{turns}}(\traj))$ that depends on the full trajectory, not individual links.
The resulting target distribution $P_{\mathrm{NA}}(r) \propto \Rew(r)$ lies outside the additive-cost logit family: routes with the same total link cost but different numbers of turns receive different probabilities.
Turn penalties depend on pairs of consecutive transitions, which a single-step Markov policy $\PF(s'|s)$ cannot represent; the Recursive Logit model \citep{fosgerau2013link} handles exactly this structure via link-pair conditioning $v(a \mid k)$.
We sweep $\lambda \in \{0, 1.0, 3.0\}$ and compare five methods (\Cref{tab:v7b2}):
(i)~\textbf{Recursive Logit (link-pair)}, the standard transportation model with link-pair conditioning $v(a \mid k)$ \citep{fosgerau2013link};
(ii)~\textbf{GFlowNet}, a TB-trained model whose policy $\PF(s'|s, d)$ is conditioned on arrival direction $d \in \{\textsc{start}, \textsc{right}, \textsc{down}\}$;
(iii)~\textbf{Path-Size Logit} ($\beta = 1$);
(iv)~\textbf{C-Logit} \citep{cascetta1996modified} ($\beta = 1$); and
(v)~\textbf{additive logit} that ignores turn penalties entirely.

\paragraph{Results.}
\Cref{tab:v7b2} reports KL divergences from the exact non-additive distribution.
Recursive Logit with link-pair conditioning and GFlowNet both recover the target at all $\lambda$, each indistinguishable from it at the numerical floor ($\mathrm{KL} < 10^{-7}$), confirming that turn penalties are precisely the pairwise structure Recursive Logit was designed to capture and that GFlowNet matches it.
At $\lambda = 0$ the turn penalty is inactive and the target reduces to the additive logit, which Recursive Logit, GFlowNet and the additive logit itself all reach at the numerical floor; their residuals there reflect finite optimization and enumeration precision. PSL and C-Logit differ from it even at $\lambda = 0$ because their overlap corrections define a distinct target rather than a different computation of the same one, as in Experiment~1.

In contrast, PSL and C-Logit correct for route \emph{overlap} (IIA violation) but assume additive link costs.
At $\lambda = 3$, PSL achieves $\mathrm{KL} = 3.77$ and C-Logit $\mathrm{KL} = 4.39$, comparable to additive logit ($4.89$), because their overlap corrections redistribute probability mass in directions orthogonal to the turn penalty.
We include PSL and C-Logit not to suggest they are inferior (they are designed for the IIA problem, not the non-additive cost problem), but to demonstrate that IIA correction and non-additive cost modeling are orthogonal corrections.

\begin{table}[width=.99\linewidth,cols=4,pos=t]
\centering
\caption{\textbf{Experiment~2a: Non-additive turn penalties.} KL divergence from the exact non-additive distribution on a $5 \times 5$ grid (70 routes). Turn penalties are pairwise: Recursive Logit with link-pair conditioning and GFlowNet both recover the target to the numerical floor, and are bold jointly because they are indistinguishable below the numerical floor rather than ranked. PSL and C-Logit, which correct for route overlap but assume additive costs, fail comparably to the standard logit model. Bold denotes best method per $\lambda$.}
\label{tab:v7b2}
\small
\begin{tabular}{@{}lcc|cc|c@{}}
\toprule
 & \multicolumn{2}{c|}{\textit{Can handle pairwise non-additive}} & \multicolumn{2}{c|}{\textit{IIA correction only}} & \textit{Additive} \\
$\lambda$ & \textbf{RecLogit} & \textbf{GFN} & \textbf{PSL} & \textbf{C-Logit} & \textbf{Logit} \\
\midrule
$0$ & $\mathbf{< 10^{-7}}$ & $\mathbf{< 10^{-7}}$ & $0.104$ & $0.016$ & $< 10^{-7}$ \\
$1$ & $\mathbf{< 10^{-7}}$ & $\mathbf{< 10^{-7}}$ & $0.427$ & $0.573$ & $0.730$ \\
$3$ & $\mathbf{< 10^{-7}}$ & $\mathbf{< 10^{-7}}$ & $3.771$ & $4.387$ & $4.887$ \\
\bottomrule
\end{tabular}
\end{table}

\paragraph{Takeaway.}
GFlowNet and Recursive Logit with link-pair conditioning both recover the non-additive target exactly, while IIA-correcting models (PSL, C-Logit) fail.
The question remains: can GFlowNet recover distributions that depend on \emph{route-level} features beyond the reach of link-pair models?


\subsubsection{Experiment 2b: Route-Level Non-Additivity (Road-Class Diversity)}
\label{sec:exp_4b}

\paragraph{Research question.}
Experiment~2a showed that Recursive Logit with link-pair conditioning recovers pairwise non-additive distributions exactly.
Can GFlowNet recover distributions that depend on \emph{route-level} features beyond the reach of any link-pair model?

\paragraph{Setup.}
Each edge $e$ is assigned a road class $\mathrm{class}(e) \in \{0, 1, 2\}$ (local, collector, arterial), and the penalty is the number of \emph{distinct} road classes used across the entire route:
$\mathrm{diversity}(\traj) = |\{\mathrm{class}(e) : e \in \traj\}|$.
The reward becomes $\Rew(\traj) = \exp(-\theta C_\traj - \beta \cdot \mathrm{diversity}(\traj))$, penalizing routes that mix road classes.
Unlike turn penalties, this feature is genuinely route-level: whether an edge introduces a new class depends on the set of classes seen along the entire preceding trajectory, not just the previous link.
We use the same $5 \times 5$ grid as Experiment~2a (70 routes, $\theta = 1.0$), sweep $\beta \in \{0, 1, 2, 3\}$, and compare three methods (\Cref{tab:exp4b}):
(i)~\textbf{GFlowNet} conditioned on (current node, previous edge class, bitmask of classes seen so far);
(ii)~\textbf{Recursive Logit (link-pair)} given the best available pairwise proxy (penalizing consecutive class transitions); and
(iii)~\textbf{additive logit}.

\begin{table}[width=.99\linewidth,cols=4,pos=b]
\centering
\caption{\textbf{Experiment~2b: Road-class diversity penalty.} KL divergence from the exact route-level distribution on a $5 \times 5$ grid (70 routes). GFlowNet with class-set augmentation recovers the target; Recursive Logit with link-pair conditioning fails because the route-level feature cannot be decomposed into pairwise terms. Bold denotes best method per $\beta$. GFlowNet entries are three-seed medians at the extended budget (12{,}000 steps), each run read at the step where the TB loss first stays below $10^{-5}$ for three consecutive evaluations, the stopping rule analyzed in \Cref{sec:exp_6}.
}
\label{tab:exp4b}
\small
\begin{tabular}{@{}lccc@{}}
\toprule
$\beta$ & \textbf{GFlowNet} & \textbf{RecLogit} & \textbf{Additive Logit} \\
\midrule
$0$   & $1.5 \times 10^{-6}$ & $\mathbf{< 10^{-7}}$ & $\mathbf{< 10^{-7}}$ \\
$1.0$ & $\mathbf{3.9 \times 10^{-6}}$ & $4.0 \times 10^{-1}$ & $1.2 \times 10^{-1}$ \\
$2.0$ & $\mathbf{3.5 \times 10^{-6}}$ & $9.7 \times 10^{-1}$ & $4.7 \times 10^{-1}$ \\
$3.0$ & $\mathbf{2.2 \times 10^{-6}}$ & $1.46$ & $9.8 \times 10^{-1}$ \\
\bottomrule
\end{tabular}
\end{table}

\paragraph{Results.}
\Cref{tab:exp4b} reports KL divergences from the exact route-level distribution.
GFlowNet with class-set augmentation recovers the target at all penalty strengths ($\mathrm{KL} \leq 3.9 \times 10^{-6}$ in the median, worst seed $7.9 \times 10^{-6}$), more than an order of magnitude inside the $10^{-4}$ reliability criterion, and the accuracy does not degrade as the penalty strengthens.
Recursive Logit with link-pair conditioning diverges substantially ($\mathrm{KL}$ up to $1.46$ at $\beta = 3$), and at $\beta = 3$ performs \emph{worse} than additive logit ($0.98$), which ignores the penalty entirely.
The $\beta = 0$ row is the control: with the penalty switched off the target is an ordinary additive logit, the two classical methods reproduce it in closed form, and GFlowNet sits at $1.5 \times 10^{-6}$, its own training error. The separation in the remaining rows is therefore attributable to the route-level feature rather than to any general advantage of the sampler.
The pairwise proxy fails because penalizing each class \emph{transition} is not the same as penalizing class \emph{diversity}: a route alternating between two classes incurs many transitions but uses only two distinct classes.

\paragraph{Takeaway.}
The link-pair proxy here is deliberately handicapped. Penalizing each class \emph{transition} is the best available pairwise approximation to a set-valued feature, and its failure shows what is lost when a route-level feature is forced into pairwise form, not a shortcoming of Recursive Logit itself. A state-augmented Recursive Logit tracking the set of classes seen so far would represent this target exactly. The contrast with GFlowNet is computational rather than representational, since the neural policy covers the augmented state space through function approximation instead of explicit enumeration. Experiments 2a and 2b are controlled diagnostics on a $5\times 5$ grid with penalties we designed ourselves. They establish representational scope and separate IIA correction from non-additive cost modeling, but not that this flexibility is needed on a cost structure of independent empirical standing. Experiment 2c takes up this question.


\subsubsection{Experiment 2c: Travel-Time Reliability on Sioux Falls}
\label{sec:exp_4c}

\paragraph{Research question.}
Travelers demonstrably price the \emph{variability} of travel time, not only its mean. The standard specification of this preference is the mean-standard-deviation route cost $C_r = \mathbb{E}[T_r] + \lambda\,\mathrm{SD}[T_r]$, with empirical reliability ratios $\lambda$ typically estimated in the range from $0.8$ to $1.3$ \citep{jackson1982value, fosgerau2010value, carrion2012value}. Under independent link travel times the mean is link-additive, but $\mathrm{SD}[T_r] = \sqrt{\sum_{a \in r} \sigma_a^2}$ is not, which is why this objective requires specialized algorithms even for the shortest-path problem \citep{khani2015reliable}. The cost is intrinsically non-additive.

\paragraph{Setup.}
We instantiate the mean-standard-deviation cost $C_r = \mathbb{E}[T_r] + \lambda\,\mathrm{SD}[T_r]$ on the Sioux Falls network, over the eight OD pairs and BPR costs fixed in \Cref{sec:experiments} and under the Experiment-2c configuration of \Cref{tab:hyperparams}. Link variability is set by a coefficient of variation $cv_a = \sigma_a / t_a$: constant at $0.30$ on every link, and in a congestion-graded variant $cv_a \in [0.15, 0.45]$, rising as capacity falls so that lower-capacity links are relatively more variable. We sweep $\lambda \in \{0.5, 1.0, 1.5\}$, bracketing the empirical reliability-ratio range $0.8$-$1.3$, with three seeds, evaluated every $200$ steps. The GFlowNet forward policy is augmented with the accumulated variance $S_t = \sum \sigma_a^2$ along the current prefix, the exact sufficient statistic of the mean-standard-deviation objective. This is the same state-augmentation device as in Experiment 2b, now driven by a literature-standard cost.

We compare, by exact KL divergence on the enumerated route set, against (i) the naive additive surrogate $t_a + \lambda\sigma_a$ that would be naively plugged into logit SUE or Recursive Logit, (ii) mean-only logit loading, (iii) a least-squares additive fit to the true route costs, and (iv) the KL-optimal additive floor at two levels. The per-OD floor is reported only as a diagnostic of where non-additivity binds locally. The binding comparison uses a \emph{single} link-cost vector on the network's 76 links, fitted jointly across all eight OD pairs to minimize the total divergence from the eight reliability-based route distributions, since in practice an additive specification has one cost function per network, not one per OD pair.

\paragraph{Results.}
The variance-augmented GFlowNet recovers the reliability target essentially exactly (\Cref{tab:exp4c}). 
The exact $\mathrm{KL}(\mathrm{model}\,\|\,\mathrm{target})$ is $7.5 \times 10^{-7}$ on average at $\lambda = 1.0$, the worst of the 96 runs across the four cost settings is $1.6 \times 10^{-5}$, and the learned $\log \hat{Z}$ matches the analytical \revtwo{accessibility} to a mean absolute error of $1.9 \times 10^{-3}$. 
The naive additive surrogate $t_a + \lambda\sigma_a$ misfits by three to four orders of magnitude. Its $\mathrm{KL}(\mathrm{model}\,\|\,\mathrm{target})$ has mean $1.3 \times 10^{-2}$ at $\lambda = 1.0$, grows from $3.6 \times 10^{-3}$ at $\lambda = 0.5$ to $2.8 \times 10^{-2}$ at $\lambda = 1.5$, and reaches $2.3 \times 10^{-2}$ in the congestion-graded setting. Because $\sum_{a \in r} \sigma_a$ overestimates the route standard deviation $\sqrt{\sum_{a \in r} \sigma_a^2}$, the surrogate can do worse than ignoring reliability altogether. On OD $(1,20)$ at $\lambda = 1.0$ it reaches $4.3 \times 10^{-2}$, against $1.3 \times 10^{-2}$ for mean-only loading.

\begin{table}[width=.99\linewidth,cols=4,pos=b]
\centering
\caption{\textbf{Experiment~2c: travel-time reliability on Sioux Falls.} Exact KL from the reliability-based targets, averaged over the eight OD pairs ($\times$ 3 seeds for GFlowNet). GFlowNet and the additive baselines report reverse $\mathrm{KL}(\mathrm{model}\,\|\,\mathrm{target})$. The jointly fitted additive floor reports forward $\mathrm{KL}(\mathrm{target}\,\|\,\mathrm{model})$, the objective it minimizes.}
\label{tab:exp4c}
\small
\setlength{\tabcolsep}{4pt}
\begin{tabular}{@{}lcccccc@{}}
\toprule
 & \multicolumn{2}{c}{\textbf{GFlowNet}} & \textbf{Naive} & \textbf{Mean-} & \textbf{LS} & \textbf{Joint add.} \\
\textbf{Arm} & mean & max & \textbf{additive} & \textbf{only} & \textbf{fit} & \textbf{floor (fwd.)} \\
\midrule
$cv_a = 0.30$, $\lambda = 0.5$ & $1.3 \times 10^{-6}$ & $1.6 \times 10^{-5}$ & $3.6 \times 10^{-3}$ & $1.8 \times 10^{-3}$ & $5.3 \times 10^{-6}$ & $4.0 \times 10^{-7}$ \\
$cv_a = 0.30$, $\lambda = 1.0$ & $7.5 \times 10^{-7}$ & $8.3 \times 10^{-6}$ & $1.3 \times 10^{-2}$ & $6.8 \times 10^{-3}$ & $2.0 \times 10^{-5}$ & $1.2 \times 10^{-6}$ \\
$cv_a = 0.30$, $\lambda = 1.5$ & $1.2 \times 10^{-6}$ & $1.1 \times 10^{-5}$ & $2.8 \times 10^{-2}$ & $1.5 \times 10^{-2}$ & $4.3 \times 10^{-5}$ & $2.2 \times 10^{-6}$ \\
graded $cv_a$, $\lambda = 1.0$ & $2.1 \times 10^{-7}$ & $4.2 \times 10^{-6}$ & $2.3 \times 10^{-2}$ & $2.3 \times 10^{-2}$ & $1.7 \times 10^{-4}$ & $1.3 \times 10^{-6}$ \\
\bottomrule
\end{tabular}
\end{table}

The jointly fitted network-wide additive floor is structurally positive. Appending the reliability route-cost differences to the within-OD difference-incidence system raises its rank from 18 to 19 for every $\lambda$ and in both coefficient-of-variation settings (\Cref{cor:sf_infeasibility}). Numerically, however, the floor is negligible. The forward $\mathrm{KL}(\mathrm{target}\,\|\,\mathrm{model})$ of the jointly fitted additive model averages $4.0 \times 10^{-7}$-$2.2 \times 10^{-6}$ across the four cost settings, the same order as GFlowNet's own training error (reverse $\mathrm{KL}(\mathrm{model}\,\|\,\mathrm{target})$ $2.1 \times 10^{-7}$-$1.3 \times 10^{-6}$). The per-OD additive floor is reported only as a diagnostic, because six of the eight Dial-restricted route sets are small enough that some per-OD additive cost vector reproduces \emph{any} target exactly. The necessity demonstrated here is \emph{practical}, not representational. The additive family matches the reliability distributions only through a KL-optimal cost vector computable solely from the target distribution itself, an oracle requiring route enumeration, the very problem the link-based formulation is meant to avoid, whereas the variance-augmented GFlowNet attains the same accuracy by training directly from the trajectory-level reward. As in Experiment~2b, a state-augmented Recursive Logit carrying the accumulated variance could represent this target too, so the contrast is computational rather than representational, with function approximation over the augmented state in place of explicit state expansion.

\begin{corollary}[Additive infeasibility of the Sioux Falls reliability targets]
\label{cor:sf_infeasibility}
On the eight Dial-restricted Sioux Falls route sets, $\mathrm{rank}(D) = 18$ while $\mathrm{rank}([D \mid g]) = 19$ for every $\lambda \in \{0.5, 1.0, 1.5\}$ and both coefficient-of-variation settings; by Proposition~\ref{prop:additive_representability}(i), no single link-additive cost vector reproduces the eight reliability route choice distributions exactly, even up to per-OD constants.
\end{corollary}
\paragraph{Takeaway.}

GFlowNet recovers the reliability target to within $1.6 \times 10^{-5}$ with no change of objective, and no single link-additive cost vector reproduces it exactly (Corollary~\ref{cor:sf_infeasibility}), although on these route sets the additive floor is numerically negligible, so the gap is practical rather than representational. The fitted additive surrogates need a caveat: on route sets this small a per-OD least-squares fit comes within $5.3 \times 10^{-6}$-$4.3 \times 10^{-5}$ on the three constant-$cv_a$ settings, and the jointly fitted floor is smaller still (\Cref{tab:exp4c}), so what fails here is the \emph{naive} per-link surrogate, not every additive approximation. Experiment~2d follows the same cost to the scale at which fitting such a surrogate, which requires the enumerated target, stops being available.


\subsubsection{Experiment 2d: A Non-Additive Cost at the Enumeration Frontier}
\label{sec:exp_4d}

\paragraph{Research question.} Experiments~2a-2c evaluate on route sets small enough to enumerate, where a classical path-based computation of the non-additive target remains available and fast. Two things change as the route set grows. First, because $\mathrm{SD}[T_r]$ is not link-additive, no Dial-style backward recursion loads the reliability target exactly: every route prefix carries its accumulated variance as a continuous state, so the exact classical computation must expand prefixes, and its work grows with the number of routes rather than the number of links. Second, that pass writes no route down (at these scales it cannot), so nothing about it is reusable, and every query pays for it again, whereas a GFlowNet is trained once and sampled from thereafter. This experiment measures what a single query costs each method, and what one exact pass costs, over twelve orders of magnitude of route count. We call the scale at which one pass costs more than training the \emph{enumeration frontier}.

\paragraph{Setup.} We instantiate the central cost setting of Experiment~2c ($\lambda = 1.0$, $cv_a = 0.30$) on right/down grid DAGs from $5 \times 5$ (70 routes) to $25 \times 25$ ($3.2 \times 10^{13}$ routes), holding concentration fixed at $\kappa = \theta\sigma_C = 1$ so that scale is the only variable. This choice fixes the GFlowNet's operating point, not the frontier's location: the classical computation's cost is independent of $\theta$, which enters only as a scalar multiple of the accumulated cost. 
%

\emph{The classical computation} runs on a CPU node (32 threads) under a $100$\,GB memory budget, and the identical algorithm runs on the $48$\,GB GPU. Prefixes are grouped by grid position, so each carries two 8-byte scalars (accumulated mean and variance) and each expansion is a scalar addition; layers alternate between two preallocated buffers, and once the two largest layers exceed the budget the computation streams fixed-size subtrees through the same buffers, bounding memory without changing the total work. The pass returns the exact $\log Z$ at every scale it reaches.

\emph{The GFlowNet} is the variance-augmented model of Experiment~2c, trained with trajectory balance (three seeds) on a 48\,GB GPU, with a hidden width of 128, batches of 256 trajectories, learning rates $10^{-3}$ for the policy and $10^{-2}$ for $\log Z$, $\varepsilon$-greedy exploration annealed from $0.3$ to $0.05$, and a step cap growing with scale from $4{,}000$ to $40{,}000$ (\Cref{tab:hyperparams}). Convergence is confirmed by exact $\mathrm{KL} < 10^{-4}$ where the route set can be streamed during training, by a second frontier pass that accumulates model log-probabilities without storing routes, which is the case through $12 \times 12$. Beyond that scale convergence is confirmed instead by a partition-function-free ratio test: under the logit target the residual $d(r) = \log P_{\mathrm{model}}(r) + \theta C_r$ is constant over routes, and its standard deviation over sampled routes converts to a divergence estimate via $\mathrm{KL} \approx \mathrm{std}^2/2$. This check is computed from the policy\'s own samples: it agrees with the exact divergence to about an order of magnitude where both are available (below), and, like any sample-based diagnostic, it cannot see target mass that the policy never samples. Training stops once the governing check passes at two consecutive evaluations, with the ratio test evaluated every $250$ steps and the exact KL every $1{,}000$, and the training time we report is the time at which that rule fires. A run that reaches its step cap without firing it is reported at the cap as a lower bound, with the check not passed. All reported times exclude evaluation. After training, the exact KL is computed by the same streaming pass through $15 \times 15$ and by a bounded-memory variant of it at $18 \times 18$ and $20 \times 20$. Beyond $20 \times 20$ it is not computable.

\begin{figure}[width=.99\linewidth,cols=4,pos=t]
\centering
\begin{subfigure}[b]{0.48\textwidth}
    \centering
    \includegraphics[width=\textwidth]{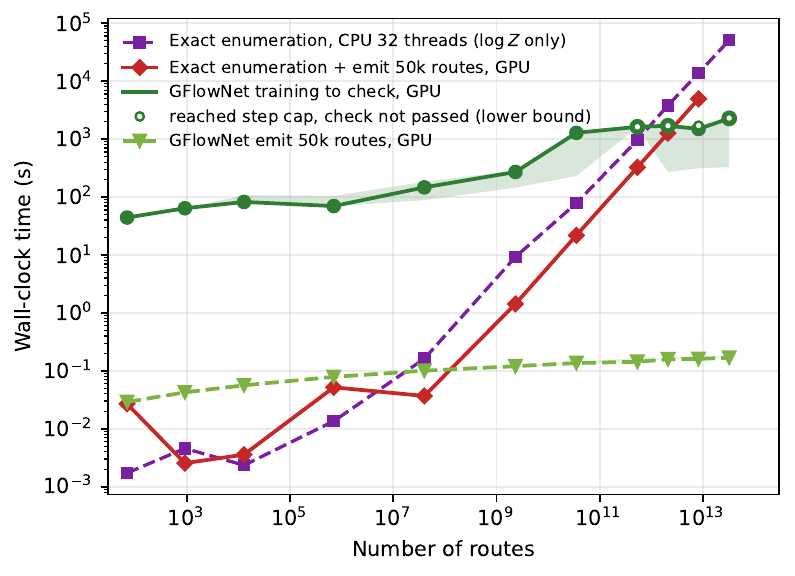}
    \caption{Wall-clock time}
    \label{fig:exp2d_frontier_time}
\end{subfigure}
\hfill
\begin{subfigure}[b]{0.48\textwidth}
    \centering
    \includegraphics[width=\textwidth]{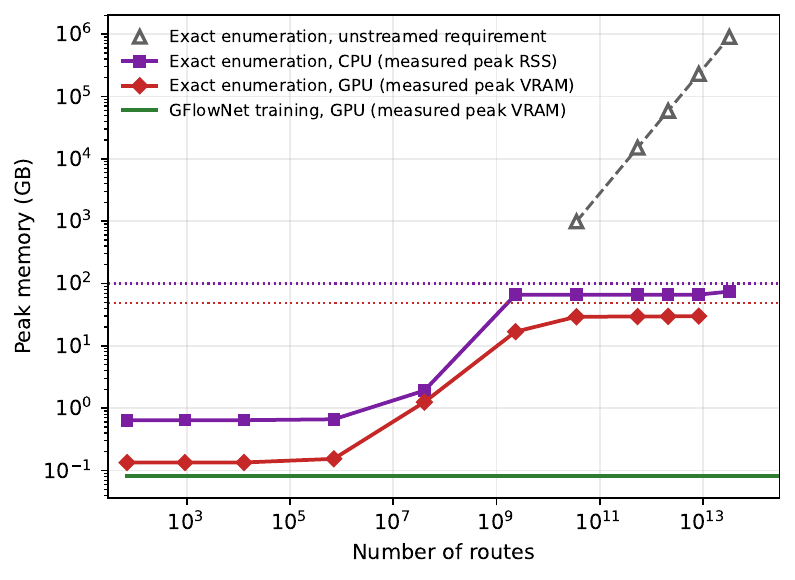}
    \caption{Peak memory}
    \label{fig:exp2d_frontier_memory}
\end{subfigure}
\caption{\textbf{Experiment~2d: exact loading of a non-additive cost vs.\ scale.} Grid DAGs sizes from $5 \times 5$ to $25 \times 25$ under the reliability cost of Experiment~2c. (a)~Time to deliver $50{,}000$ routes.
(b)~Measured peak memory of the same computations.
}
\label{fig:exp2d_frontier}
\end{figure}

\Cref{fig:exp2d_frontier} plots what each method costs to \emph{deliver} a demand of routes, which is not the same as what its cheapest pass costs.

\paragraph{Results.}
\emph{The exact pass is fast while the route set is enumerable, then grows with it.} Enumeration reduces the route set to $\log Z$ and writes no route down. It takes a fraction of a second while fixed overhead dominates and seconds at the largest scales whose two biggest prefix layers still fit in memory, $18 \times 18$ unstreamed and $20 \times 20$ in a few streamed blocks, so up to that scale there is no computational case for amortization on a single OD pair. Beyond it the pass costs a constant few nanoseconds per route, so its time grows in proportion to the route count, from minutes at $22 \times 22$ to hours at $25 \times 25$ (\Cref{fig:exp2d_frontier}, panel a). Memory stays flat throughout because the streamed subtrees never exceed the budget, where the unstreamed layers would need terabytes (\Cref{fig:exp2d_frontier}, panel b). The identical algorithm on the GPU reproduces every $\log Z$ to machine precision and is several times faster once the arrays saturate the device, a constant factor on a cost still linear in the route count.

\emph{The GFlowNet's cost stays within minutes, and every run through $20 \times 20$ passes its convergence check.} All 21 runs at those scales pass the check at two consecutive evaluations, in training times that stay within a band of minutes while the route count grows by nine orders of magnitude (\Cref{fig:exp2d_frontier}, panel a). The spread at $20 \times 20$ comes from the residual test, whose sampled estimate hovers at its threshold for two of the three seeds long after first crossing it. Beyond $20 \times 20$ the rule fires within the step cap in four of twelve runs. The other eight, all three seeds at $22 \times 22$ among them, end at the cap with residuals near the threshold, and the implied KL exceeds the $10^{-4}$ target in six of them. Where the exact KL is computable it agrees with the residual estimate and stays below the target in every run that passed. The six passing runs at $18 \times 18$ and $20 \times 20$ extend the direct check of the residual criterion against the divergence it stands in for to route sets of $10^{9}$ and $10^{10}$, and there the two agree within a factor of about three, so the residual is dependable to an order of magnitude rather than as a precise value. The learned $\log Z$ agrees with an exact reference at every scale in the sweep.

\emph{A pass time is not a delivery time.} The enumeration returns neither a route nor a link flow, only $\log Z$, whereas a GFlowNet rollout emits a link sequence, so \Cref{fig:exp2d_frontier}(a) compares the two methods on a common demand of $50{,}000$ routes. Folding Gumbel-top-$k$ into the last-layer reduction makes the same sweep return $50{,}000$ distinct routes, drawn sequentially without replacement in proportion to $\exp(-\theta C_r)$, at a small constant memory cost and about twice the time. Where the route set is smaller than the demand it returns every route with its exact weight. The trained GFlowNet draws $50{,}000$ independent routes from its learned policy, which matches the target to within the convergence check rather than exactly, in a fraction of a second at every scale, because emission scales with the demand and the path length rather than with the route set. The two outputs differ as samples, because inclusion frequencies without replacement are not $k$ times the route probability, and the panel compares the cost of producing each, one sweep against one batch of rollouts. Enumeration is the cheaper deliverer out to $15 \times 15$. From $18 \times 18$ on the GFlowNet is cheaper by a factor that grows from about ten to tens of thousands, so training to the check repays itself after 179 queries at $18 \times 18$ and 45 at $20 \times 20$, and, charging capped runs at their cap, within a single query from $23 \times 23$ on. Even a run charged at its full step cap repays within a handful of queries at $22 \times 22$.

\paragraph{Takeaway.}
What separates the two methods here is reuse, and it follows from the non-additivity rather than from the scale. The exact pass streams prefixes precisely because the route set does not fit, so it returns $\log Z$ and nothing that can be queried again, and the next demand for routes repeats it in full: at $24 \times 24$ that is more than an hour against a fraction of a second for the trained model. The gap is already an order of magnitude at $18 \times 18$, where one pass still takes seconds, so it does not depend on reaching extreme route counts. For an additive cost the comparison reverses and none of this applies: Dial-style link-based loading does no prefix expansion, its work grows with the number of links rather than the number of routes, and its link splitting probabilities are themselves a reusable sampler, so scale alone never favors GFlowNet there. That no such object is available for the reliability cost is what Corollary~\ref{cor:sf_infeasibility} certifies on Sioux Falls through the rank criterion of Proposition~\ref{prop:additive_representability}: no link-additive cost reproduces those targets, so there are no link splitting probabilities to compute. We have not evaluated the criterion on the grids of this sweep, whose route sets cannot be enumerated beyond $20 \times 20$; what carries over is the mechanism, since $\mathrm{SD}[T_r]$ is not a sum of link terms and the exact pass must expand prefixes. That is why reuse and non-additivity are one argument rather than two. The single-pass crossover is then one measured property of that setting rather than the case for the method: it falls near $10^{12}$ routes on the CPU and $10^{13}$ on the GPU, and it is a wall-clock effect, not a memory limit. Two caveats bound the comparison. The fitted additive surrogate of Experiment~2c is no escape above the crossover, since calibrating it requires the enumerated route-level target. And sampling-based classical alternatives remain viable at mild concentration: self-normalized importance sampling from the uniform route measure has effective sample fraction ${\approx}\,e^{-\kappa^2}$ for near-normal route costs, which is $0.37$ at the $\kappa = 1$ studied here but $2 \times 10^{-4}$ at the calibrated $\kappa \approx 2.9$ of \Cref{sec:exp_6}. Such estimators yield weighted approximations rather than the exact loading tracked here, and GFlowNet's own convergence at those concentrations is governed by the training budget of \Cref{sec:exp_6} and is untested at this scale. \Cref{sec:exp_value} takes up when this flexibility earns its training cost in practice.

\subsection{Experiment 3: Multi-OD Learning with a Shared Policy}
\label{sec:exp_5}

\paragraph{Research question.}
Experiments~1-2 each train a separate GFlowNet for a single origin-destination pair.
In practice, a traffic assignment model must handle \emph{many} OD pairs on the same network simultaneously.
Can a single GFlowNet, with a shared policy network and a context-dependent partition function $\log \hat{Z}(o,d)$, learn correct route distributions for multiple OD pairs at once, and does $\log \hat{Z}(o,d)$ approximate the analytical \revtwo{accessibility} (Proposition~\ref{prop:objective_map})?

\begin{figure}[pos=t]
\centering
\begin{subfigure}[b]{0.30\textwidth}
    \centering
    \includegraphics[width=\textwidth]{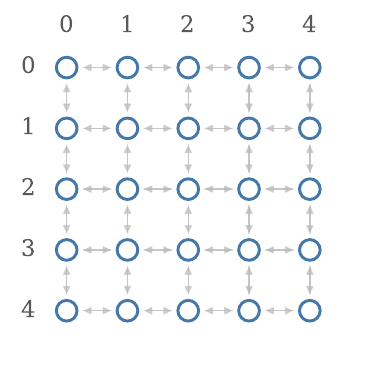}
    \caption{Full 4-direction grid}
    \label{fig:grid_4dir_full}
\end{subfigure}
\hfill
\begin{subfigure}[b]{0.30\textwidth}
    \centering
    \includegraphics[width=\textwidth]{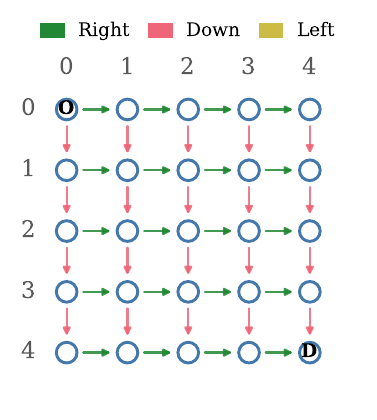}
    \caption{DAG: $(0,0) \to (4,4)$}
    \label{fig:grid_4dir_00_44}
\end{subfigure}
\hfill
\begin{subfigure}[b]{0.30\textwidth}
    \centering
    \includegraphics[width=\textwidth]{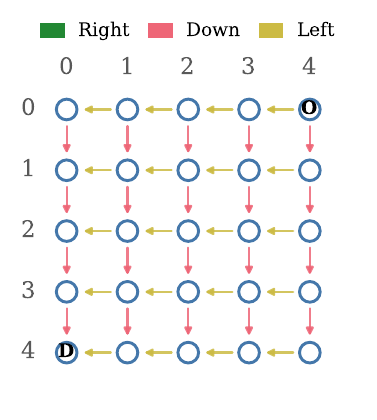}
    \caption{DAG: $(0,4) \to (4,0)$}
    \label{fig:grid_4dir_04_40}
\end{subfigure}
\caption{\textbf{Four-directional grid and Dial's DAG pruning.} (a)~The full $5 \times 5$ grid with all four cardinal directions. (b)~DAG for OD $(0,0) \to (4,4)$: only rightward and downward edges survive. (c)~DAG for OD $(0,4) \to (4,0)$: leftward and downward edges are retained, producing a structurally different DAG from the same network. Nodes are indexed (row, column) by the margins, and O and D mark the origin and destination.}
\label{fig:grid_4dir}
\end{figure}

\paragraph{Setup.}
Unlike the right/down-only grid of Experiments~1-2, this experiment uses a full four-directional grid ($\theta = 1$) where all cardinal movements (right, down, left, up) are available at each node (\Cref{fig:grid_4dir}).
Dial's reasonable link restriction~\citep{dial1971probabilistic} prunes this to a DAG per OD pair: a directed edge $(i,j)$ is retained only if it makes progress both away from the origin and toward the destination, guaranteeing acyclicity while permitting diverse movement directions.
As \Cref{fig:grid_4dir} illustrates, different OD pairs produce structurally different DAGs from the same underlying network.
We select four OD pairs with varying complexity:
\begin{enumerate}[leftmargin=*]
    \item $(0,0) \to (4,4)$: full diagonal traversal, 70 routes (hardest);
    \item $(0,0) \to (2,2)$: short diagonal, 6 routes;
    \item $(0,2) \to (4,4)$: top-center to bottom-right, 15 routes;
    \item $(2,0) \to (4,4)$: center-left to bottom-right, 15 routes.
\end{enumerate}

A single forward policy $\PF(s' | s, o, d)$ is conditioned on origin and destination via one-hot encoding; a shared log-partition network $\log Z_\psi(o, d)$ estimates a separate $Z$ per OD pair.
Training uses round-robin OD selection: each batch samples trajectories from one OD pair, cycling through all four.
With early stopping at $\mathrm{KL} < 10^{-6}$ for 5 consecutive evaluations, training terminates once all OD pairs converge.

\paragraph{Results.}
\Cref{tab:v5_multi_od} reports the per-OD results.
All four OD pairs converge to the numerical floor ($\mathrm{KL} < 10^{-7}$), with the learned $\log \hat{Z}$ matching the analytical $\log Z^*$ to three decimal places.
This is notable because each OD pair receives only a fraction of the gradient updates (round-robin over 4 OD pairs), yet achieves exact recovery, suggesting \emph{positive transfer} through the shared policy network.

\begin{table}[width=.99\linewidth,cols=4,pos=b]
\centering
\caption{\textbf{Experiment~3: Multi-OD results.} A single GFlowNet learns correct distributions for four OD pairs simultaneously, with every per-OD KL below the numerical floor of $10^{-7}$. The learned $\log \hat{Z}$ matches the analytical \revtwo{accessibility} $\log Z^*$ to three decimal places.}
\label{tab:v5_multi_od}
\small
\begin{tabular}{@{}lrrr@{}}
\toprule
\textbf{OD Pair} & \textbf{Routes} & \textbf{Mean KL} & $|\log \hat{Z} - \log Z^*|$ \\
\midrule
$(0,0) \to (4,4)$ & 70 & $< 10^{-7}$ & $< 10^{-3}$ \\
$(0,0) \to (2,2)$ & 6  & $< 10^{-7}$ & $< 10^{-3}$ \\
$(0,2) \to (4,4)$ & 15 & $< 10^{-7}$ & $< 10^{-3}$ \\
$(2,0) \to (4,4)$ & 15 & $< 10^{-7}$ & $< 10^{-3}$ \\
\bottomrule
\end{tabular}
\end{table}

\paragraph{Takeaway.}
A single shared GFlowNet generalizes across OD pairs, and the learned $\log \hat{Z}(o,d)$ \revtwo{matches the analytical accessibility for every OD pair}.

\subsection{Experiment 4: Sensitivity to the Scale Parameter}
\label{sec:exp_6}

\paragraph{Research question.}
The scale parameter $\theta$ in the additive reward $\Rew(r) = \exp(-\theta C_r)$ controls the concentration of the target distribution: small $\theta$ produces near-uniform distributions over routes, while large $\theta$ concentrates mass on the lowest-cost routes.
How does GFlowNet's convergence quality depend on $\theta$, how does the training budget required trade off against concentration, and where on this axis does empirically estimated route choice actually sit?

\paragraph{Setup.}
We train GFlowNet (TB without $P_B$, sequential construction) on the $5 \times 5$ grid DAG over eleven scale parameters, $\theta \in \{0.1, 0.5, 1.0, 1.5, 2.0, 2.2, 2.5, 3.0, 3.5, 4.0, 5.0\}$, with 10 seeds at each $\theta$ and at each of three training budgets ($3{,}000$, $5{,}000$ and $12{,}000$ steps), for $330$ runs in all, under the Experiment-4 configuration of \Cref{tab:hyperparams}, evaluated every $100$ steps. We call $5{,}000$ steps the \emph{standard} budget, the budget of Experiments~2a and 3, and $12{,}000$ steps the \emph{extended} budget. The standard budget is the one against which the concentrated end is judged inadequate below. The grid is denser between $\theta = 2$ and $\theta = 4$ because that is where the calibration below places realistic route choice. Each seed draws its own link costs, so every quantity that depends on the cost realization is measured per seed rather than assumed.
We report the final exact KL divergence, computed over all 70 enumerated routes; the dimensionless concentration $\kappa = \theta \sigma_C$, where $\sigma_C$ is the standard deviation of the enumerated route costs under that seed's realization; and the number of effective routes $e^{H}$, where $H$ is the entropy of the target. A run is called \emph{reliable} when its final exact KL falls below $10^{-4}$, a criterion fixed a priori and three orders of magnitude above the numerical floor (\Cref{sec:experiments}).

\begin{figure}[width=.99\linewidth,cols=4,pos=t]
\centering
\begin{subfigure}[b]{0.32\textwidth}
    \centering
    \includegraphics[width=\textwidth]{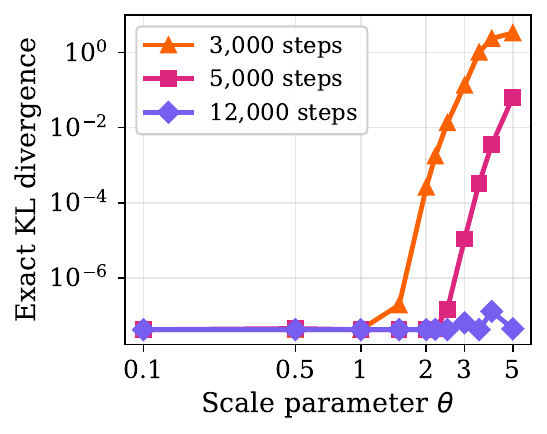}
    \caption{Final KL vs.\ $\theta$}
    \label{fig:v9_kl_theta}
\end{subfigure}
\hfill
\begin{subfigure}[b]{0.32\textwidth}
    \centering
    \includegraphics[width=\textwidth]{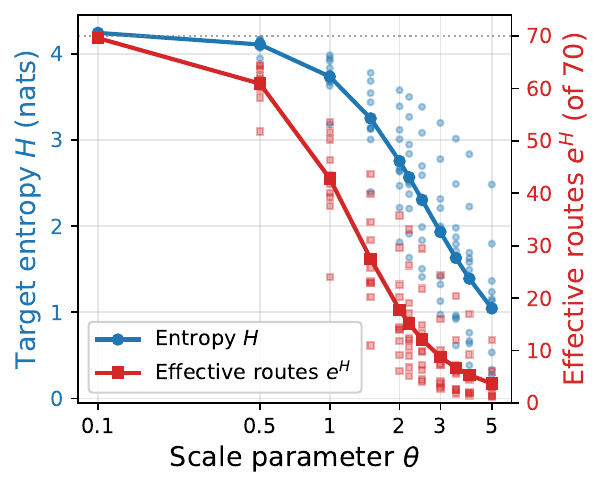}
    \caption{Target concentration}
    \label{fig:v9_concentration}
\end{subfigure}
\hfill
\begin{subfigure}[b]{0.32\textwidth}
    \centering
    \includegraphics[width=\textwidth]{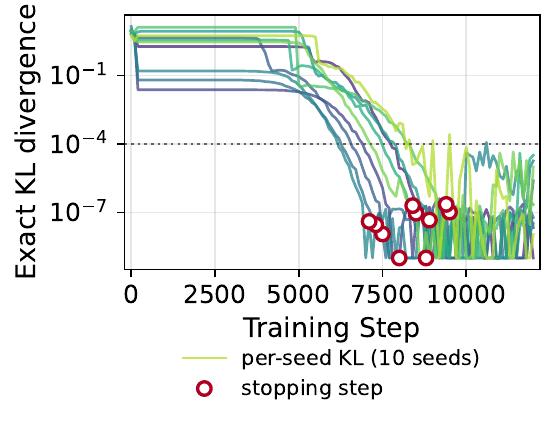}
    \caption{Per-seed KL at $\theta = 5$}
    \label{fig:v9_conv}
\end{subfigure}
\caption{\textbf{Experiment~4: $\theta$ sensitivity.} (a)~Median exact KL over 10 seeds against $\theta$ at three training budgets (3{,}000, 5{,}000 and 12{,}000 steps), each run read at its stopping step. (b)~Target concentration: entropy and effective routes $e^{H}$. (c)~Per-seed KL at $\theta = 5$ over the $12{,}000$-step horizon, circles marking each seed's stopping step.}
\label{fig:v9_theta}
\end{figure}

\paragraph{Results.}
\Cref{fig:v9_theta} reports the results. \Cref{fig:v9_kl_theta} shows the median exact KL against $\theta$ at each of the three budgets, with every run read at the step where the stopping rule fires rather than at its horizon (training halts once the TB loss has stayed below $\tau = 10^{-5}$ for three consecutive evaluations, a causal and deployable test that reads only a quantity the trainer already computes; Appendix~\ref{sec:appendix_stopping} compares it against oracle and plateau rules and varies $\tau$), so a budget label is the horizon \emph{available} and not the number of steps taken; \Cref{fig:v9_concentration} shows how sharply the target concentrates over the same axis; and \Cref{fig:v9_conv} shows the per-seed traces at the most concentrated setting, $\theta = 5$.
Given enough training steps ($12{,}000$), accuracy is flat across the whole axis: every seed meets the criterion at every concentration tested, and the median run sits at the numerical floor throughout. What varies with concentration is the compute required to get there. 
The median stopping step rises monotonically from $500$ at $\theta = 0.5$ to $8{,}450$ at $\theta = 5$, tracking the collapse in effective routes from $69.6$ of 70 at $\theta = 0.1$ to $12.1$ at $\theta = 2.5$ and $3.7$ at $\theta = 5$.
With a limited budget the model fails to reach the target once it concentrates, and it fails gradually rather than at a threshold. With the $3{,}000$-step budget the first losses appear early, at $9$ of $10$ reliable seeds at $\theta = 1.5$ and $5$ of $10$ at $\theta = 2.0$. With $5{,}000$ training steps all ten seeds are still reliable through $\theta = 2.5$, but only $8$, $3$ and $1$ of $10$ succeed at $\theta = 3$, $3.5$ and $4$, and none at $\theta = 5$, whereas $12{,}000$ training steps give all ten reliable at every one of these scales.

The cost at the concentrated end comes from exploration starvation, which is inherent to on-policy
sampling rather than specific to this objective: when the target places nearly all of its mass on a handful
of routes, the overwhelming majority of sampled trajectories carry negligible reward and contribute almost no
gradient signal, so progress depends on rare discovery events whose timing varies by seed. The per-seed
curves in \Cref{fig:v9_conv} show this directly: every seed holds a plateau for the first five to six
thousand steps, then descends abruptly at a seed-dependent time, which is why the standard budget (5{,}000 steps) catches none
of them and the extended budget (12{,}000 steps) catches all ten. The circles mark where the rule halts each run, and the ragged
tails to their right are post-convergence excursions.

\paragraph{Calibration: where does estimated route choice sit on this axis?}
Because $\theta$ carries units of inverse cost, raw $\theta$ values are not comparable across networks (\Cref{sec:bg_dta}), so the comparison with field estimates below is made in the dimensionless $\kappa = \theta \sigma_C$. Enumerating all 70 routes under each seed's link-cost realization gives a mean $\sigma_C$ of $1.06$ over the ten seeds (per-seed range $0.78$-$1.50$), so on this network the $\theta$ axis of \Cref{fig:v9_theta} converts to $\kappa$ through the across-seed mean, $\kappa \approx 1.06\,\theta$, and needs no separate scale. Every $\kappa$ quoted against a $\theta$ below uses that mean. Empirically estimated scale parameters place realistic route choice at the upper edge of the range where every seed is reliable at the standard budget ($5{,}000$ steps). On the Borl\"ange network, Recursive Logit estimation with the error scale normalized to one yields a travel-time coefficient of $-2.45$ per minute, or $-3.20$ with the link-size attribute (\citealp[Table~3]{fosgerau2013link}; re-estimated at $-2.494$ and $-3.060$ for the same two specifications by \citealp[Table~5]{mai2015nested}), i.e., $\theta \approx 2.5$-$3.2\ \mathrm{min}^{-1}$. For the Borl\"ange OD pair in that paper's simulation study, observed path travel times range from $8.8$ to $12.3$ minutes with a mean of $9$ \citep[Section~6.1]{fosgerau2013link}, and approximating the route-cost spread by one quarter of this range ($\sigma_C \approx 0.9$ min) gives $\kappa \approx 2.2$-$2.9$. That interval is computed over observed chosen paths rather than the full route set, so if anything it understates $\kappa$. It overlaps the range the standard budget ($5{,}000$ steps) covers on its own (all 10 seeds reliable through the tested $\kappa = 2.65$ and 8 of 10 at the next tested value, $\kappa = 3.17$), and sits well inside the range covered at the extended budget ($12{,}000$ steps), which is the whole axis. 

\paragraph{Takeaway.}
The fixed point of the objective is the exact logit distribution at every $\theta$ tested, including the most concentrated; what varies across the axis is the training budget needed to reach it, and that requirement grows smoothly with concentration rather than jumping at a boundary. Plain on-policy TB, given a horizon that contains the requirement and a rule that stops once it is met, reaches the target at every concentration tested.

\subsection{Experiment 5: Scalability with Network Size}
\label{sec:exp_7}

\paragraph{Research question.}
Experiments~1, 2a, 2b, 3 and 4 use networks with at most 70 routes (the $5 \times 5$ grid).
How does GFlowNet's convergence quality scale as the route set grows exponentially with network size?

\paragraph{Setup.}
We train GFlowNet (TB) on right/down $K \times K$ grid DAGs for $K \in \{3, 5, 7, 9, 12, 15, 18, 20\}$, from 6 to $3.5 \times 10^{10}$ routes between the corner OD pair, under the protocol of Experiment~2d (\Cref{sec:exp_4d}) with the additive link-time cost. Concentration is held at $\kappa = \theta\sigma_C = 1$ by setting $\theta$ per grid from the spread of route costs, so that scale is the only variable. The policy is the Markov forward policy $P_F(s_{t+1} \mid s_t)$ over the current node with hidden width 128, trained with batches of 256 trajectories at the Experiment~2d learning rates and $\varepsilon$ schedule (\Cref{tab:hyperparams}), and training stops at the Experiment~2d convergence check, exact $\mathrm{KL} < 10^{-4}$ at two consecutive evaluations through $12 \times 12$ and the partition-function-free ratio test beyond, at the Experiment~2d evaluation cadence, within the step caps of \Cref{tab:hyperparams}. After training, the exact KL and the exact $\log Z$ are computed at every scale, by the streaming pass through $15 \times 15$ and by its bounded-memory variant at $18 \times 18$ and $20 \times 20$. We report the mean over 3 seeds.

\paragraph{Results.}
\Cref{tab:v10} reports the results. Every seed at every scale passes the check before its step cap, within $5{,}000$ steps. The exact KL of the trained sampler sits at the numerical floor through $9 \times 9$ and stays below $10^{-4}$ at every scale, and the learned $\log Z$ matches the exact value to within $10^{-3}$ throughout. Training time to the check grows from about $20$\,s on the $3 \times 3$ grid to about $154$\,s on the $20 \times 20$ grid while the route set grows by ten orders of magnitude, because the policy is evaluated per node and the trajectory length grows only linearly in $K$.

\begin{table}[width=.99\linewidth,cols=6,pos=b]
\centering
\caption{\textbf{Experiment~5: Scalability.} GFlowNet (TB) under the Experiment~2d protocol on right/down grids from 6 to $3.5 \times 10^{10}$ routes at $\kappa = 1$. Mean exact KL and mean $|\log \hat{Z} - \log Z^*|$ over 3 seeds, with the steps and training time to the check as medians over seeds. KL below the numerical floor is reported as $< 10^{-7}$.}
\label{tab:v10}
\small
\begin{tabular}{@{}rrrrrr@{}}
\toprule
\textbf{Grid} & \textbf{Routes} & \textbf{Mean KL} & $|\log \hat{Z} - \log Z^*|$ & \textbf{Steps} & \textbf{Time (s)} \\
\midrule
$3 \times 3$ & 6 & $< 10^{-7}$ & $1.2 \times 10^{-5}$ & 3{,}001 & 20 \\
$5 \times 5$ & 70 & $< 10^{-7}$ & $1.5 \times 10^{-5}$ & 3{,}001 & 33 \\
$7 \times 7$ & 924 & $< 10^{-7}$ & $6.4 \times 10^{-6}$ & 2{,}001 & 31 \\
$9 \times 9$ & 12{,}870 & $< 10^{-7}$ & $1.1 \times 10^{-5}$ & 3{,}001 & 63 \\
$12 \times 12$ & 705{,}432 & $8.7 \times 10^{-6}$ & $2.6 \times 10^{-5}$ & 2{,}001 & 58 \\
$15 \times 15$ & $4.0 \times 10^{7}$ & $2.3 \times 10^{-5}$ & $2.9 \times 10^{-5}$ & 2{,}251 & 81 \\
$18 \times 18$ & $2.3 \times 10^{9}$ & $6.0 \times 10^{-5}$ & $6.1 \times 10^{-5}$ & 3{,}251 & 150 \\
$20 \times 20$ & $3.5 \times 10^{10}$ & $4.7 \times 10^{-5}$ & $8.1 \times 10^{-5}$ & 3{,}251 & 154 \\
\bottomrule
\end{tabular}
\end{table}

\paragraph{Takeaway.}
With a stopping rule and the exact evaluators of Experiment~2d, GFlowNet recovers the additive logit target to the convergence check at every scale tested, and the cost of doing so is set by the path length rather than by the size of the route set. Scaling to real road networks, with thousands of nodes and cyclic topology, remains an open challenge.

\subsection{Experiment 6: Sioux Falls Benchmark Network}
\label{sec:exp_8}

\paragraph{Research question.}
Apart from the Sioux Falls arms of Experiments~1 and 2c, Experiments~1-5 use small networks with uniform random or hand-specified edge costs.
Does logit recovery (Proposition~\ref{thm:sue_gflownet}) hold on a realistic benchmark with standard traffic engineering cost functions?
The \textbf{Sioux Falls network}~\citep{leblanc1975efficient} (24 nodes, 76 directed links) is the canonical test instance in traffic assignment research, used extensively for validating stochastic loading algorithms~\citep{sheffi1985urban}.
Unlike our toy networks, its link cost functions follow the Bureau of Public Roads (BPR) formula $c_a(x_a) = t_a^0 \left[1 + 0.15 \left(\frac{x_a}{\text{cap}_a}\right)^4\right]$, which depends on link-specific free-flow travel times $t_a^0$ and capacities $\text{cap}_a$.
We evaluate GFlowNet on this benchmark to test whether logit recovery generalizes to realistic, heterogeneous cost structures and whether the learned $\log Z$ provides a meaningful accessibility measure across OD pairs with varying connectivity.

\paragraph{Setup.}
We select 8 OD pairs with varying route set sizes (2-12 reasonable paths) and DAG complexities (6-22 nodes after Dial's restriction).
The topology is shown in \Cref{fig:sioux_falls_network}, with the geographic layout from the standard benchmark distribution~\citep{leblanc1975efficient}.
For each OD pair, we compute the exact logit route choice distribution with $\theta = 1.0$ using BPR costs at free-flow conditions, then train a separate GFlowNet using the same forward-only TB loss and 2-layer MLP architecture as in Experiment~1, with 128 hidden units, three random seeds (42, 123, 456), and early stopping when $\mathrm{KL} < 10^{-6}$ for 5 consecutive evaluations.

\begin{figure}[width=.99\linewidth,cols=4,pos=t]
\centering
\begin{subfigure}[b]{0.60\textwidth}
    \centering
    \includegraphics[width=\textwidth]{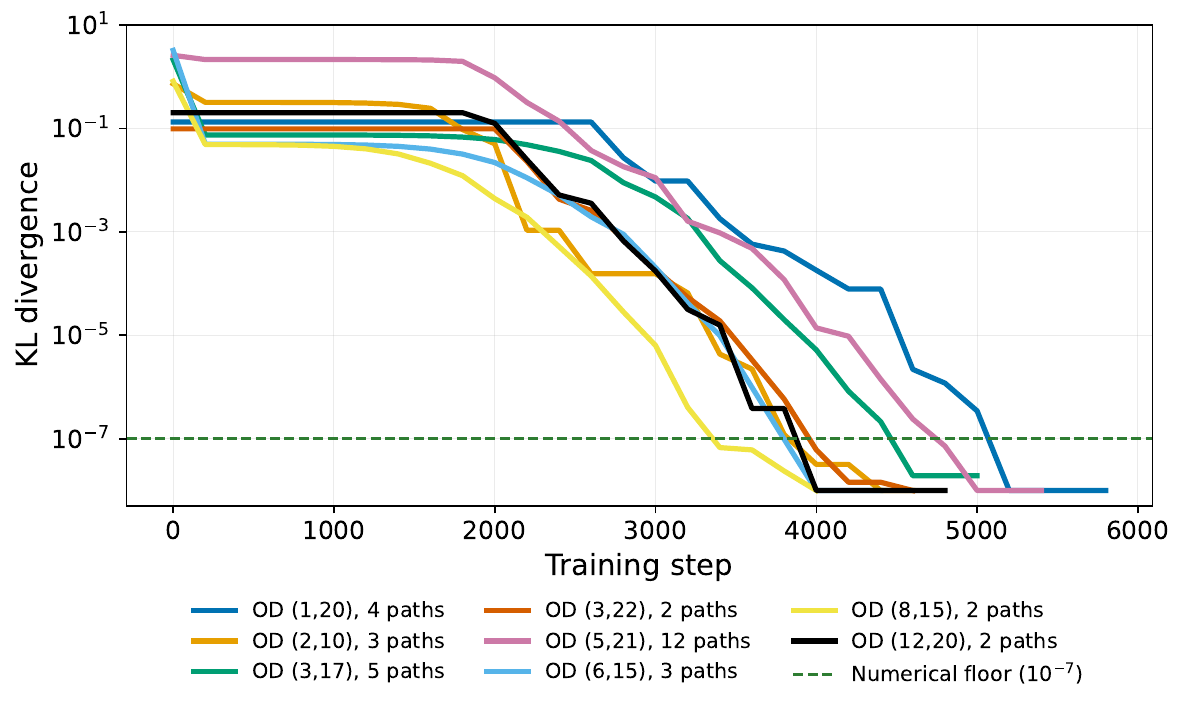}
    \caption{KL convergence for 8 OD pairs}
    \label{fig:sf_convergence}
\end{subfigure}
\hfill
\begin{subfigure}[b]{0.38\textwidth}
    \centering
    \includegraphics[width=\textwidth]{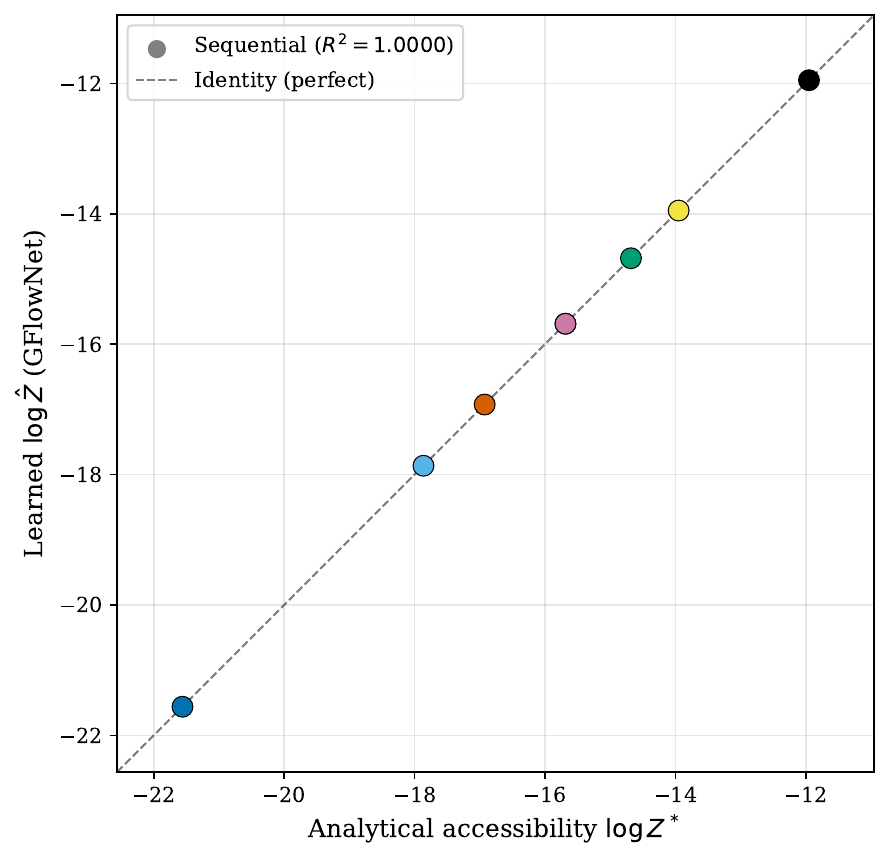}
    \caption{Learned $\log \hat{Z}$ vs.\ analytical $\log Z^*$}
    \label{fig:sf_logz}
\end{subfigure}
\caption{\textbf{Experiment~6: Sioux Falls benchmark.} (a)~KL convergence curves for all 8 OD pairs (log scale). GFlowNet reaches the numerical floor ($\mathrm{KL} < 10^{-7}$) on all pairs. (b)~Learned partition function $\log \hat{Z}$ vs.\ analytical \revtwo{accessibility} $\log Z^*$ ($R^2 > 0.999$).}
\label{fig:sf_results}
\end{figure}

\paragraph{Results.}
\Cref{tab:sf_results} and \Cref{fig:sf_results} report the per-OD results.
All 8 OD pairs converge below the numerical floor on every seed: every one of the 24 runs ends at $\mathrm{KL} < 10^{-7}$, the numerical floor (\Cref{sec:experiments}), and several return its clamped zero. The evaluator is single precision, so these are statements of indistinguishability from the exact target rather than measurements of how far below $10^{-7}$ the divergence lies.
The most complex pair, $(5, 21)$ with 12 routes traversing 22 nodes, reaches that limit on all three seeds.
The $\log \hat{Z}$ estimates match the analytical \revtwo{accessibility} ($R^2 > 0.999$).

\begin{table}[width=.99\linewidth,cols=4,pos=b]
\centering
\caption{\textbf{Experiment~6: Sioux Falls benchmark results.} GFlowNet (TB) recovers the exact logit route choice distribution on all 8 OD pairs to the numerical floor ($\mathrm{KL} < 10^{-7}$; \Cref{sec:experiments}). The learned $\log \hat{Z}$ matches the analytical \revtwo{accessibility} ($R^2 > 0.999$).}
\label{tab:sf_results}
\small
\begin{tabular}{@{}lrr r r r@{}}
\toprule
\textbf{OD pair} & \textbf{Routes} & \textbf{DAG} & \textbf{Final KL} & $\log \hat{Z}$ & $\log Z^*$ \\
\midrule
$(1, 20)$  & 4  & 15 & $< 10^{-7}$ & $-21.560$ & $-21.560$ \\
$(5, 21)$  & 12 & 22 & $< 10^{-7}$         & $-17.864$ & $-17.864$ \\
$(3, 17)$  & 5  & 10 & $< 10^{-7}$ & $-16.925$ & $-16.926$ \\
$(6, 15)$  & 3  & 8  & $< 10^{-7}$ & $-13.950$ & $-13.951$ \\
$(2, 10)$  & 3  & 7  & $< 10^{-7}$         & $-14.682$ & $-14.682$ \\
$(12, 20)$ & 2  & 6  & $< 10^{-7}$         & $-15.686$ & $-15.687$ \\
$(8, 15)$  & 2  & 6  & $< 10^{-7}$         & $-11.951$ & $-11.951$ \\
$(3, 22)$  & 2  & 7  & $< 10^{-7}$ & $-15.687$ & $-15.687$ \\
\midrule
\multicolumn{3}{@{}l}{\textbf{Mean}} & $< 10^{-7}$ & \multicolumn{2}{c}{$R^2 > 0.999$} \\
\bottomrule
\end{tabular}
\end{table}

\paragraph{Log $Z$ as an accessibility measure.}
\Cref{fig:sf_logz} plots the learned $\log \hat{Z}$ against the analytical \revtwo{accessibility} $\log Z^* = \log \sum_r \exp(-\theta C_r)$ for all 8 OD pairs.
The correlation is near-perfect ($R^2 > 0.999$, MAE $= 0.0001$), confirming that the GFlowNet's partition function learns a faithful representation of the classical accessibility measure.
The \revtwo{accessibility} values span a wide range ($-21.6$ to $-12.0$), reflecting the heterogeneity of the Sioux Falls network: OD pair $(8, 15)$ has the highest accessibility (short distance, low BPR costs), while $(1, 20)$ has the lowest (long traversal across the network).
This validates the theoretical prediction (\Cref{sec:theory}) that the learned $\log Z$ can serve as a neural, data-driven analog of the accessibility measures used in transportation planning.

\paragraph{Takeaway.}
The theoretical equivalences (Proposition~\ref{thm:sue_gflownet}) extend to the standard traffic assignment benchmark with realistic BPR costs, and the learned $\log Z$ provides a faithful accessibility measure ($R^2 > 0.999$).

\subsection{Experiment 7: Data-Driven Route Choice via IRL}
\label{sec:exp_9}

\paragraph{Research question.}
All prior experiments assume known link cost functions.
In practice, link performance functions are unobserved and must be estimated from data.
There is a potential in combining GFlowNet with Inverse Reinforcement Learning (IRL) to learn the cost function directly from data \citep{choi2021trajgail}.
We test the full data-driven pipeline: observed trajectories $\to$ IRL cost learning $\to$ logit route generation.
Three questions arise: (i)~can the pipeline recover accurate \emph{route choice distributions}, (ii)~can it recover the underlying \emph{link cost parameters}, and (iii)~can a neural network learn the cost function \emph{without knowing its functional form}?
As we show, these questions have strikingly different answers depending on the cost parameterization.

\paragraph{Setup.}
We use the Sioux Falls network (24 nodes, 76 links) with the same 8 OD pairs as Experiment~6.
The experiment follows a three-step pipeline.
\begin{itemize}[leftmargin=*]
  \item \emph{Step~1 (data generation)}: for each sample size $N \in \{50, 200, 1000\}$ and 3 random seeds, we draw $N$ trajectories per OD pair from the ground-truth logit distribution whose link costs are the BPR free-flow travel times.
  \item \emph{Step~2 (IRL training)}: we train MaxEnt IRL \citep{ziebart2008maximum} on the sampled trajectories to learn a cost function $\hat{c}(u,v)$, comparing three parameterizations:
  \begin{enumerate}[nosep,leftmargin=*]
    \item \textbf{Feat-IRL(ff)} (1 parameter): $c(u,v) = w \cdot t^0_{uv} / \sigma_t$, where $t^0_{uv}$ is the free-flow travel time and $\sigma_t$ its standard deviation across the links of the routing DAGs. Since the true cost at zero flow \emph{is} $t^0_{uv}$, this model class contains the ground truth.
    \item \textbf{Feat-IRL(ff,cap)} (2 parameters): $c(u,v) = w_1 \cdot t^0_{uv}/\sigma_t + w_2 \cdot \mathrm{cap}_{uv}/\sigma_c$, adding link capacity. At zero flow, capacity should be irrelevant, so we expect $w_2 \approx 0$.
    \item \textbf{Neural-IRL(ff,cap)} (105 parameters): $c(u,v) = \mathrm{MLP}(\boldsymbol{f}(u,v))$, a two-hidden-layer network (8-8-1, ReLU, Softplus output) mapping the same normalized features to a positive scalar cost.
  \end{enumerate}
  The linear models (items 1-2) are trained with LBFGS (convex, guaranteed convergence) and $\ell_2$ regularization (weight $10^{-3}$); Neural-IRL uses Adam with cosine annealing ($\eta_0 = 3 \times 10^{-3} \to \eta_{\min} = 10^{-5}$) and lighter regularization (weight $10^{-4}$).
  Features are normalized by dividing by their standard deviation, without centering, to preserve the additive path-cost structure.
  \item \emph{Step~3 (evaluation)}: we plug the learned costs $\hat{c}$ into the logit route choice formula, analytically enumerating all routes per OD pair to obtain $\hat{P}(r) = \exp\!\bigl(-\theta \textstyle\sum_{e \in r} \hat{c}_e\bigr) / Z$.
  Because both the predicted and ground-truth distributions are computed analytically (no sampling is involved), this isolates IRL quality from GFlowNet approximation error.
  A final closure check then replaces the analytical loading with a trained sampler: for each IRL seed we train a GFlowNet (TB, the Experiment~6 protocol) on the learned costs and compare its route distribution to both the learned-cost logit target and the ground truth.
  We report:
  \begin{enumerate}[nosep,leftmargin=*]
    \item \textbf{KL divergence} between the predicted and ground-truth logit distributions;
    \item \textbf{scale-shift invariant $R^2$} between learned and true link costs;
    \item \textbf{learned feature weights} for the linear models.
  \end{enumerate}
\end{itemize}
We also compare against an \textbf{empirical baseline} that estimates route probabilities from observed trajectory frequencies (a first-order Markov chain fitted to the same trajectories is a distinct estimator: it converges to the same probabilities as $N$ grows because the additive-cost logit model that generated the data is itself Markov on the DAG (\Cref{prop:db_stoch}), and at $N = 1000$ it reaches KL $1.6 \times 10^{-3}$ against $1.7 \times 10^{-3}$ for the route-frequency estimate reported here).

\begin{figure}[width=.99\linewidth,cols=4,pos=t]
\centering
\includegraphics[width=0.65\textwidth]{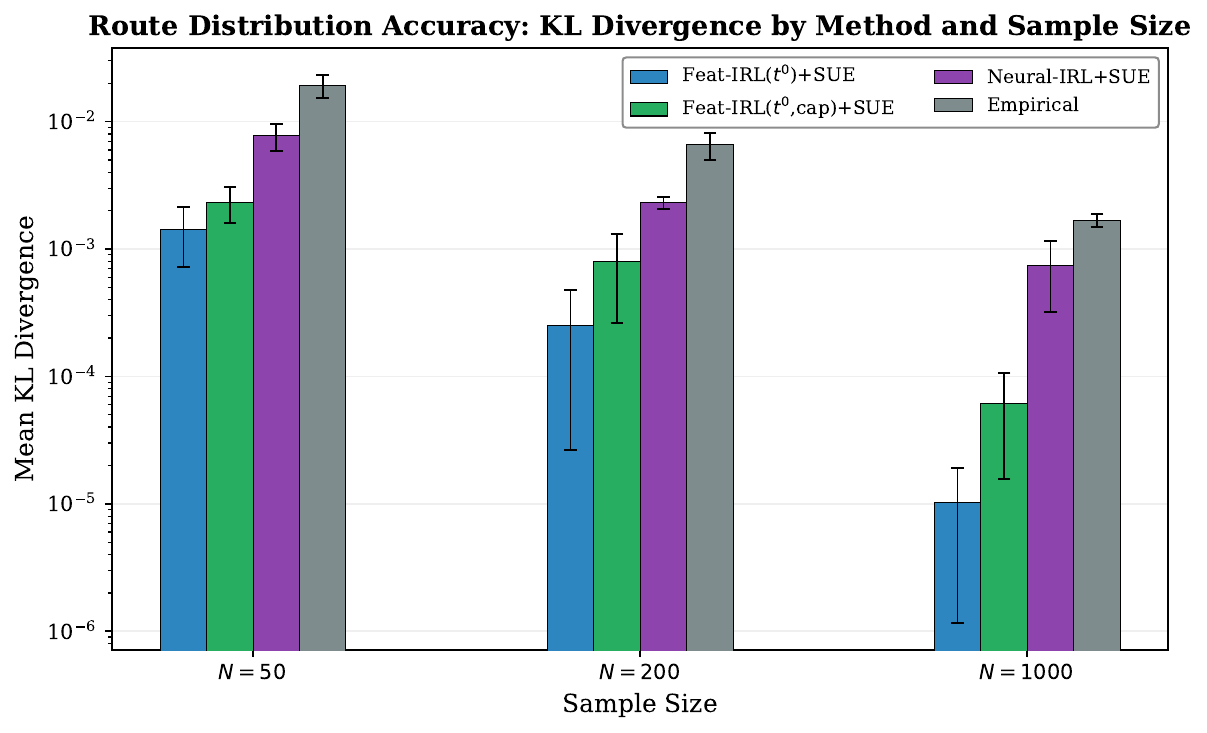}
\caption{\textbf{Experiment~7: KL divergence vs.\ sample size.} Feature-based IRL methods (blue, green) achieve the lowest KL divergence at all sample sizes, followed by Neural-IRL (purple) and the empirical baseline (gray). At $N = 1000$, Neural-IRL surpasses the empirical baseline by a factor of $2.3\times$. Note the log scale.}
\label{fig:irl_kl}
\end{figure}

\paragraph{Results 1: distribution recovery.}
\Cref{fig:irl_kl} reports mean KL divergence from the true logit distribution across all OD pairs for each method and sample size.
The central finding is that all IRL-based methods recover the route choice \emph{distribution} with high accuracy.
The feature-based methods achieve the lowest KL: Feat-IRL(ff) reaches KL $= 1.0 \times 10^{-5}$ at $N = 1000$ because its 1-parameter model class contains the exact ground truth.
Feat-IRL(ff,cap) achieves KL $= 6.1 \times 10^{-5}$, only marginally worse due to the additional capacity parameter absorbing small amounts of finite-sample noise.
Neural-IRL achieves KL $= 7.4 \times 10^{-4}$ at $N = 1000$, surpassing the empirical baseline ($1.7 \times 10^{-3}$) by a factor of $2.3\times$ despite having only 105 parameters, indicating that the network successfully learns a meaningful cost function without explicit specification of the functional form.

\paragraph{Results 2: cost identifiability.}
\Cref{tab:irl_costs} reveals that distribution recovery and cost recovery are fundamentally different problems.
Feat-IRL(ff) achieves $R^2 = 1.000$ across all sample sizes and seeds, because its single free parameter multiplies exactly the feature that generated the data, so a scale-invariant $R^2$ equals one for any nonzero weight by construction; identification is shown instead by the weight itself, which converges to within $0.5\%$ of the true value by $N = 1000$ (\Cref{tab:irl_weights}).
Feat-IRL(ff,cap) also achieves $R^2 = 1.000$, with the capacity weight converging to $w_2 \approx 0$ (mean $0.006 \pm 0.007$ at $N = 1000$), correctly identifying that capacity does not influence free-flow costs.
Neural-IRL achieves $R^2 = 0.996 \pm 0.004$ at $N = 1000$ ($\rho = 0.978$) with 105 parameters, because the MLP architecture implicitly regularizes by mapping through a low-dimensional feature bottleneck (the same two-dimensional input as Feat-IRL(ff,cap)).

\begin{table}[width=.99\linewidth,cols=4,pos=b]
\centering
\caption{\textbf{Experiment~7: Cost recovery.} Scale-shift invariant $R^2$ between learned and true BPR costs. Feature-based IRL recovers the costs exactly up to scale and shift ($R^2 = 1.000$), as its linear-in-features parameterization implies, and Neural-IRL achieves $R^2 \geq 0.97$ without knowing the functional form. Mean $\pm$ std over 3 seeds.}
\label{tab:irl_costs}
\small
\begin{tabular}{@{}lcccc@{}}
\toprule
\textbf{Method} & \textbf{Params} & $N = 50$ & $N = 200$ & $N = 1000$ \\
\midrule
\textbf{Feat-IRL(ff)} & \textbf{1} & $\mathbf{1.000 \pm 0.000}$ & $\mathbf{1.000 \pm 0.000}$ & $\mathbf{1.000 \pm 0.000}$ \\
Feat-IRL(ff,cap) & 2 & $1.000 \pm 0.000$ & $1.000 \pm 0.000$ & $1.000 \pm 0.000$ \\
Neural-IRL(ff,cap) & 105 & $0.984 \pm 0.013$ & $0.970 \pm 0.019$ & $0.996 \pm 0.004$ \\
\bottomrule
\end{tabular}
\end{table}

\begin{table}[width=.99\linewidth,cols=4,pos=b]
\centering
\caption{\textbf{Experiment~7: Learned feature weights.} Ground truth: $w^*(t^0) = \sigma_t = 1.785$ (so that $w \cdot t^0/\sigma_t = t^0$) and $w^*(\mathrm{cap}) = 0$. The learned $t^0$ weight converges to within $0.5\%$ of the true value at $N = 1000$, while the capacity weight remains near zero. Mean $\pm$ std over 3 seeds.}
\label{tab:irl_weights}
\small
\begin{tabular}{@{}llrrrr@{}}
\toprule
\textbf{Model} & \textbf{Weight} & \textbf{GT} & $N = 50$ & $N = 200$ & $N = 1000$ \\
\midrule
\textbf{Feat-IRL(ff)} & $w$ ($t^0$) & $1.785$ & $1.928 \pm 0.042$ & $1.836 \pm 0.033$ & $\mathbf{1.793 \pm 0.009}$ \\
\midrule
Feat-IRL(ff,cap) & $w_1$ ($t^0$) & $1.785$ & $1.930 \pm 0.048$ & $1.836 \pm 0.032$ & $1.792 \pm 0.010$ \\
                   & $w_2$ (cap)   & $0$     & $0.003 \pm 0.041$ & $0.008 \pm 0.030$ & $0.006 \pm 0.007$ \\
\bottomrule
\end{tabular}
\end{table}

\paragraph{Results 3: learned feature weights.}
\Cref{tab:irl_weights} reports the learned weights for the feature-based models.
Since the true cost is $c(u,v) = t^0_{uv}$ and the model uses $c(u,v) = w \cdot t^0_{uv}/\sigma_t$, the ground-truth weight is $w^* = \sigma_t = 1.785$ (the sample standard deviation of $t^0$ over the 44 links appearing in the routing DAGs of the 8 OD pairs).
For Feat-IRL(ff), the learned weight converges to $w = 1.793 \pm 0.009$ at $N = 1000$, within $0.5\%$ of the true value.
The weight stabilizes rapidly: even at $N = 50$, the estimate ($1.93 \pm 0.04$) is already close.
For Feat-IRL(ff,cap), the free-flow time weight ($w_1 \approx 1.79$) is nearly identical to the single-feature model, while the capacity weight ($w_2 \approx 0.006 \pm 0.007$ at $N = 1000$) is statistically indistinguishable from zero, correctly reflecting that capacity does not affect free-flow travel time.

\paragraph{Results 4: closing the loop.}
Training a GFlowNet on the Feat-IRL(ff) costs at $N = 1000$ (8 OD pairs $\times$ 3 IRL seeds $=$ 24 runs) closes the full data-driven pipeline: observed trajectories $\to$ learned costs $\to$ GFlowNet $\to$ generated route choices.
Every GFlowNet reproduces its learned-cost logit target to $|\mathrm{KL}| \leq 1.2 \times 10^{-7}$, and its divergence from the \emph{true} distribution (mean $1.03 \times 10^{-5}$, worst case $4.2 \times 10^{-5}$) coincides with that of the analytical loading of the same learned costs (mean $1.03 \times 10^{-5}$; largest per-run gap $4.0 \times 10^{-7}$).
The end-to-end error of the pipeline is therefore IRL estimation error to within the numerical floor: the GFlowNet stage adds at most $1.2 \times 10^{-7}$, two orders of magnitude below the IRL error.
\Cref{tab:irl_pipeline} lists all 24 runs. Each GFlowNet trains on the learned link costs $\hat{w}\,t^0_{uv}/\sigma_t$ of one IRL seed, equivalently on the true free-flow costs at the effective scale $\hat\theta = \hat{w}/\sigma_t$ ($1.010$, $1.006$, and $0.998$ for seeds 42, 123, and 456), with the Experiment~6 configuration (hidden width 128, 6{,}000 steps, batch 32, $\varepsilon$ annealed from $0.3$ to $0.05$, learning rates $10^{-3}$ for the policy and $10^{-2}$ for $\log Z$, evaluated every $200$ steps; \Cref{tab:hyperparams}), and its route probabilities are evaluated exactly on the enumerated route set of each OD pair.

\begin{table}[width=.99\linewidth,cols=4,pos=b]
\centering
\caption{\textbf{Experiment~7: closing the loop at $N = 1000$.} Per OD pair and IRL seed: KL from the true logit distribution for the GFlowNet trained on Feat-IRL(ff) costs (GFN) and for the analytical loading of the same costs (Anal.), and the GFlowNet's largest divergence from its own learned-cost target. Units of $10^{-6}$.}
\label{tab:irl_pipeline}
\small
\setlength{\tabcolsep}{4pt}
\begin{tabular}{@{}lrrrrrrrr@{}}
\toprule
 & & \multicolumn{2}{c}{\textbf{Seed 42}} & \multicolumn{2}{c}{\textbf{Seed 123}} & \multicolumn{2}{c}{\textbf{Seed 456}} & \textbf{Max} \\
\cmidrule(lr){3-4} \cmidrule(lr){5-6} \cmidrule(lr){7-8}
\textbf{OD} & \textbf{Routes} & GFN & Anal. & GFN & Anal. & GFN & Anal. & $|\mathrm{KL}_{\mathrm{target}}|$ \\
\midrule
$(1,20)$ & 4 & 30.29 & 30.31 & 9.90 & 9.51 & 1.46 & 1.48 & 0.022 \\
$(5,21)$ & 12 & 33.16 & 33.08 & 10.37 & 10.30 & 1.49 & 1.54 & 0.038 \\
$(3,17)$ & 5 & 42.10 & 42.13 & 13.18 & 13.15 & 1.89 & 1.98 & 0.091 \\
$(6,15)$ & 3 & 21.91 & 21.83 & 6.79 & 6.85 & 1.02 & 1.06 & 0.120 \\
$(2,10)$ & 3 & 14.93 & 14.94 & 4.70 & 4.69 & 0.77 & 0.75 & 0.047 \\
$(12,20)$ & 2 & 9.70 & 9.68 & 3.10 & 3.08 & 0.49 & 0.52 & 0.030 \\
$(8,15)$ & 2 & 19.90 & 19.90 & 6.29 & 6.21 & 0.98 & 0.95 & 0.060 \\
$(3,22)$ & 2 & 9.76 & 9.68 & 3.06 & 3.08 & 0.51 & 0.52 & 0.060 \\
\midrule
Mean &  & 22.72 & 22.69 & 7.17 & 7.11 & 1.08 & 1.10 & 0.059 \\
Max &  & 42.10 & 42.13 & 13.18 & 13.15 & 1.89 & 1.98 & 0.120 \\
\bottomrule
\end{tabular}
\end{table}

\paragraph{Takeaway.}
Distribution recovery and cost identifiability are fundamentally different: all IRL methods recover the route choice distribution accurately, but only feature-based IRL, whose parameterization contains the true cost, recovers the cost function itself.
Neural-IRL can learn the cost structure without knowing its functional form, bridging the gap between classical feature-based utility specification \citep{benakiva1999discrete} and flexible nonparametric approaches.
Training GFlowNets on the learned costs closes the pipeline with negligible additional error, at most $1.2 \times 10^{-7}$: the end-to-end divergence from the ground truth equals the IRL estimation error to within the numerical floor.


\subsection{Experiment 8: Contextual Conditioning Across Driver Types}
\label{sec:exp_context}

\paragraph{Research question.}
Systematic taste variation is handled either by estimating a separate model per segment, which multiplies the estimation burden by the number of contexts, or, in Mixed Logit, by integrating over a distribution of random coefficients. This experiment asks whether one conditional GFlowNet can carry a family of context-specific logit targets at once, and whether doing so costs accuracy relative to fitting each context on its own.

\paragraph{Setup.}
We train a single conditional GFlowNet across three driver-type contexts on the $5 \times 5$ grid (70 routes). The context enters the forward policy and the partition-function head as a scalar taste parameter $\theta_c = 0.5$ (exploratory), $1.0$ (moderate), or $2.0$ (focused), each defining a distinct exact logit route choice target. As a baseline, we train three independent GFlowNets, one per context, under a matched total compute budget (6{,}000 gradient steps in both cases, i.e., $6{,}000$ shared against $3 \times 2{,}000$ independent). Both are evaluated every $100$ steps on seed 42 and every $500$ steps on seeds 123 and 7.

\paragraph{Results.}
The shared model recovers all three targets, with average KL $< 10^{-7}$ versus $4.63 \times 10^{-3}$ for independent training. The gap is concentrated in the hardest context. At $\theta_c = 2.0$, which Experiment~4 (\Cref{fig:v9_kl_theta}) places inside the range where plain on-policy training is unreliable once the step budget is tight, the shared model reaches the numerical floor (measured KL $< 10^{-7}$, $|\log \hat{Z} - \log Z^*| = 6.6 \times 10^{-5}$), while the independent model does not converge within its budget (KL $= 1.39 \times 10^{-2}$, $|\log \hat{Z} - \log Z^*| = 0.9749$). In the moderate context ($\theta_c = 1.0$) both reach the floor, where the evaluator no longer separates them. Under a fixed budget, conditioning improves on separately trained models rather than only matching them, by transferring gradient signal from dispersed contexts to concentrated ones. The accurate $\log \hat{Z}(c)$ across contexts \revtwo{is the learned context-dependent accessibility of Proposition~\ref{prop:objective_map}(iv)}. The context here is a single scalar taste parameter over three driver types on a small grid, not the richer exogenous contexts (weather, time of day) that the conditional architecture admits in principle.

\begin{figure}[width=.99\linewidth,cols=4,pos=t]
\centering
\begin{subfigure}[b]{0.32\textwidth}
    \centering
    \includegraphics[width=\textwidth]{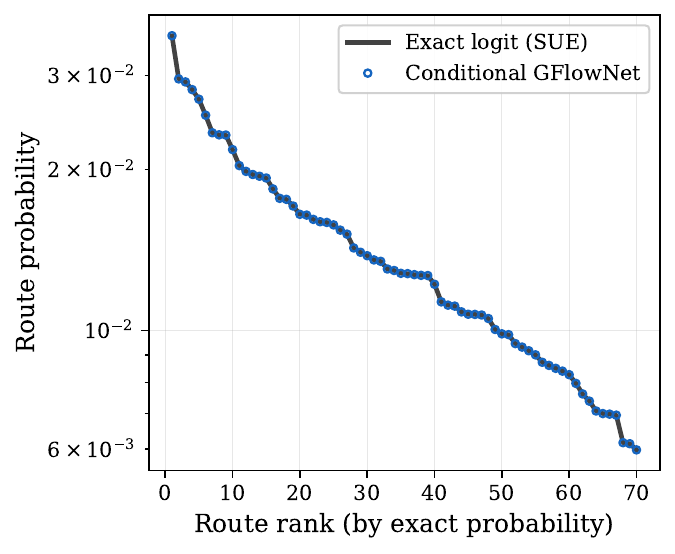}
    \caption{$\theta_c = 0.5$ (exploratory)}
    \label{fig:exp8_comparison_a}
\end{subfigure}
\hfill
\begin{subfigure}[b]{0.32\textwidth}
    \centering
    \includegraphics[width=\textwidth]{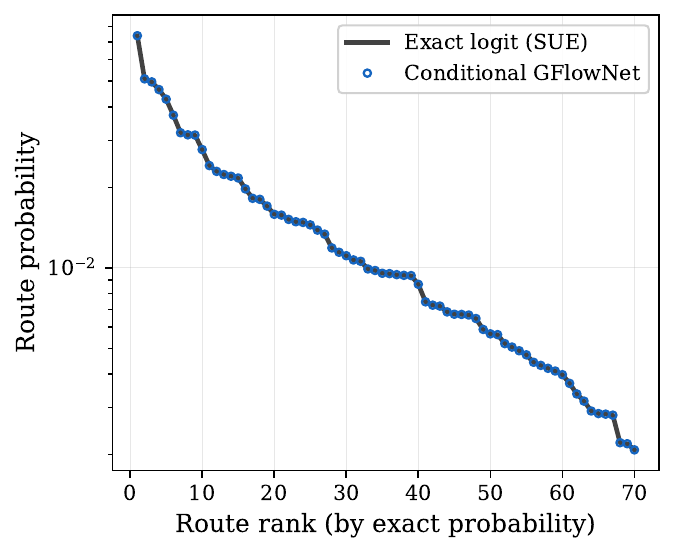}
    \caption{$\theta_c = 1.0$ (moderate)}
    \label{fig:exp8_comparison_b}
\end{subfigure}
\hfill
\begin{subfigure}[b]{0.32\textwidth}
    \centering
    \includegraphics[width=\textwidth]{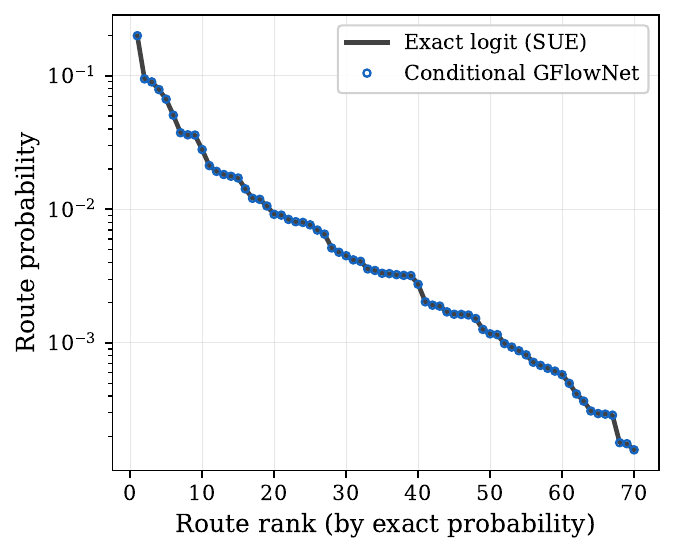}
    \caption{$\theta_c = 2.0$ (focused)}
    \label{fig:exp8_comparison_c}
\end{subfigure}
\caption{\textbf{Experiment~8: learned vs.\ exact route choice distributions per context.} Shared conditional GFlowNet (seed 42) on the $5 \times 5$ grid (70 routes). Routes are sorted by exact probability. Markers give the learned probabilities and the line the exact logit target of each driver-type context.}
\label{fig:exp8_contextual_comparison}
\end{figure}

\begin{figure}[width=.99\linewidth,cols=4,pos=t]
\centering
\begin{subfigure}[b]{0.32\textwidth}
    \centering
    \includegraphics[width=\textwidth]{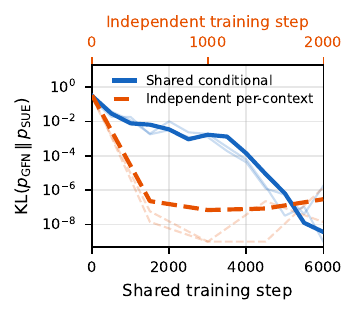}
    \caption{$\theta_c = 0.5$ (exploratory)}
    \label{fig:exp8_convergence_a}
\end{subfigure}
\hfill
\begin{subfigure}[b]{0.32\textwidth}
    \centering
    \includegraphics[width=\textwidth]{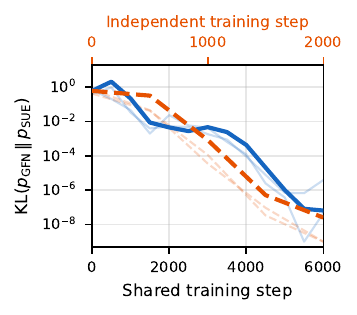}
    \caption{$\theta_c = 1.0$ (moderate)}
    \label{fig:exp8_convergence_b}
\end{subfigure}
\hfill
\begin{subfigure}[b]{0.32\textwidth}
    \centering
    \includegraphics[width=\textwidth]{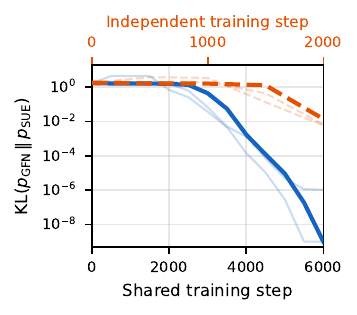}
    \caption{$\theta_c = 2.0$ (focused)}
    \label{fig:exp8_convergence_c}
\end{subfigure}
\caption{\textbf{Experiment~8: per-context KL convergence of shared and independent training.} Solid: the shared conditional GFlowNet over $6{,}000$ steps (bottom axis). Dashed: the independent per-context GFlowNets over $2{,}000$ steps (top axis). Seed 42 in full color, the two confirmation seeds faint. Exact zeros clipped to $10^{-9}$.}
\label{fig:exp8_contextual_convergence}
\end{figure}

The numbers above are those of the original seed (42), with complete convergence trajectories for the shared and independent models. \Cref{fig:exp8_contextual_comparison} shows the per-context learned-vs-exact comparison (per-context KL all $< 10^{-7}$ at $\theta_c = 0.5$, $1.0$, and $2.0$), and \Cref{fig:exp8_contextual_convergence} the per-context convergence curves for both. Two confirmation seeds under the same training configuration reproduce the finding (3/3 seeds), with shared average KL $2.23 \times 10^{-6}$ and $< 10^{-7}$ versus independent $2.20 \times 10^{-3}$ and $1.97 \times 10^{-3}$, and, at the hardest context, shared KL $1.05 \times 10^{-6}$ and $< 10^{-7}$ versus independent $6.6 \times 10^{-3}$ and $5.9 \times 10^{-3}$. Wall-clock training time is at parity between the two in the confirmation seeds ($325$\,s vs.\ $330$\,s and $327$\,s vs.\ $326$\,s), while the original seed ran $538$\,s vs.\ $884$\,s. The amortization claim rests on the matched 6{,}000-gradient-step budget, not on a wall-clock saving. At the hardest context the shared model's $\log Z$ error stays below $10^{-4}$ in all three seeds, against $0.45$ to $0.97$ for the independent model.

\paragraph{Takeaway.}
Conditioning yields positive transfer to the concentrated context under a matched compute budget. The scope of this validation is deliberately narrow, as the context is a single scalar taste parameter over three driver types.

\subsection{Summary of Experimental Findings}
\label{sec:exp_summary}

Taken together, the experimental results establish three groups of findings.

\emph{Theory verification} (Experiments~1-2).
GFlowNet recovers the exact logit route choice distribution, confirming the three-way equivalence with MaxEnt RL and Recursive Logit.
TB recovers it in every configuration. DB does so with the path-count backward policy and converges to its closed-form fixed point with the uniform one, and FM, whose boundary on this construction carries no route-level reward, does not recover it at any budget.
Non-additive rewards produce distributions outside the additive-cost logit family, and IIA-correcting models (PSL, C-Logit) cannot recover them.

\emph{Practical capabilities} (Experiments~3-5 and 8).
A single shared policy learns correct distributions for multiple OD pairs simultaneously, with the learned $\log Z$ serving as a data-driven accessibility measure.
At the standard budget (5{,}000 steps) every one of ten seeds reaches the $\mathrm{KL} < 10^{-4}$ criterion for $\kappa = \theta\sigma_C \leq 2.65$ (on the Experiment-4 grid $\sigma_C \approx 1.06$, so $\kappa \approx 1.06\,\theta$), and 8 of 10 do at $\kappa \approx 3.2$. Beyond that the budget rather than the objective binds, and it binds on compute alone: at the extended budget (12{,}000 steps) with training stopped on the convergence criterion, every one of ten seeds reaches the criterion at every $\kappa$ tested, out to $\kappa \approx 5.3$, far more concentrated than the calibrated band, with the median run at the numerical floor throughout. What rises with concentration is the step count needed, from roughly $500$ to $8{,}500$ (Experiment~4). The method also scales to $3.5 \times 10^{10}$ routes within $5{,}000$ steps (Experiment~5).
A single conditional GFlowNet trained across driver-type contexts recovers all per-context distributions and outperforms independently trained per-context models under a matched compute budget (Experiment~8).

\emph{Benchmark validation} (Experiments~6-7).
The equivalence results extend from toy networks to the Sioux Falls benchmark with realistic BPR costs.
The data-driven IRL pipeline recovers both accurate route distributions and interpretable cost parameters; feature-based IRL resolves cost identifiability, while Neural-IRL learns the cost structure without knowing its functional form.

Together, these results position GFlowNet as a theoretically grounded and empirically validated framework for route choice modeling that recovers the additive-cost logit distribution exactly and generalizes it to non-additive rewards and learned cost functions.
Realizing this potential on large-scale, real-world networks remains an open challenge.

\subsection{When does GFlowNet add value?}
\label{sec:exp_value}

For stochastic network loading as classically posed, with a fixed network, a known link-additive cost function, and a single distribution to compute, classical methods are strictly preferable. Dial's STOCH algorithm computes the exact logit loading in one non-iterative two-pass sweep, and Recursive Logit obtains it by solving a single linear system. Both are exact and training-free, whereas GFlowNet reaches the same distribution only approximately and only after stochastic-gradient training. \Cref{tab:objective_timing} reports the measured wall-clock cost of that training on the $5 \times 5$ grid and Sioux Falls, against classical loading times on the millisecond scale. TB converges to its best KL (the numerical floor) in about $2$\,s on the grid and $25$\,s on Sioux Falls (median $\approx 0.005$\,s per iteration), several orders of magnitude above the millisecond classical loading but a one-time cost thereafter amortized across every subsequent query, whereas DB and FM cost more per iteration and, with the backward policy and boundary conditions of those runs, converge to distributions other than the target (Experiment~1).
In this regime, the equivalence results of \Cref{sec:theory} are a consistency guarantee, not an argument for replacing classical solvers where they apply.

The positive case rests on a guarantee. A GFlowNet trained with the exponential of a route choice model's route utility as its reward is an \emph{exact amortized sampler} for that model, and the recovery result (Proposition~\ref{thm:sue_gflownet}) certifies that the sampler is correct. This does not assert that classical route choice models are hard to sample in general. A Dial-restricted additive logit is sampled directly from Dial's forward link weights, and Recursive Logit is a Markov policy sampled per destination once its value functions are solved. The guarantee becomes useful where these easy cases break down, for route-level or choice-set-dependent utilities such as Path-Size Logit and C-Logit, whose specification and estimation require an enumerated or sampled choice set with overlap corrections \citep{frejinger2009sampling}, and for non-additive route costs that admit no link-Markov decomposition. There, one conditional network samples across all OD pairs and contexts with neither choice-set enumeration nor per-destination value-function solves. The trade pays off only when the distinct contexts or cost realizations are many, or when the reward lies outside classical reach. Three such regimes follow, and \Cref{tab:decision_rule} collects them with the two boundaries below into a recommendation for each setting.

\emph{(i) Rewards learned from data.} When the cost function must be estimated from observed trajectories, GFlowNet composes with MaxEnt IRL into an end-to-end pipeline that adds negligible generative error, at most $1.2 \times 10^{-7}$ end to end. Across 24 runs (8 OD pairs $\times$ 3 seeds, $N = 1000$ observed trajectories, Sioux Falls), each GFlowNet reproduces its learned-cost logit target to $|\mathrm{KL}| \leq 1.2 \times 10^{-7}$, and its divergence from the ground-truth distribution (mean $1.03 \times 10^{-5}$) coincides with that of analytically loading the same learned costs (largest per-run gap $4.0 \times 10^{-7}$). The end-to-end error is attributable to IRL estimation alone (Experiment~7, \Cref{sec:exp_9}).

\emph{(ii) Non-additive route-level costs.} Costs that depend on the whole route lie outside every link-additive loading method. On the road-class diversity penalty (Experiment~2b, \Cref{sec:exp_4b}), GFlowNet attains $\mathrm{KL} \leq 3.9 \times 10^{-6}$ across all penalty strengths, while Recursive Logit with link-pair conditioning fails at $\mathrm{KL}$ 0.40-1.46, and at $\beta = 3$ it performs worse (1.46) than additive logit (0.98), which ignores the penalty entirely. Experiment~2c (\Cref{sec:exp_4c}) adds an instance whose non-additivity comes from the empirical literature, travel-time reliability on Sioux Falls with $C_r = \mu_r + \lambda \sigma_r$, where $\mu_r$ is the route mean travel time and $\sigma_r$ its standard deviation \citep{jackson1982value, carrion2012value}. No link-additive loading can represent this cost exactly, because the standard deviation of a route travel time is not the sum of link standard deviations. With $\lambda \in \{0.5, 1.0, 1.5\}$ (bracketing the empirical reliability-ratio range $0.8$-$1.3$) and link standard deviations $\sigma_a = 0.30\,t_a$, the variance-augmented GFlowNet recovers the reliability target to exact $\mathrm{KL}(\mathrm{model}\,\|\,\mathrm{target})$ mean $7.5 \times 10^{-7}$ at $\lambda = 1.0$, with $1.6 \times 10^{-5}$ the worst of the 96 runs over all four cost settings, while the naive additive surrogate $t_a + \lambda\sigma_a$ misfits by three to four orders of magnitude ($\mathrm{KL}$ mean $1.3 \times 10^{-2}$, rising to $2.8 \times 10^{-2}$ at $\lambda = 1.5$). A rank analysis of the route-link incidence system (Proposition~\ref{prop:additive_representability}) certifies that the gap is structurally nonzero. Augmenting the joint difference-incidence system with the reliability route-cost vector raises its rank from $18$ to $19$ at every tested $\lambda$ and in both coefficient-of-variation settings, so no single per-link cost vector (shared across the network, as any practical additive model must be) reproduces these eight route distributions exactly, even up to per-OD constants. On route sets this small, however (two to twelve routes per OD), the jointly fitted additive floor is numerically negligible (forward $\mathrm{KL}(\mathrm{target}\,\|\,\mathrm{model})$ mean $4.0 \times 10^{-7}$-$2.2 \times 10^{-6}$ across cost settings, the order of GFlowNet's own training error, reverse $\mathrm{KL}(\mathrm{model}\,\|\,\mathrm{target})$ $2.1 \times 10^{-7}$-$1.3 \times 10^{-6}$), so the claim here is practical rather than representational. The additive family matches the reliability distributions only through a cost vector calibrated against the route-level target itself (an oracle requiring route enumeration), whereas GFlowNet trains directly from the trajectory-level reward.

\emph{(iii) Contextual amortization.} A single conditional GFlowNet trained across three driver-type contexts ($\theta \in \{0.5, 1.0, 2.0\}$, $5 \times 5$ grid, 70 routes) attains average $\mathrm{KL} < 10^{-7}$ versus $4.63 \times 10^{-3}$ for three independently trained models under a matched total compute budget (6{,}000 gradient steps in both cases, i.e., 6{,}000 shared vs.\ $3 \times 2{,}000$ independent). Wall-clock was lower on the original seed (538\,s vs.\ 884\,s) but at parity on two confirmation seeds, so the amortization claim rests on the matched gradient-step budget. On the hardest context ($\theta = 2.0$), the shared model reaches the numerical floor ($\mathrm{KL} < 10^{-7}$, $\log Z$ error $6.6 \times 10^{-5}$) where independent training does not ($\mathrm{KL} = 1.39 \times 10^{-2}$, $\log Z$ error $0.9749$). Conditioning yields beneficial transfer across contexts, beyond parameter sharing alone (Experiment~8, \Cref{sec:exp_context}).

Non-additive costs form a hierarchy, with link-additive costs (Dial's STOCH, standard Recursive Logit) $\subset$ link-pair costs (Recursive Logit with one-link memory) $\subset$ route-level costs, and each inclusion is strict. Link-pair penalties escape link-additivity, as the four-route construction of Proposition~\ref{thm:strict} (Appendix~\ref{sec:proof_strict}) yields an overdetermined system with no per-link solution. Route-level features in turn escape link-pair models. The road-class diversity penalty of Experiment~2b depends on the \emph{set} of classes seen along the route, so an exact classical treatment requires a $2^{K}$-fold state augmentation for $K$ road classes, and travel-time reliability ($\mu_r + \lambda \sigma_r$) likewise requires carrying a running variance. State-augmented Recursive Logit and path-based SUE can represent such costs in principle, but at the cost of explicit state expansion or path enumeration. GFlowNet's advantage here is computational rather than representational, since the neural policy generalizes across the augmented state space without enumerating it.

Two boundaries temper these advantages. The first is concentration, stated in the dimensionless form $\kappa = \theta\sigma_C$, where $\sigma_C$ is the standard deviation of route costs over the OD pair's route set (on this grid $\sigma_C \approx 1.06$, so $\kappa \approx 1.06\,\theta$ along the $\theta$ axis of Experiment~4). Plain on-policy training at the standard budget (5{,}000 steps) meets the criterion in all ten seeds for $\kappa \leq 2.65$ and in 8 of 10 at $\kappa \approx 3.2$, and in none at $\kappa \approx 5.3$ (Experiment~4). What binds there is the budget, not the objective: every seed converges at the extended budget (12{,}000 steps), so concentration sets the compute that a target costs, not whether it can be represented.
Empirically estimated route choice sits inside this range and overlaps its upper edge, as Recursive Logit estimates on the Borl\"ange network imply $\kappa \approx 2.2$-$2.9$ for the OD pair documented there \citep{fosgerau2013link, mai2015nested}. Concentration is a first-order consideration before deployment, as a budget question.
The second boundary is scale. On networks the size of Sioux Falls, a classical loading is effectively instantaneous, so the computational case rests entirely on amortization across OD pairs, contexts, or cost realizations, never on per-loading speed. For non-additive costs, scale eventually cuts the other way: Experiment~2d (\Cref{sec:exp_4d}) locates the frontier near $10^{12}$ routes, beyond which exact path-based loading, whose memory a streaming implementation holds constant, takes longer than training the sampler and reaches $14$\,h at $3 \times 10^{13}$ routes, while the trained sampler continues at a cost in minutes.

\begin{table}[width=.99\linewidth,cols=3,pos=t]
\centering
\caption{Preferred tool by setting. }
\label{tab:decision_rule}
\small
\setlength{\tabcolsep}{4pt}
\renewcommand{\arraystretch}{1.15}
\begin{tabular}{@{}>{\raggedright\arraybackslash}p{4.0cm} >{\raggedright\arraybackslash}p{4.6cm} >{\raggedright\arraybackslash}p{6.8cm}@{}}
\toprule
\textbf{Setting} & \textbf{Preferred tool} & \textbf{Why} \\
\midrule
Known additive link costs, fixed network, one or few loadings
 & Dial's STOCH or Recursive Logit
 & Exact and training-free. \\
\addlinespace
Additive costs estimated from trajectories
 & MaxEnt IRL, then classical loading or GFlowNet
 & The generation stage adds negligible error, at most $1.2 \times 10^{-7}$ (Experiment~7). \\
\addlinespace
Non-additive route costs
 & GFlowNet with state augmentation
 & Additive loading misfits the target (Experiments~2b and~2c). Past about $10^{12}$ routes, exact path-based loading costs more than training the sampler (Experiment~2d). \\
\addlinespace
Many contexts sharing structure
 & One conditional GFlowNet
 & One model serves every context and beats independently trained models at a matched budget (Experiment~8). \\
\addlinespace
Near-deterministic choice (large $\kappa$)
 & Classical loading where it applies, otherwise GFlowNet at the extended budget (12{,}000 steps)
 & Concentration raises the training cost, not the fixed point (Experiment~4). \\
\bottomrule
\end{tabular}
\end{table}

\Cref{sec:rw_dta} reviews, model by model, which limitations of classical route choice models this framework resolves, which it addresses differently, and which it does not resolve.
\section{Conclusion}
\label{sec:conclusion}

This paper establishes a formal bridge between Generative Flow Networks from machine learning and stochastic traffic assignment from transportation science.
We show that the logit route choice distribution is a special case of GFlowNet with Boltzmann reward under link-additive costs (Proposition~\ref{thm:sue_gflownet}), and, by combining the established GFlowNet-MaxEnt RL equivalence with the known MaxEnt RL-Recursive Logit connection, consolidate a three-way equivalence linking three frameworks developed independently across generative modeling, reinforcement learning, and transportation science (Corollary~\ref{thm:threeway}).
Each GFlowNet training objective maps to a classical traffic assignment counterpart (Flow Matching to the flow conservation condition, Detailed Balance to Dial's STOCH, Trajectory Balance to path-based logit loading), operating at node, edge, and path granularity respectively (Proposition~\ref{prop:objective_map}, Experiment~1).
GFlowNet's framework generalizes the additive-cost logit model: by supporting non-additive reward functions, it produces distributions outside the additive-cost logit family, a capability we validate empirically with turn penalties, road-class diversity penalties and travel-time reliability on controlled networks.

Eight controlled experiments confirm these theoretical results.
On small networks, GFlowNet recovers the exact logit route choice distribution to the numerical floor.
Trajectory Balance converges reliably where Flow Matching and Detailed Balance with a uniform backward policy converge to other distributions.
On the Sioux Falls benchmark, feature-based IRL recovers the true BPR link costs with high accuracy, and neural IRL learns the cost function without knowledge of its functional form. GFlowNets trained on the learned costs reproduce accurate route choice distributions end-to-end, with the pipeline error attributable entirely to IRL estimation rather than the generative stage.
A single conditional GFlowNet trained across driver-type contexts recovers each context's logit route choice distribution and outperforms independently trained per-context models under a matched compute budget (Experiment~8).

\paragraph{Limitations.}
Our empirical validation uses grid networks and the Sioux Falls benchmark (24 nodes, 76 links), where exact analytical solutions are computable.
Scaling to realistic road networks (with thousands of nodes, heterogeneous link characteristics, and congestion-dependent costs) remains an open challenge that requires engineering contributions beyond the theoretical framework presented here.
The DAG requirement is a structural limitation: on general cyclic networks, acyclicity must be enforced via Dial's reasonable link restriction or state augmentation; extending GFlowNet to operate directly on cyclic networks remains future work.
All experiments assume static (non-congested) link costs; embedding GFlowNet as a network loading subroutine within a congestion-dependent MSA equilibrium loop is a natural extension.
Contextual conditioning is validated only in its simplest form, a scalar taste parameter over three driver types on a $5 \times 5$ grid in Experiment~8. Richer contexts (weather, time of day, individual characteristics), conditional generation from partial observations, generalization to unobserved origin-destination pairs, and general history-dependent preferences beyond the validated non-additive forms remain theoretically supported but empirically unvalidated and require future investigation.
Most critically, all experiments validate against analytical target distributions computed from known cost functions; no experiment tests whether GFlowNet matches observed route choice behavior from real trajectory data.
The IRL experiment (Experiment~7) recovers synthetic data from a known model, but validation against GPS trajectory data on real networks is essential to establish practical utility.
Experiment 2c grounds the non-additive capability in a literature-standard reliability objective, but the reward is still specified analytically. Fully data-driven estimation of non-additive route preferences from real GPS trajectories, i.e., jointly learning a route-level reward and the generative policy, remains future work.
Finally, latent taste mixing in the sense of Mixed Logit \citep{mcfadden2000mixed} is not resolved by this framework. A converged GFlowNet with a fixed reward yields a single logit-form distribution rather than a mixture over unobserved tastes, and latent-variable extensions remain future work.

\emph{Concentration sets the training budget.} Experiment~4 characterizes an operating cost rather than a boundary: the fixed point is the exact logit distribution at every scale tested, but the training budget needed to reach it grows with the concentration $\kappa = \theta\sigma_C$. Recursive logit estimates on the Borl\"ange network \citep{fosgerau2013link, mai2015nested} imply $\kappa \approx 2.2$-$2.9$ for the OD pair documented there, overlapping the range where all ten seeds meet the $\mathrm{KL} < 10^{-4}$ criterion at the standard budget (5{,}000 steps): all ten do so through the tested $\kappa = 2.65$ and eight of ten at the next tested value, $\kappa = 3.17$, so the band's upper portion is bracketed by measurements rather than covered uniformly by them. Beyond it the requirement rises steeply: at $\kappa \approx 5.3$ no seed converges at the standard budget (5{,}000 steps), while every seed does at the extended budget (12{,}000 steps). Concentration is therefore worth estimating before deployment, since it governs the compute a target costs rather than whether it can be represented. The limitation is that this trade-off is characterized on a 70-route network, small enough for the exact KL to be computable; how the required budget scales with concentration on networks large enough to matter is untested.

\paragraph{Future directions.}
Three extensions are immediate.
First, scaling the IRL-to-GFlowNet pipeline (Experiment~7) to real urban networks (e.g., T-Drive, Toyota) with GPS trajectory data will test whether the theoretical guarantees translate to practical trajectory generation quality and whether cost identifiability improves with larger, more diverse path sets.
Second, the learned partition function $\log Z_\psi(o, d)$ can serve as a data-driven \revtwo{accessibility measure. Conditioned on time of day, individual preferences, or traffic state, it would extend the classical, context-free accessibility}.
Third, hierarchical GFlowNet architectures that operate at multiple spatial resolutions (region $\to$ zone $\to$ link) could enable scaling to large metropolitan networks while preserving the theoretical properties established here.

More broadly, the equivalence of logit route choice and GFlowNet opens a channel for cross-disciplinary transfer.
Insights from decades of transportation network modeling can enrich GFlowNet reward design.
%
We hope this paper catalyzes further research at this intersection and enables transportation science and machine learning to build on each other's progress.




\section*{Declaration of Generative AI and AI-assisted Technologies in the Writing Process}                                                          
During the preparation of this work, the author used Claude (Anthropic) for assistance with code development, experimental implementation, automation of experiments, and editing the manuscript. After using this tool, the author reviewed and edited the content as needed and takes full responsibility for the content of the publication. 

\section*{Acknowledgment}
This study was supported by the National Research Foundation of Korea (NRF) grant funded by the Korea government (MSIT) (RS 2025-00520858).
   
\bibliographystyle{cas-model2-names}
\bibliography{references}

\newpage
\appendix

\section{Proofs}
\label{sec:appendix_proofs}

We provide complete proofs for all theoretical results stated in \Cref{sec:theory}. We first establish the necessary definitions, then prove each result in order.

\subsection{Definitions and Assumptions}
\label{sec:appendix_defs}

\begin{definition}[Sequential Construction DAG]
\label{def:mdp_seq}
Given a directed road network $G = (N, A)$ with node set $N$ and link set $A$, and an OD pair $(o, d)$, the \emph{sequential (link-by-link) construction DAG} $\mathcal{M}_{\mathrm{Seq}} = (\Sset, \Aset, T, s_0, \Sset_f)$ is defined as:
\begin{itemize}
    \item \textbf{State space} $\Sset$: Each state $s_t = (e_t, o, d, \mathbf{z})$ consists of the current link $e_t \in A$, origin $o$, destination $d$, and context features $\mathbf{z}$.
    \item \textbf{Action space} $\Aset(s_t)$: The set of topologically valid downstream links: $\Aset(s_t) = \{e' \in A : \mathrm{head}(e_t) = \mathrm{tail}(e')\} \setminus A_{\text{unreasonable}}$, where $A_{\text{unreasonable}}$ denotes links pruned by Dial's \citeyearpar{dial1971probabilistic} reasonable link restriction.
    \item \textbf{Transition} $T$: Deterministic; action $e'$ appends link $e'$ to the route and updates the current link to $e'$.
    \item \textbf{Initial state} $s_0$: The origin link (or a virtual source node connected to all outgoing links from $o$).
    \item \textbf{Terminal states} $\Sset_f$: States where the current link's head is the destination $d$.
\end{itemize}
Each trajectory maps \emph{bijectively} to a route.
This construction is the natural setting for the transportation-theoretic correspondences (Corollary~\ref{thm:threeway}, Proposition~\ref{prop:objective_map}), where intermediate GFlowNet states correspond to partially traversed routes at intersections.
\end{definition}

\begin{definition}[DAG Assumption]
\label{def:dag}
The state graph induced by the sequential construction process must be a directed acyclic graph (DAG). This is enforced by one of two standard approaches:
\begin{enumerate}
    \item \textbf{Reasonable link restriction} \citep{dial1971probabilistic}: $\Aset(s)$ is restricted to links that make progress toward the destination, i.e., $\Aset(s) = \{e' : d(\mathrm{head}(e'), d) < d(\mathrm{head}(e), d)\}$ where $d(\cdot, d)$ is a distance measure to the destination.
    \item \textbf{State augmentation}: The state includes the visited-link history, $s_t = (e_t, o, d, \mathbf{z}, (e_0, \ldots, e_{t-1}))$, making the state graph a DAG by construction since the trajectory grows monotonically.
\end{enumerate}
Both approaches are standard in route choice modeling. Any restriction yielding a DAG suffices for the theory; concretely, our grid experiments keep the moves that reduce the Manhattan distance to the destination, which on a grid coincides with the two-sided criterion, and Sioux Falls uses the two-sided criterion (Appendix~\ref{sec:appendix_networks}). Note that the Recursive Logit model \citep{fosgerau2013link} itself operates on the full (unrestricted, possibly cyclic) network; the DAG restriction is imposed here by our GFlowNet formulation, not by Recursive Logit.
\end{definition}

\begin{definition}[GFlowNet]
\label{def:gflownet}
A GFlowNet on a sequential construction DAG $\mathcal{M}$ (\Cref{def:mdp_seq}) consists of:
\begin{itemize}
    \item A \textbf{forward policy} $\PF(s'|s)$: probability of transitioning from $s$ to $s'$.
    \item A \textbf{backward policy} $\PB(s|s')$: probability of ``coming from'' $s$ when at $s'$.
    \item A \textbf{state flow function} $F: \Sset \to \mathbb{R}_{\geq 0}$.
    \item A \textbf{reward function} $\Rew: \Rset_w \to \mathbb{R}_{>0}$ on complete routes. A route $r$ is a complete trajectory $\traj_r$ of $\mathcal{M}$ (\Cref{def:mdp_seq}), and we write $\Rew(\traj_r) \coloneqq \Rew(r)$.
    \item A \textbf{partition function} $\Zpart = \sum_{r \in \Rset_w} \Rew(r)$.
\end{itemize}
A GFlowNet is \emph{consistent} (or \emph{converged}), in the sense of \Cref{sec:method:training}, if the distribution it induces over complete trajectories, and hence over routes, satisfies
\begin{equation}
\label{eq:gflownet_sampling}
P(\traj_r) = \prod_{t} \PF(s_{t+1}|s_t) = \frac{\Rew(r)}{\Zpart} \qquad \forall\, r \in \Rset_w.
\end{equation}
This is a condition on trajectories. It is not a condition on the marginal over the terminal states of $\mathcal{M}$, which on the sequential construction is a point mass because every route ends at $d$.
\end{definition}

\begin{definition}[Logit Route Choice Distribution]
\label{def:sue}
The logit route choice model \citep{daganzo1977stochastic} assigns route choice probabilities:
\begin{equation}
\label{eq:sue_def}
P_{\mathrm{logit}}(r \mid w) = \frac{\exp(-\theta \cdot C_r)}{\sum_{r' \in \Rset_w} \exp(-\theta \cdot C_{r'})},
\end{equation}
where $r$ is a route, $w$ is an OD pair, $\Rset_w$ is the set of feasible routes for OD pair $w$, and $\theta > 0$ is a scale parameter governing the degree of randomness in route choice. Here $C_r$ is the value at route $r$ of the route cost function $C$ of \Cref{sec:bg_dta}, which this classical model requires to satisfy Assumption~1 of \Cref{sec:bg_dta} (link-additive route costs, $C_r = \sum_{a \in r} c_a$ for some link costs $\{c_a\}_{a \in A}$). The appendix therefore shares the definition of $C$ with \Cref{sec:bg_dta} rather than re-defining it inline.
\end{definition}

\begin{definition}[Recursive Logit Model]
\label{def:recursive_logit}
The Recursive Logit model \citep{fosgerau2013link} defines sequential link choice probabilities via a value function:
\begin{equation}
\label{eq:rl_value}
V_{\mathrm{RL}}(s) = \log \sum_{a \in \Aset(s)} \exp\bigl(v(s,a) + V_{\mathrm{RL}}(s'_a)\bigr),
\end{equation}
where $v(s,a)$ is the instantaneous (deterministic) utility of choosing link $a$ from state $s$, and $s'_a$ is the resulting next state. The link choice probability is:
\begin{equation}
\label{eq:rl_choice}
P_{\mathrm{RL}}(a \mid s) = \frac{\exp\bigl(v(s,a) + V_{\mathrm{RL}}(s'_a)\bigr)}{\sum_{a' \in \Aset(s)} \exp\bigl(v(s,a') + V_{\mathrm{RL}}(s'_{a'})\bigr)}.
\end{equation}
\end{definition}

\begin{definition}[MaxEnt RL Soft Value Function]
\label{def:maxent_rl}
In entropy-regularized RL with temperature $\alpha > 0$, the soft value function satisfies:
\begin{equation}
\label{eq:soft_bellman}
V_{\mathrm{soft}}(s) = \alpha \log \sum_{a \in \Aset(s)} \exp\!\left(\frac{r(s,a) + \gamma\, V_{\mathrm{soft}}(s'_a)}{\alpha}\right),
\end{equation}
where $r(s,a)$ is the per-step reward and $\gamma$ is the discount factor. The optimal soft policy is:
\begin{equation}
\label{eq:soft_policy}
\pi^*_{\mathrm{MaxEnt}}(a \mid s) = \frac{\exp\!\bigl(\frac{1}{\alpha}[r(s,a) + \gamma\, V_{\mathrm{soft}}(s'_a)]\bigr)}{\sum_{a'} \exp\!\bigl(\frac{1}{\alpha}[r(s,a') + \gamma\, V_{\mathrm{soft}}(s'_{a'})]\bigr)}.
\end{equation}
\end{definition}

\subsection{Proof of Proposition~\ref{thm:sue_gflownet}: GFlowNet Recovers Logit Route Choice}
\label{sec:proof_sue}

We now provide the full proof of Proposition~\ref{thm:sue_gflownet}.

\begin{proof}[Proof of Proposition~\ref{thm:sue_gflownet}]
The proof establishes the result for any cost function $C$ under the sequential construction (\Cref{def:mdp_seq}), where each route is a complete trajectory (\Cref{def:gflownet}). The logit route choice recovery is then a direct corollary of the additive specialization.

\medskip
\noindent\textbf{General result.}
At zero forward-only Trajectory Balance loss (\Cref{sec:method:training}), every complete trajectory satisfies $\Zpart \cdot \prod_t \PF(s_{t+1}|s_t) = \Rew(\traj)$. Since $P_{\mathrm{GFlowNet}}(\traj) = \prod_t \PF(s_{t+1}|s_t)$ and the complete trajectories are exactly the routes, this reads
\begin{equation}
\label{eq:terminal_dist}
P_{\mathrm{GFlowNet}}(r) = \frac{\Rew(r)}{\Zpart}, \qquad \Zpart = \sum_{r \in \Rset_w} \Rew(r),
\end{equation}
where the value of $\Zpart$ follows by summing the condition over all routes, since the trajectory probabilities sum to one. This holds for \emph{any} positive reward function on any DAG construction process, \emph{provided the fixed point is attainable}: the policy class on the given state space must be able to realize the target. Under the sequential construction this holds for additive $C$ (the Markov reduction is exact); non-additive $C$ requires the history-augmented construction of \Cref{def:dag}, under which each route has its own terminal state and the target is realizable. Given realizability, the identification is agnostic to the internal structure of $\Rew$; it does not require the reward to decompose as a product of per-step factors or the cost to be a sum of link costs.

Each route $r$ is the complete trajectory $\traj_r$, so $P(r) = P(\traj_r) = \Rew(r)/\Zpart$ directly. Substituting the reward $\Rew(r) = \exp(-\theta \cdot C_r)$ for any cost function $C \colon \Rset_w \to \mathbb{R}$:
\begin{align}
P_{\mathrm{GFlowNet}}(r) &= \frac{\Rew(r)}{\Zpart} = \frac{\exp(-\theta \cdot C_r)}{\sum_{r' \in \Rset_w} \exp(-\theta \cdot C_{r'})}.
\end{align}

\medskip
\noindent\textbf{Additive specialization (logit route choice recovery).}
When costs are additive, $C_r = \sum_{a \in r} c_a$, the partition function evaluates to:
\begin{equation}
\Zpart = \sum_{r \in \Rset_w} \exp\Bigl(-\theta \cdot \sum_{a \in r} c_a\Bigr),
\end{equation}
which is precisely the denominator of the logit route choice formula (Eq.~\eqref{eq:sue_def}). Comparing with \Cref{def:sue}:
\begin{equation}
P_{\mathrm{GFlowNet}}(r \mid w) = P_{\mathrm{logit}}(r \mid w) \quad \forall\, r \in \Rset_w. \qedhere
\end{equation}
\end{proof}

\subsection{Proof of Corollary~\ref{thm:threeway}: Three-Way Equivalence}
\label{sec:proof_threeway}

We now provide the full proof of Corollary~\ref{thm:threeway}. The proof is stated under the sequential construction (\Cref{def:mdp_seq}), where each GFlowNet state corresponds to a road link and the trajectory-to-route mapping is bijective. This is the natural setting for the three-way correspondence, because both Recursive Logit and MaxEnt RL are sequential decision frameworks.

\begin{proof}[Proof of Corollary~\ref{thm:threeway}]

\medskip
\noindent\textbf{Step 1: MaxEnt RL $\equiv$ Recursive Logit.}

Setting $\gamma = 1$ (finite-horizon, undiscounted) and $\alpha = 1$ (unit temperature) in the soft Bellman equation \eqref{eq:soft_bellman}:
\begin{equation}
V_{\mathrm{soft}}(s) = \log \sum_{a \in \Aset(s)} \exp\bigl(r(s,a) + V_{\mathrm{soft}}(s'_a)\bigr).
\end{equation}
With the identification $r(s,a) = v(s,a)$, this becomes:
\begin{equation}
\label{eq:soft_equals_rl}
V_{\mathrm{soft}}(s) = \log \sum_{a \in \Aset(s)} \exp\bigl(v(s,a) + V_{\mathrm{soft}}(s'_a)\bigr),
\end{equation}
which is identical in form to the Recursive Logit value function \eqref{eq:rl_value}:
\begin{equation}
V_{\mathrm{RL}}(s) = \log \sum_{a \in \Aset(s)} \exp\bigl(v(s,a) + V_{\mathrm{RL}}(s'_a)\bigr).
\end{equation}

Both are fixed-point equations on the same DAG. Since the state graph is a DAG (\Cref{def:dag}), the solution is unique: it can be computed by backward induction from terminal states, where $V(s_f) = 0$ for all $s_f \in \Sset_f$. At each non-terminal state, the value is uniquely determined by the values of its successors, which have already been computed. Therefore:
\begin{equation}
V_{\mathrm{soft}}(s) = V_{\mathrm{RL}}(s) \quad \forall\, s \in \Sset.
\end{equation}

The policies coincide by direct comparison. The MaxEnt RL optimal policy \eqref{eq:soft_policy} with $\alpha = \gamma = 1$ is:
\begin{equation}
\pi^*_{\mathrm{MaxEnt}}(a \mid s) = \frac{\exp\bigl(v(s,a) + V_{\mathrm{soft}}(s'_a)\bigr)}{\sum_{a' \in \Aset(s)} \exp\bigl(v(s,a') + V_{\mathrm{soft}}(s'_{a'})\bigr)},
\end{equation}
and the Recursive Logit choice probability \eqref{eq:rl_choice} is:
\begin{equation}
P_{\mathrm{RL}}(a \mid s) = \frac{\exp\bigl(v(s,a) + V_{\mathrm{RL}}(s'_a)\bigr)}{\sum_{a' \in \Aset(s)} \exp\bigl(v(s,a') + V_{\mathrm{RL}}(s'_{a'})\bigr)}.
\end{equation}
Since $V_{\mathrm{soft}} = V_{\mathrm{RL}}$, we conclude $\pi^*_{\mathrm{MaxEnt}}(a \mid s) = P_{\mathrm{RL}}(a \mid s)$ for all $s \in \Sset$ and $a \in \Aset(s)$.

\medskip
\noindent\textbf{Step 2: GFlowNet $\equiv$ MaxEnt RL.}

The GFlowNet reward is $\Rew(\traj) = \exp(\sum_{t=0}^{T-1} v(s_t, a_t))$, so $\log \Rew(\traj) = \sum_t v(s_t, a_t)$ is the undiscounted cumulative reward of the MaxEnt RL formulation with per-step reward $r(s,a) = v(s,a)$ and $\gamma = 1$.

Define the downstream route weight
\begin{equation}
W(s) = \sum_{\traj:\, s \to d} \exp\!\Bigl(\sum_t v(s_t, a_t)\Bigr), \qquad W(s_f) = 1 \quad \forall\, s_f \in \Sset_f,
\end{equation}
which is the general-$v$ form of the downstream weight of Proposition~\ref{prop:db_stoch}; that proposition specializes it to $v(s,a) = -\theta\, c_{s \to s'_a}$, giving $W(s) = \sum_{\traj:\, s \to d} \exp(-\theta\, C_\traj)$. Splitting each $s \to d$ route at its first transition gives the backward recursion $W(s) = \sum_{a \in \Aset(s)} e^{v(s,a)}\, W(s'_a)$, so $\log W$ satisfies exactly the recursion and terminal condition of $V_{\mathrm{soft}}$ from Step~1; by uniqueness of backward induction on a DAG,
\begin{equation}
\label{eq:logW_equals_V}
\log W(s) = V_{\mathrm{soft}}(s) \quad \forall\, s \in \Sset.
\end{equation}

At the GFlowNet fixed point with this additive reward, the node and edge flows factorize as $F(s) = U(s) \cdot W(s)$ and $F(s \to s'_a) = U(s)\, e^{v(s,a)}\, W(s'_a)$, where $U(s) = \sum_{\traj:\, o \to s} \exp(\sum_t v(s_t, a_t))$ is the upstream weight, the general-$v$ counterpart of $W$ accumulated from the origin (Proposition~\ref{prop:db_stoch}, Step~1). The converged forward policy is therefore
\begin{align}
\PF(a \mid s) = \frac{F(s \to s'_a)}{F(s)} = \frac{e^{v(s,a)}\, W(s'_a)}{W(s)}
= \frac{\exp\bigl(v(s,a) + V_{\mathrm{soft}}(s'_a)\bigr)}{\sum_{a'} \exp\bigl(v(s,a') + V_{\mathrm{soft}}(s'_{a'})\bigr)} = \pi^*_{\mathrm{MaxEnt}}(a \mid s),
\end{align}
using \eqref{eq:logW_equals_V} and $W(s) = \sum_{a'} e^{v(s,a')} W(s'_{a'})$.

This is consistent with the equivalence of \citet{tiapkin2024gflownet}, which establishes that a converged GFlowNet is entropy-regularized RL on a \emph{constructed} MDP whose per-step rewards combine the terminal $\log \Rew$ with intermediate $\log \PB(s \mid s')$ terms; in that constructed MDP the identity $\log F = V$ holds. Under the standard flow convention used here, $F(s) = U(s) \cdot W(s)$, so the soft value function corresponds to the forward-looking factor $W$, not to the state flow $F$ itself; the two coincide only where $U(s) = 1$, e.g., at the origin.

\medskip
\noindent\textbf{Step 3: Transitivity.}

Combining Steps~1 and 2:
\begin{align}
\log W(s) &= V_{\mathrm{soft}}(s) = V_{\mathrm{RL}}(s) \quad \forall\, s \in \Sset, \\
\PF(a \mid s) &= \pi^*_{\mathrm{MaxEnt}}(a \mid s) = P_{\mathrm{RL}}(a \mid s) \quad \forall\, s \in \Sset,\; a \in \Aset(s). \qedhere
\end{align}
\end{proof}

\begin{remark}[Qualifiers on the Three-Way Equivalence]
\label{rem:qualifiers}
Four conditions underlie the equivalence:
\begin{enumerate}
    \item \textbf{Convergence}: The equivalence holds at the fixed point of each framework. The three use different optimization procedures (TB/DB/FM loss minimization, soft Bellman backup, and maximum likelihood estimation), which may exhibit different convergence rates and finite-sample behavior.
    \item \textbf{DAG assumption}: Required for the GFlowNet $\equiv$ MaxEnt RL result \citep{tiapkin2024gflownet}. Enforced via reasonable link restriction or state augmentation (\Cref{def:dag}). Note that Dial's STOCH \citep{dial1971probabilistic} shares this restriction (operating only on reasonable links), whereas Recursive Logit \citep{fosgerau2013link} itself supports cyclic networks; the DAG requirement is imposed by our GFlowNet formulation.
    \item \textbf{Additive reward}: Exact equivalence with Recursive Logit requires $\Rew(\traj) = \exp(\sum_t v(s_t, a_t))$, i.e., the log-reward decomposes as a sum of per-step utilities. GFlowNet with non-additive $\Rew(\traj)$ generalizes standard (additive-cost, Markov) Recursive Logit (see Proposition~\ref{thm:strict}).
    \item \textbf{Markov property}: Recursive Logit assumes Markov state, meaning the link choice probability depends only on the current state, not the trajectory history. GFlowNet with augmented state (including visited links) captures non-Markov route choice behavior.
\end{enumerate}
\end{remark}

\subsection{Proof of Proposition~\ref{prop:objective_map}: Training Objective Correspondences}
\label{sec:proof_objectives}

We prove each component of Proposition~\ref{prop:objective_map} separately. The FM $\leftrightarrow$ flow conservation and DB $\leftrightarrow$ Dial's STOCH correspondences hold under the sequential construction (\Cref{def:mdp_seq}), where intermediate GFlowNet states correspond to road links at intersections.

\subsubsection{Flow Matching $\equiv$ Flow Conservation}
\label{sec:proof_fm}

\begin{proof}
We work under the sequential construction (\Cref{def:mdp_seq}), where each GFlowNet state $s$ corresponds to a road link $e$.

The GFlowNet Flow Matching (FM) condition requires that at each intermediate state $s$ (neither initial nor terminal):
\begin{equation}
\label{eq:fm_condition}
\sum_{s' : s' \to s} F(s' \to s) = \sum_{s'' : s \to s''} F(s \to s''),
\end{equation}
where $F(s' \to s) = F(s') \cdot \PF(s | s')$ is the edge flow from $s'$ to $s$. This states that total probability flow into state $s$ equals total probability flow out of state $s$.

Since each state $s$ corresponds to a road link $e$, the GFlowNet edge flow $F(s' \to s)$ represents the probability flow from state $s'$ (link $e'$) to state $s$ (link $e$). Under the identification $F(s' \to s) \propto q_{e', e}$ (where $q_{e', e}$ is the traffic flow transitioning from link $e'$ to link $e$), the FM condition becomes:
\begin{equation}
\sum_{e' : e' \to e} q_{e', e} = \sum_{e'' : e \to e''} q_{e, e''},
\end{equation}
which is the flow conservation law at the junction connecting link $e$ to its downstream links:
\begin{equation}
\sum_{j : (j,i) \in A} q_{ji} = \sum_{k : (i,k) \in A} q_{ik}.
\end{equation}
Both are purely local (node-level) constraints that involve no path-level information. The FM loss penalizes violations of this conservation law at each intermediate node, just as traffic assignment algorithms enforce flow conservation at each non-centroid node.

In addition to intermediate conservation, the FM condition includes boundary constraints: $F(s_0) = \Zpart$ at the source (corresponding to total demand $q^{rs}$ generated at the origin) and $F(d) = \Zpart$ at the destination, where all routes terminate on the sequential construction (corresponding to flow absorption at the destination). These boundary conditions complete the analogy to the feasibility set in traffic assignment, which requires demand conservation alongside node-level flow balance. They carry only the total demand. On this construction the conservation condition with these boundaries is satisfied by any forward policy, with the state flows defined by forward accumulation, so FM constrains the loading's conservation structure but not the route distribution.
\end{proof}

\subsubsection{Detailed Balance $\equiv$ Dial's STOCH}
\label{sec:proof_db}

\begin{proof}
We again work under sequential construction (\Cref{def:mdp_seq}), where states correspond to road links.

The GFlowNet Detailed Balance (DB) condition requires that for each transition $(s \to s')$:
\begin{equation}
\label{eq:db_condition}
F(s) \cdot \PF(s' | s) = F(s') \cdot \PB(s | s').
\end{equation}
The form trained in Experiment~1 \revtwo{is the loss \eqref{eq:db_loss_bg}, which} carries the link factor explicitly, $F(s) \cdot \PF(s'|s) = e^{-\theta c_{s \to s'}} F(s') \cdot \PB(s|s')$ with $F(d)$ fixed (Appendix~\ref{sec:appendix_per_exp}). The two forms place the reward in different terms and call for different fixed backward policies to target the route distribution (\Cref{sec:bg_gflownet}). The marginalization over parents below applies to either form, with the link factor carried along in the edge-reward case.

\noindent\textbf{Recovering Dial's forward loading.}
Summing the DB condition \eqref{eq:db_condition} over all parents $s$ of a given state $s'$:
\begin{equation}
\sum_{s : s \to s'} F(s) \cdot \PF(s' | s) = F(s') \sum_{s : s \to s'} \PB(s | s') = F(s'),
\end{equation}
where the last equality uses $\sum_{s} \PB(s | s') = 1$ (the backward policy is a proper distribution over parents). This yields:
\begin{equation}
\label{eq:db_forward}
F(s') = \sum_{s : s \to s'} F(s) \cdot \PF(s' | s).
\end{equation}

In Dial's STOCH algorithm \citep{dial1971probabilistic}, the ``weight'' at node $j$ is computed by forward accumulation:
\begin{equation}
w(j) = \sum_{i : (i,j) \in A} w(i) \cdot P(a_{ij} \mid i),
\end{equation}
where $w(i)$ is the weight at node $i$ and $P(a_{ij} \mid i)$ is the probability of choosing link $(i,j)$ from node $i$. Under the identification $F(s) \mapsto w(i)$ and $\PF(s' | s) \mapsto P(a_{ij} | i)$, Equation~\eqref{eq:db_forward} is identical to Dial's forward loading.

\noindent\textbf{Shared Markov property.}
Both DB and Dial's STOCH enforce the Markov property: the probability of choosing the next link depends only on the current state (node), not on the trajectory history. The consequence differs by method. Dial's STOCH evaluates this Markov splitting in closed form in two passes, so locality costs it nothing. For the DB objective the consequence is a condition on the backward policy. Multiplying the DB condition along a route (\Cref{sec:bg_gflownet}) shows that its fixed point is the route distribution only when the trajectory product of $\PB$ is the same for every route. The uniform-over-parents choice does not satisfy this on networks with shared sub-paths, and DB then converges exactly to the resulting closed-form distribution rather than to the logit target (Experiment~1).
\end{proof}

\begin{proposition}[DB-STOCH Closed-Form Equivalence]
\label{prop:db_stoch}
Let $G = (N, A)$ be a DAG (enforced via the reasonable link restriction of \Cref{def:dag}) with origin $o$ and destination $d$, and let $c_a > 0$ denote the cost of link $a \in A$. Define the terminal reward $\Rew(\traj) = \exp(-\theta\, C_\traj)$ for each $o {\to} d$ route $\traj$, where $C_\traj = \sum_{a \in \traj} c_a$ is the additive route cost (Assumption~1) and $\theta > 0$ is the scale parameter.

States of the sequential construction (\Cref{def:mdp_seq}) are links, but on a Dial-restricted DAG with additive costs the feasible continuations and all downstream costs depend on a link only through the node it enters, so below we index states by that node and write $\mathrm{succ}(s) \subseteq N$ accordingly.

Consider a consistent GFlowNet (\Cref{def:gflownet}) on the sequential construction DAG (\Cref{def:mdp_seq}), with state flow and backward policy defined from its route distribution as in Step~1 of the proof. It satisfies the Detailed Balance condition
\begin{equation}
\label{eq:db_stoch_db}
F(s) \cdot \PF(s' \mid s) = F(s') \cdot \PB(s \mid s')
\quad \forall\, (s, s') \in A.
\end{equation}

Then the forward policy at convergence is:
\begin{equation}
\label{eq:db_stoch_pf}
\PF(s' \mid s) = \frac{\exp(-\theta\, c_{s \to s'}) \cdot W(s')}{\displaystyle\sum_{s'' \in \mathrm{succ}(s)} \exp(-\theta\, c_{s \to s''}) \cdot W(s'')},
\end{equation}
where $\mathrm{succ}(s) = \{s'' \in N : (s, s'') \in A\}$ and
\begin{equation}
\label{eq:db_stoch_W}
W(s) = \sum_{\traj:\, s \to d} \exp\!\bigl(-\theta\, C_\traj\bigr)
\end{equation}
is the downstream route weight, i.e., the total Boltzmann-weighted cost of all routes from $s$ to the destination $d$.

This is exactly Dial's~\citeyearpar{dial1971probabilistic} STOCH link loading formula:
\begin{equation}
\label{eq:dial_stoch_formula}
P_{\mathrm{STOCH}}(s' \mid s) = \frac{L(s \to s') \cdot W(s')}{\displaystyle\sum_{s'' \in \mathrm{succ}(s)} L(s \to s'') \cdot W(s'')},
\end{equation}
where $L(a) = \exp(-\theta\, c_a)$ is the link likelihood and $W(\cdot)$ is computed by backward recursion from the destination.

Moreover, the flow-consistent backward policy induced by the same flows is:
\begin{equation}
\label{eq:db_stoch_pb}
\PB(s \mid s') = \frac{F(s \to s')}{F(s')} = \frac{U(s) \cdot \exp(-\theta\, c_{s \to s'})}{U(s')},
\end{equation}
where $U(s) = \sum_{\traj:\, o \to s} \exp(-\theta\, C_\traj)$ is the upstream route weight. This corresponds to Dial's backward-pass flow disaggregation. Its trajectory product is $\prod_{t=0}^{T-1} \PB(s_t \mid s_{t+1}) = \Rew(\traj)\,U(o)/U(d) = \Rew(\traj)/\Zpart$, since $U(o) = 1$ and $U(d) = \Zpart$: this backward policy carries the route distribution across the shared terminal state, and the reward enters \eqref{eq:db_stoch_db} only through the flows. The DB training objective of \Cref{sec:bg_gflownet} instead fixes $\PB$ in advance and places the route reward on the trajectory. Its unique fixed point is $P(r) \propto \Rew(r) \prod_{t} \PB(s_t \mid s_{t+1})$ (proof of Proposition~\ref{prop:tb_pathlogit}), whose forward policy is \eqref{eq:db_stoch_pf} exactly when that product is route-independent. The induced policy \eqref{eq:db_stoch_pb} is not such a choice: fixed in advance, it would yield $P(r) \propto \Rew(r)^2$.
\end{proposition}

\begin{proof}
The proof proceeds in three steps: (1)~we derive the node and edge flows in closed form using the $U$-$W$ factorization, (2)~we extract the forward policy, and (3)~we identify the result with Dial's formula.

\medskip
\noindent\textbf{Step 1: Node and edge flow decomposition on a DAG.}

For a consistent GFlowNet (\Cref{def:gflownet}), define the state flow $F(s)$ at any intermediate node $s$ as the total reward of all routes passing through $s$:
\begin{equation}
\label{eq:flow_decomp}
F(s) = \sum_{\traj \ni s} \Rew(\traj),
\end{equation}
where the sum ranges over all complete $o {\to} d$ routes that include $s$.
This is the flow that the route distribution $\Rew/\Zpart$ induces on the DAG, i.e., the total trajectory probability through $s$ scaled by the partition function~\citep{bengio2023gflownet}. On the sequential construction it is defined from the route distribution rather than derived from the DB condition.

For the additive reward $\Rew(\traj) = \exp(-\theta\,C_\traj)$, any route $\traj$ through $s$ decomposes into an upstream segment $\traj^{\uparrow}$ from $o$ to $s$ and a downstream segment $\traj^{\downarrow}$ from $s$ to $d$, with $C_\traj = C_{\traj^{\uparrow}} + C_{\traj^{\downarrow}}$ by additivity.
Therefore:
\begin{equation}
\label{eq:flow_UW}
F(s) = \sum_{\traj^{\uparrow}:\, o \to s} \exp\!\bigl(-\theta\, C_{\traj^{\uparrow}}\bigr) \cdot \sum_{\traj^{\downarrow}:\, s \to d} \exp\!\bigl(-\theta\, C_{\traj^{\downarrow}}\bigr) = U(s) \cdot W(s),
\end{equation}
where
\begin{equation}
U(s) = \sum_{\traj:\, o \to s} \exp\!\bigl(-\theta\, C_\traj\bigr), \qquad W(s) = \sum_{\traj:\, s \to d} \exp\!\bigl(-\theta\, C_\traj\bigr)
\end{equation}
are the upstream and downstream weight functions, respectively.
At the boundary: $U(o) = 1$ (empty path, zero cost) and $W(d) = 1$ (empty path, zero cost).

Similarly, the edge flow through $(s, s')$ equals the total reward of all routes using that edge:
\begin{equation}
\label{eq:edge_flow_direct}
F(s \to s') = \sum_{\traj \ni (s, s')} \Rew(\traj) = U(s) \cdot \exp(-\theta\, c_{s \to s'}) \cdot W(s'),
\end{equation}
because each route through $(s, s')$ consists of an $o {\to} s$ segment (contributing $U(s)$), the link $s {\to} s'$ (contributing $\exp(-\theta\, c_{s \to s'})$), and an $s' {\to} d$ segment (contributing $W(s')$).

\medskip
\noindent\textbf{Step 2: Forward and backward policies from the flow decomposition.}

The forward policy is the ratio of edge flow to node flow:
\begin{equation}
\PF(s' \mid s) = \frac{F(s \to s')}{F(s)} = \frac{U(s) \cdot \exp(-\theta\, c_{s \to s'}) \cdot W(s')}{U(s) \cdot W(s)} = \frac{\exp(-\theta\, c_{s \to s'}) \cdot W(s')}{W(s)}.
\end{equation}

Since $W(s) = \sum_{s'' \in \mathrm{succ}(s)} \exp(-\theta\, c_{s \to s''}) \cdot W(s'')$ by the backward recursion for downstream weights, we arrive at:
\begin{equation}
\label{eq:pf_final}
\boxed{\PF(s' \mid s) = \frac{\exp(-\theta\, c_{s \to s'}) \cdot W(s')}{\displaystyle\sum_{s'' \in \mathrm{succ}(s)} \exp(-\theta\, c_{s \to s''}) \cdot W(s'')}}.
\end{equation}

The flow-consistent backward policy is obtained analogously:
\begin{equation}
\label{eq:pb_derived}
\PB(s \mid s') = \frac{F(s \to s')}{F(s')} = \frac{U(s) \cdot \exp(-\theta\, c_{s \to s'}) \cdot W(s')}{U(s') \cdot W(s')} = \frac{U(s) \cdot \exp(-\theta\, c_{s \to s'})}{U(s')}.
\end{equation}
Note that $\PB$ is \emph{not} uniform over parents; it is weighted by the upstream route weight and link cost, reflecting the asymmetry in how traffic reaches node $s'$ from different predecessors. This non-uniform backward policy is the GFlowNet analog of Dial's backward-pass flow disaggregation, where traffic at each node is split back to predecessors in proportion to the flow that arrived through each incoming link.

One can verify that the DB condition~\eqref{eq:db_stoch_db} is satisfied: $F(s) \cdot \PF(s' \mid s) = U(s) \cdot \exp(-\theta\, c_{s \to s'}) \cdot W(s') = F(s') \cdot \PB(s \mid s')$.

\medskip
\noindent\textbf{Step 3: Identification with Dial's STOCH.}

Dial's~\citeyearpar{dial1971probabilistic} STOCH algorithm operates on a DAG of reasonable links and assigns link choice probabilities via:
\begin{equation}
P_{\mathrm{STOCH}}(s' \mid s) = \frac{L(s \to s') \cdot W(s')}{\displaystyle\sum_{s'' \in \mathrm{succ}(s)} L(s \to s'') \cdot W(s'')},
\end{equation}
where $L(a) = \exp(-\theta\, c_a)$ is the link likelihood\footnote{Dial's original formulation uses $L_{ij} = \exp(\theta(L_j - L_i - t_{ij}))$ where $L_i$ is the shortest-path label from origin to $i$. On the DAG of reasonable links, $\exp(\theta L_j)$ is absorbed into the node weight $W(j)$, reducing the formula to $L_{ij} = \exp(-\theta\, c_{ij})$ up to factors captured by $W$.} and $W(s')$ is computed by backward pass from the destination: $W(d) = 1$, $W(s) = \sum_{s' \in \mathrm{succ}(s)} L(s \to s') \cdot W(s')$.

Setting $L(s \to s') = \exp(-\theta\, c_{s \to s'})$, the GFlowNet forward policy~\eqref{eq:pf_final} is \emph{identical} to the Dial STOCH formula~\eqref{eq:dial_stoch_formula}, term by term.
Both formulas decompose the link choice probability into a product of the link likelihood and the downstream route weight, normalized over all feasible successors.
The $W(\cdot)$ function in both cases satisfies the same backward recursion and serves the same role: it propagates information about all downstream route options back to the current decision point.
Furthermore, the GFlowNet backward policy $\PB$~\eqref{eq:pb_derived} corresponds to Dial's backward pass: in both, flow at a node is disaggregated to predecessors in proportion to upstream weight times link likelihood, i.e., $U(s) \cdot L(s \to s')$.

The equivalence is exact, not approximate, under three conditions that are shared by both frameworks:
\begin{enumerate}
\item \textbf{DAG structure}: Both operate on acyclic networks (GFlowNet requires a DAG by construction; Dial's STOCH restricts to reasonable links that form a DAG).
\item \textbf{Additive costs}: $C_\traj = \sum_{a \in \traj} c_a$, enabling the $U$-$W$ factorization~\eqref{eq:flow_UW} and Dial's backward recursion.
\item \textbf{Boltzmann reward}: $\Rew(\traj) = \exp(-\theta\, C_\traj)$, which maps GFlowNet's reward-proportional sampling to Dial's logit-based choice model.
\end{enumerate}

Under these conditions, a consistent GFlowNet's forward policy equals the link choice probabilities of Dial's STOCH algorithm term by term. Training with the DB objective reaches this fixed point only with a backward policy whose trajectory product is route-independent (\Cref{sec:bg_gflownet}, Experiment~1). The two methods differ in their computational approach: Dial's STOCH computes $W(\cdot)$ by exact backward induction, whereas GFlowNet learns the policy by stochastic gradient descent on the DB loss. For single-OD, fixed-cost loading the exact recursion is strictly faster; the learned policy's potential advantages lie in conditional amortization across OD pairs and contexts (Experiment~3) and in settings where exact recursions do not apply, such as learned or non-additive rewards.
\end{proof}

\subsubsection{Trajectory Balance $\leftrightarrow$ Path-Based Logit Loading}
\label{sec:proof_tb}

\begin{proposition}[TB-Path-Based Logit Correspondence]
\label{prop:tb_pathlogit}
Under the sequential construction (\Cref{def:mdp_seq}) with additive Boltzmann reward $\Rew(\traj) = \exp(-\theta C_r)$ (Assumption~1):
\begin{enumerate}
    \item[(i)] The TB fixed point yields $P(r) = P_{\mathrm{logit}}(r \mid w)$ for all routes $r \in \Rset_w$.
    \item[(ii)] The TB residual $\Delta(\traj)$ corresponds to the generalized cost residual $G_k^{rs} - \mu^{rs}$ of \citet{bekhor2005path}, with equilibrium conditions $\Delta(\traj) = 0 \Leftrightarrow G_k^{rs} = \mu^{rs}$.
    \item[(iii)] The TB and GP2 gradient structures both operate at the path level.
\end{enumerate}
\end{proposition}

\begin{proof}

\noindent\textbf{Part 1: Fixed-point equivalence.}
The Trajectory Balance (TB) condition \citep{malkin2022trajectory} requires that for each complete trajectory $\traj = (s_0, s_1, \ldots, s_T)$:
\begin{equation}
\label{eq:tb_condition}
\Zpart \cdot \prod_{t=0}^{T-1} \PF(s_{t+1} | s_t) = \Rew(\traj) \cdot \prod_{t=0}^{T-1} \PB(s_t | s_{t+1}).
\end{equation}

The probability of generating trajectory $\traj$ under the forward policy is $P(\traj) = \prod_{t=0}^{T-1} \PF(s_{t+1} | s_t)$. At convergence (when the TB loss reaches zero), rearranging \eqref{eq:tb_condition}:
\begin{equation}
P(\traj) = \frac{\Rew(\traj)}{\Zpart} \cdot \prod_{t=0}^{T-1} \PB(s_t | s_{t+1}).
\end{equation}
Under the sequential construction (\Cref{def:mdp_seq}) each route $r$ is a complete trajectory $\traj_r$, so $P(r) = P(\traj_r)$, but distinct routes share terminal states (\Cref{def:gflownet}), so the backward products do not cancel in any marginal. With a backward policy present, the fixed point is $P(r) \propto \Rew(r) \prod_t \PB(s_t | s_{t+1})$, which equals $\Rew(r)/\Zpart$ exactly when the trajectory product of $\PB$ is route-independent. The experiments use the forward-only form of Appendix~\ref{sec:appendix_per_exp}, in which the backward product is identically one. Its zero set is $\Zpart \cdot P(\traj_r) = \Rew(r)$ for every route, and summing over routes gives $\Zpart = \sum_{r \in \Rset_w} \Rew(r)$ and $P(r) = \Rew(r)/\Zpart$.
Setting $\Rew(\traj) = \exp(-\theta \cdot C_r)$:
\begin{equation}
P(r) = \frac{\exp(-\theta \cdot C_r)}{\sum_{r' \in \Rset_w} \exp(-\theta \cdot C_{r'})} = P_{\mathrm{logit}}(r \mid w),
\end{equation}
which is exactly the logit route choice probability (\Cref{def:sue}).

\noindent\textbf{Part 2: Objective function correspondence.}
We now show that the TB loss and the path-based logit loading objective of \citet{fisk1980developments} share the same equilibrium conditions and gradient structure, though their optimization landscapes differ (Fisk's program is strictly convex in path flows with a unique minimizer; the TB loss is non-convex in policy parameters).

\emph{Fisk's path-based objective.}
The path-based formulation of \citet{fisk1980developments} solves:
\begin{equation}
\label{eq:fisk}
\min_{\{f_k^{rs}\}} \; \sum_{a \in A} \int_0^{x_a} c_a(u)\,du \;+\; \frac{1}{\theta} \sum_{rs} \sum_{k \in \mathcal{K}_{rs}} f_k^{rs} \ln f_k^{rs},
\end{equation}
subject to demand conservation $\sum_k f_k^{rs} = q^{rs}$ and non-negativity $f_k^{rs} \geq 0$, where $f_k^{rs}$ is the flow on path $k$ for OD pair $rs$, $x_a = \sum_{rs}\sum_{k} \delta_{ak}^{rs} f_k^{rs}$ is the aggregate link flow, and $\delta_{ak}^{rs}$ is 1 if path $k$ uses link $a$.
The first term is the Beckmann integral (total system cost under congestion) and the second is a negative entropy regularizer that prevents flow concentration.

\emph{TB loss in log space.}
The TB loss for a sampled trajectory $\traj$ corresponding to route $r$ is:
\begin{equation}
\label{eq:tb_loss_proof}
\mathcal{L}_{\text{TB}}(\traj) = \left(\underbrace{\log \Zpart + \sum_{t=0}^{T-1} \log \PF(s_{t+1} \mid s_t)}_{\text{forward log-probability} + \log Z} - \Bigl(\underbrace{\log \Rew(\traj) + \sum_{t=0}^{T-1} \log \PB(s_t \mid s_{t+1})}_{\text{log-reward} + \text{backward log-prob}}\Bigr)\right)^{\!2}.
\end{equation}

Under the identification $f_k^{rs} = q^{rs} \cdot P(r_k \mid w_{rs})$ and additive reward $\Rew(\traj) = \exp(-\theta \cdot C_r)$, the key quantities map as follows: path flow $f_k^{rs}$ corresponds to terminal probability $P(r) = \Rew(r)/\Zpart$; the generalized cost $G_k^{rs} = C_k^{rs} + \tfrac{1}{\theta}\ln f_k^{rs}$ corresponds to the TB residual $\Delta(\traj) = \log\Zpart + \log P(\traj) - \log\Rew(\traj) - \sum_t \log \PB$; and the Fisk convex program \eqref{eq:fisk} corresponds to the TB loss $\mathcal{L}_{\text{TB}} = \Delta(\traj)^2$ (though the optimization landscapes differ: Fisk's is strictly convex with a unique minimizer; the TB loss is non-convex in policy parameters $\phi$).

The Fisk objective \eqref{eq:fisk} at equilibrium satisfies the KKT condition $G_k^{rs} = C_k^{rs} + \tfrac{1}{\theta}\ln f_k^{rs} = \mu^{rs}$ for all used routes~\citep{bekhor2005path}, where equal generalized cost across routes is equivalent to the logit form $P(r_k) \propto \exp(-\theta C_k^{rs})$.
The TB residual $\Delta(\traj)$ is the GFlowNet analog: at the fixed point $\Delta(\traj) = 0$ for all trajectories, just as $G_k^{rs} = \mu^{rs}$ for all used routes.
Under the additive reward mapping, $G_k^{rs} - \mu^{rs} = \tfrac{1}{\theta}\Delta(\traj)$.
To verify: at the logit equilibrium, $G_k^{rs} = C_k^{rs} + \tfrac{1}{\theta}\ln f_k^{rs}$ and $\mu^{rs} = -\tfrac{1}{\theta}\ln \Zpart_w + \tfrac{1}{\theta}\ln q^{rs}$, where $\Zpart_w = \sum_j \exp(-\theta C_j^{rs})$.
Using $f_k^{rs} = q^{rs} \cdot P(r_k \mid w)$ and $\ln P(r_k \mid w) = -\theta C_k^{rs} - \ln \Zpart_w$:
\begin{align}
G_k^{rs} - \mu^{rs} &= C_k^{rs} + \tfrac{1}{\theta}\bigl(\ln q^{rs} + \ln P(r_k \mid w)\bigr) + \tfrac{1}{\theta}\ln \Zpart_w - \tfrac{1}{\theta}\ln q^{rs} \notag\\
&= C_k^{rs} + \tfrac{1}{\theta}\ln P(r_k \mid w) + \tfrac{1}{\theta}\ln \Zpart_w = C_k^{rs} - C_k^{rs} = 0,
\end{align}
confirming that the equilibrium conditions are equivalent: $\Delta(\traj) = 0$ for all $\traj$ if and only if $G_k^{rs} = \mu^{rs}$ for all used routes $k$.

The gradient structures also correspond.
The GP2 descent direction of \citet{bekhor2005path} is $d_k^{rs} = (Q^{-1})_{kk}(\bar{G}^{rs} - G_k^{rs})$, a path-level residual scaled by the Hessian diagonal.
The TB gradient is $\nabla_\phi \mathcal{L}_{\text{TB}} = 2\Delta(\traj) \cdot \nabla_\phi \sum_t \log P_{F,\phi}(s_{t+1} \mid s_t)$: both use a path-level residual to update toward equilibrium.
Both TB and GP2 operate at the path level, enabling route-specific residual-driven updates. The analogy to the zigzagging of link-based \emph{equilibrium} algorithms on networks with shared sub-paths~\citep[\S3.1]{bekhor2005path} is structural rather than exact: that literature concerns congested equilibrium computation, whereas our empirical observation concerns stochastic gradient training on fixed-cost loading. In both cases the residual is a property of the whole route.
\end{proof}

\subsubsection{Partition Function $\equiv$ \texorpdfstring{\revtwo{Accessibility}}{Accessibility}}
\label{sec:proof_logsum}

\begin{proof}
By definition of the GFlowNet partition function (\Cref{def:gflownet}):
\begin{equation}
\Zpart = \sum_{x \in \mathcal{X}} \Rew(x).
\end{equation}

Setting $\Rew(x) = \exp(-\theta \cdot C_r)$ for the route $r$ corresponding to terminal $x$:
\begin{equation}
\Zpart = \sum_{r \in \Rset_w} \exp(-\theta \cdot C_r).
\end{equation}

Taking the logarithm \revtwo{gives the accessibility of OD pair $w$ \citep{benakiva1999discrete, sheffi1985urban}}:
\begin{equation}
\revtwo{\log \Zpart = \log \sum_{r \in \Rset_w} \exp(-\theta \cdot C_r) = A_w},
\end{equation}
where $A_w$ is the \revtwo{accessibility} measure (expected maximum utility\revtwo{, in utility units}) for OD pair $w$ \citep{benakiva1999discrete}. \revtwo{Accessibility} is a standard measure of connectivity quality in transportation planning: it quantifies how well-connected an OD pair is, accounting for all available routes and their quality. It is higher when many good (low-cost) routes exist and lower when routes are few or costly.

In a conditional GFlowNet where generation is conditioned on context $c$ (time of day, driver type, etc.), the partition function becomes context-dependent:
\begin{equation}
\revtwo{\log \Zpart(c) = \log \sum_{x \in \mathcal{X}} \Rew(x \mid c)}.
\end{equation}
This provides a \emph{learned, context-dependent accessibility measure} \revtwo{that generalizes the classical one to vary} with time, user characteristics, and other features. The gradient \revtwo{of $\log \Zpart$ with respect to network features} gives the sensitivity of accessibility to infrastructure changes, with direct applications in transportation planning and equity analysis.
\end{proof}

\subsection{Proof of Strict Containment (GFlowNet Generalizes the Additive-Cost Logit Family)}
\label{sec:proof_strict}

\begin{proposition}[GFlowNet Strictly Generalizes the Additive-Cost Logit Family]
\label{thm:strict}
The class of route choice distributions expressible by GFlowNet strictly contains the class expressible by the additive-cost logit model. Specifically:
\begin{enumerate}
    \item Every additive-cost logit route choice distribution is a GFlowNet distribution (Proposition~\ref{thm:sue_gflownet}).
    \item There exist GFlowNet terminal distributions that cannot be produced under Assumption~1 for any choice of link costs and scale parameter.
\end{enumerate}
\end{proposition}

\begin{proof}
Part~(1) is established by Proposition~\ref{thm:sue_gflownet}.

For part~(2), we construct an explicit counterexample. Consider a GFlowNet with non-additive reward:
\begin{equation}
\Rew(\traj) = \exp(-\theta \cdot C_r) \cdot g(\traj),
\end{equation}
where $g(\traj)$ is a trajectory-level function that cannot be decomposed as a product of per-link terms. For concreteness, let $g(\traj) = \exp\!\bigl(-\beta \sum_{t=1}^{T-1} \mathbf{1}[\chi(e_t) \neq \chi(e_{t-1})]\bigr)$ with $\beta > 0$, where $\chi(e)$ denotes the road class of link $e$. This penalizes trajectories with frequent road-class transitions (e.g., alternating between highways and local roads), capturing a driver's preference for route consistency. The indicator function $\mathbf{1}[\chi(e_t) \neq \chi(e_{t-1})]$ depends on consecutive link pairs, making $g(\traj)$ inherently non-additive over individual links.

The resulting GFlowNet distribution is:
\begin{equation}
P_{\mathrm{GFlowNet}}(\traj) = \frac{\Rew(\traj)}{\Zpart'} = \frac{\exp(-\theta \cdot C_r) \cdot g(\traj)}{\sum_{\traj'} \exp(-\theta \cdot C_{r'}) \cdot g(\traj')}.
\end{equation}

In log form:
\begin{equation}
\log P_{\mathrm{GFlowNet}}(\traj) = -\theta \sum_{a \in r} c_a + \log g(\traj) - \log \Zpart'.
\end{equation}

For this distribution to be expressible as an additive-cost logit model, we would need a cost function $\tilde{C}_r = \sum_{a \in r} \tilde{c}_a$ (with some per-link costs $\tilde{c}_a$) such that:
\begin{equation}
\log P(\traj) = -\tilde{\theta} \sum_{a \in r} \tilde{c}_a - \log \tilde{Z}.
\end{equation}

This requires $\log g(\traj) = \sum_{a \in r} (\theta c_a - \tilde{\theta} \tilde{c}_a) + (\log \Zpart' - \log \tilde{Z})$, i.e., $\log g(\traj)$ must be expressible as a sum of per-link terms.

We show this is impossible by exhibiting an overdetermined linear system with no solution. Consider a node $m$ with two incoming links $a = (\cdot, m)$ and $b = (\cdot, m)$ having road classes $\chi(a) = H$ and $\chi(b) = L$, and two outgoing links $c = (m, \cdot)$ and $d = (m, \cdot)$ with $\chi(c) = H$ and $\chi(d) = L$. Concretely, take the four-route network in which the origin connects to $m$ via $a$ and $b$ and $m$ connects to the destination via $c$ and $d$: the four routes are the pairwise combinations, identical except for the class transition at $m$, so the constant $K$ below is common to all four equations. Let $\alpha_e = \theta c_e - \tilde{\theta}\tilde{c}_e$ denote the per-link adjustment that an additive decomposition would require. The road-class transition penalties at $m$ for the four route segments through $m$ yield:
\begin{alignat}{3}
&\ldots \to a \to m \to c \to \ldots &&\quad (H \to H):&\quad &\alpha_a + \alpha_c = K, \label{eq:strict_1}\\
&\ldots \to a \to m \to d \to \ldots &&\quad (H \to L):&\quad &\alpha_a + \alpha_d = K - \beta, \label{eq:strict_2}\\
&\ldots \to b \to m \to c \to \ldots &&\quad (L \to H):&\quad &\alpha_b + \alpha_c = K - \beta, \label{eq:strict_3}\\
&\ldots \to b \to m \to d \to \ldots &&\quad (L \to L):&\quad &\alpha_b + \alpha_d = K, \label{eq:strict_4}
\end{alignat}
where $K$ is a constant absorbing the partition function ratio. Subtracting \eqref{eq:strict_2} from \eqref{eq:strict_1} gives $\alpha_c - \alpha_d = \beta$; subtracting \eqref{eq:strict_4} from \eqref{eq:strict_3} gives $\alpha_c - \alpha_d = -\beta$. For any $\beta > 0$, this is a contradiction: no per-link costs $\tilde{c}_a$ exist that reproduce the pairwise transition penalties.

Therefore, the distribution $P_{\mathrm{GFlowNet}}$ lies outside the additive-cost logit class for any choice of link costs and scale parameter, establishing strict containment.
\end{proof}

\begin{proposition}[Additive representability and identifiability on Dial-restricted networks]
\label{prop:additive_representability}
Let $\{R_w\}$ be the route sets for OD pairs $w$ on Dial-restricted DAGs over the link set $A$, let $D$ be the within-OD difference-incidence matrix, and let $g$ be the within-OD log-odds vector of a strictly positive target route-choice family.
\emph{(i)} The target is exactly representable by a link-additive logit model if and only if $\mathrm{rank}([D \mid g]) = \mathrm{rank}(D)$; the per-OD constants cancel in the within-OD differences and never enlarge the representable set.
\emph{(ii)} When the target is representable, the set of consistent link-cost vectors is an affine subspace of dimension $|A| - \mathrm{rank}(D)$, and only the projection of the link costs onto the row space of $D$ is identifiable from route choice.
\emph{(iii)} When the target is not representable, the minimum KL divergence from the additive-logit family is the value of a convex program, attained at a certifiable global optimum.
\end{proposition}

\begin{proof}[Proof of \Cref{prop:additive_representability}]
Write $\delta_r \in \{0,1\}^{|A|}$ for the incidence vector of route $r$, so that a link-additive logit model with cost vector $c \in \mathbb{R}^{|A|}$ assigns $P^c(r \mid w) \propto \exp(-\langle \delta_r, c \rangle)$ on $R_w$; the scale parameter is absorbed into $c$, which is free. Fix a reference route $r_w^0 \in R_w$ for each $w$. Let $D$ carry one row $(\delta_{r_w^0} - \delta_r)^{\top}$ for each $w$ and each $r \in R_w \setminus \{r_w^0\}$, and let $g$ collect the matching target log-odds $\log\bigl(P^{*}(r \mid w) / P^{*}(r_w^0 \mid w)\bigr)$, all finite because the target is strictly positive.

\emph{(i)} A strictly positive distribution on the finite set $R_w$ is determined by its log-odds against $r_w^0$ together with normalization. Hence $P^c(\cdot \mid w) = P^{*}(\cdot \mid w)$ for every $w$ if and only if $\langle \delta_{r_w^0} - \delta_r,\, c\rangle = \log\bigl(P^{*}(r \mid w)/P^{*}(r_w^0 \mid w)\bigr)$ for every $w$ and every $r \in R_w \setminus \{r_w^0\}$, that is, if and only if $Dc = g$. By the Rouch\'e-Capelli theorem this system is consistent if and only if $\mathrm{rank}([D \mid g]) = \mathrm{rank}(D)$. Adding a constant $\xi_w$ to every route utility within OD pair $w$ leaves $P^c(\cdot \mid w)$ unchanged and cancels from every difference $\delta_{r_w^0} - \delta_r$, so per-OD constants alter neither side of the criterion and cannot enlarge the representable set.

\emph{(ii)} If $Dc = g$ is consistent with particular solution $c_p$, its solution set is $c_p + \mathrm{null}(D)$, an affine subspace of dimension $|A| - \mathrm{rank}(D)$ by rank-nullity. Decomposing $c = c_{\mathrm{row}} + c_{\mathrm{null}}$ orthogonally with respect to $\mathrm{row}(D)$ gives $Dc = Dc_{\mathrm{row}}$, so the route choice probabilities depend on $c$ only through $c_{\mathrm{row}}$, and only that projection is identifiable from route choice.

\emph{(iii)} For any weights $\mu_w > 0$ the joint forward divergence is
\begin{equation*}
J(c) = \sum_w \mu_w\, \mathrm{KL}\bigl(P^{*}(\cdot \mid w) \,\big\|\, P^c(\cdot \mid w)\bigr)
= \sum_w \mu_w \Bigl[ -H\bigl(P^{*}(\cdot \mid w)\bigr) + \bigl\langle \mathbb{E}_{P^{*}(\cdot \mid w)}[\delta_r],\, c \bigr\rangle + \log \sum_{r \in R_w} e^{-\langle \delta_r,\, c\rangle} \Bigr].
\end{equation*}
The first term is constant in $c$, the second is linear in $c$, and the third is a log-sum-exp of affine functions of $c$ and so convex; a nonnegative combination preserves convexity, so $J$ is convex on $\mathbb{R}^{|A|}$. Along a nonzero direction $d \in \mathrm{row}(D)$, $J(c + t d)$ grows linearly in $t$ with coefficient $\sum_w \mu_w \bigl( \langle \mathbb{E}_{P^{*}(\cdot \mid w)}[\delta_r],\, d \rangle - \min_{r \in R_w} \langle \delta_r,\, d \rangle \bigr)$, whose summands are nonnegative and strictly positive wherever $\langle \delta_r, d \rangle$ is non-constant on $R_w$, which holds for at least one $w$ because $d$ lies in $\mathrm{row}(D)$ and $d \neq 0$. So $J$ is coercive on $\mathrm{row}(D)$ and constant along $\mathrm{null}(D)$, and its infimum is attained. Its gradient is the moment-matching residual
\begin{equation*}
\nabla J(c) = \sum_w \mu_w \Bigl( \mathbb{E}_{P^{*}(\cdot \mid w)}[\delta_r] - \mathbb{E}_{P^{c}(\cdot \mid w)}[\delta_r] \Bigr),
\end{equation*}
so every stationary point is a global minimum and the norm of this residual certifies global optimality at a computed solution. This is the maximum-entropy inverse reinforcement learning objective \citep{ziebart2008maximum} on the route-choice design matrix.
\end{proof}

The ingredients of \Cref{prop:additive_representability} are classical and we claim no novelty for them. Part~(i) is the Rouch\'e-Capelli consistency condition applied to the standard log-linear membership criterion \citep{mcfadden1974conditional}, and the cancellation of per-OD constants is the textbook fact that only utility differences are identified \citep{train2009discrete}. Part~(ii) is standard linear-model identifiability, whose shaping directions recover known reward-identifiability results for entropy-regularized models \citep{cao2021identifiability, skalse2023invariance, schlaginhaufen2023identifiability}. The convex program in part~(iii) is the maximum-entropy IRL objective \citep{ziebart2008maximum}, whose optimal value is the Kullback-Leibler divergence at the pseudo-true parameter of a misspecified conditional logit \citep{white1982maximum, csiszar1975divergence}. What is, to our knowledge, not previously stated is the composed statement in route-choice terms, a single certificate that tests representability of a specified target route-choice family in free link costs, characterizes the identifiable cost directions when the target is representable, and returns the exact minimum divergence when it is not. The closest antecedents are the misspecification test of \citet{mai2015misspecification}, which tests the same family from estimated models and sample data rather than certifying representability of a specified target family, and the identifiability certificates of \citet{schlaginhaufen2023identifiability}, which characterize the consistent reward set while assuming realizability by the reward class rather than testing it. Part~(ii) is a corollary-level specialization of these results to the route-choice difference-incidence matrix, not a contribution in its own right. The applied instance quantifies the known non-additivity of mean-standard-deviation reliability route costs \citep{gabriel1997road, xing2011finding} rather than discovering it.

On the eight Sioux Falls route sets, the certificate is numerically robust rather than a machine-precision artifact. Here $\mathrm{rank}(D) = 18$ and $\mathrm{rank}([D \mid g]) = 19$ are separated by spectral gaps of about fifteen and thirteen orders of magnitude, respectively (smallest retained singular values $\sigma_{18} = 8.1 \times 10^{-1}$ and $\sigma_{19} = 9.0 \times 10^{-3}$ against largest discarded values of order $10^{-16}$-$10^{-15}$), so the rank verdict is stable across any tolerance in that window. The identifiable-direction count of part~(ii) is likewise strict rather than a relabeling of reward shaping. The node-potential shaping perturbations satisfy $DB = 0$ exactly by telescoping, but restricted to the 44 links that appear in routes, the shaping subspace has dimension 23 while $\mathrm{null}(D)$ has dimension 26. As a result, three additive cost perturbations leave all eight route-choice distributions invariant without being node-potential gradients, and these directions are network-wide (no single-link direction exists, and the sparsest touches 36 of the 44 used links).

The certificate applies to strictly positive targets on the assumed Dial-restricted choice sets, so representability is always relative to the choice-set specification. $D$ tests additivity in \emph{free} link costs (the strongest form of the question), distinct from non-representability within a fixed feature basis. The convexity and global attainment in part~(iii) are classical results, invoked as ingredients rather than claimed as contributions. Consistent with the practical-necessity reading of Experiment~2c, the Sioux Falls joint additive floor certified positive by this result is numerically negligible (of order $10^{-6}$ in forward $\mathrm{KL}(\mathrm{target}\,\|\,\mathrm{model})$) and should be read as proof-of-mechanism for the certificate rather than as a material representational gap on these small route sets.

\section{Experimental Details}
\label{sec:appendix_experiments}

\subsection{Network Specifications}
\label{sec:appendix_networks}

\paragraph{Braess Network.}
4 nodes, 5 directed edges: $(0 \to 1, c=1)$, $(0 \to 2, c=2)$, $(1 \to 3, c=2)$, $(1 \to 2, c=0.5)$, $(2 \to 3, c=1)$. Origin $= 0$, destination $= 3$. Three routes: $r_1 = [0,1,3]$ ($C = 3.0$), $r_2 = [0,2,3]$ ($C = 3.0$), $r_3 = [0,1,2,3]$ ($C = 2.5$). With $\theta = 1$: $P_{\mathrm{logit}}(r_1) = 0.274$, $P_{\mathrm{logit}}(r_2) = 0.274$, $P_{\mathrm{logit}}(r_3) = 0.452$.

\paragraph{Grid DAGs.}
$K \times K$ grid with all four cardinal directions (up, down, left, right); the DAG structure is enforced per OD pair via Dial's~\citeyearpar{dial1971probabilistic} reasonable link restriction, retaining only links that reduce the Manhattan distance to the destination, which on a grid coincides with the two-sided criterion used for Sioux Falls. Edge costs drawn i.i.d.\ from $\mathrm{Uniform}(0.5, 2.0)$ with fixed random seed 42, except in Experiment~4, where each seed draws its own cost realization so that $\sigma_C$ is measured per seed. For corner-to-corner OD pairs, path counts follow $\binom{2(K{-}1)}{K{-}1}$: $3 \times 3 \to 6$, $5 \times 5 \to 70$, $7 \times 7 \to 924$, $9 \times 9 \to 12{,}870$, $12 \times 12 \to 705{,}432$, $15 \times 15 \to 4.0 \times 10^{7}$, $18 \times 18 \to 2.3 \times 10^{9}$, $20 \times 20 \to 3.5 \times 10^{10}$.

\paragraph{Sioux Falls Network.}
The Sioux Falls network~\citep{leblanc1975efficient} consists of 24 nodes and 76 directed links (38 undirected edges, each carrying two directed links). We use the standard Sioux Falls files from the Transportation Networks for Research repository\footnote{\url{https://github.com/bstabler/TransportationNetworks/tree/master/SiouxFalls}, distributed in the \texttt{.tntp} format} with link-specific free-flow travel times $t_a^0 \in [2, 10]$ minutes and capacities $\mathrm{cap}_a \in [4{,}824, 25{,}900]$ vehicles/hour.
Link costs follow the Bureau of Public Roads (BPR) formula:
\begin{equation}
c_a(x_a) = t_a^0 \left[1 + 0.15 \left(\frac{x_a}{\mathrm{cap}_a}\right)^4\right],
\end{equation}
where $x_a$ is the link flow. All experiments use free-flow conditions ($x_a = 0$), so $c_a = t_a^0$.
The 8 OD pairs used wherever Sioux Falls appears (Experiments~2c, 6 and 7) were selected to span a range of route set sizes and DAG complexities: $(1, 20)$, $(5, 21)$, $(3, 17)$, $(6, 15)$, $(2, 10)$, $(12, 20)$, $(8, 15)$, $(3, 22)$.
For each OD pair, Dial's reasonable link restriction retains only links $(i, j)$ satisfying $d(o, i) < d(o, j)$ and $d(j, d) < d(i, d)$, where $d(\cdot, \cdot)$ denotes shortest-path distance.
Two BFS passes further prune nodes not reachable from the origin or unable to reach the destination, yielding DAGs with 6-22 nodes and 2-12 routes per OD pair.

\subsection{GFlowNet Architecture and Training}
\label{sec:appendix_architecture}

\paragraph{Forward policy.}
2-layer MLP: input $= [\mathrm{onehot}(\text{current node}); \mathrm{onehot}(\text{destination})]$ (dimension $2 n_{\text{nodes}}$), hidden layers with ReLU activation, output dimension $= n_{\text{nodes}}$. Invalid actions masked via $\mathrm{logits}[i] \gets -10^9$ for $i \notin \mathcal{A}(s)$, followed by log-softmax. For state-augmented experiments (Experiments~2a-2c), the input is extended as described in Appendix~\ref{sec:appendix_per_exp}.

\paragraph{Backward policy.}
Not used by the forward-only TB loss, which constrains the trajectory distribution directly (\Cref{sec:method:training}). Since each route is one complete trajectory, the TB loss simplifies to $\mathcal{L}_{\text{TB}}(\traj) = (\log Z + \sum_t \log P_F(s_{t+1}|s_t) - \log R(\traj))^2$. The DB runs of Experiment~1 use a fixed backward policy, uniform over parents, $P_B(s|s') = 1/|\mathrm{pred}(s')|$, in the original comparison and the path-count policy $P_B(s|s') = N(s)/N(s')$, with $N(s)$ the number of origin-to-$s$ paths, in the fair comparison. The path-count product along any route is $1/|\Rset_w|$.

\paragraph{$\log Z$ estimator.}
\emph{Single-OD experiments} (Experiments~1, 2, 4-7): single learnable scalar parameter $\log \hat{Z} = \texttt{nn.Parameter}(0.0)$, optimized with a separate learning rate of $10^{-2}$.
\emph{Multi-OD experiment} (Experiment~3): a small MLP $\log Z_\psi(o, d)$ mapping concatenated OD one-hot vectors to a scalar, with hidden dimension 32 and ReLU activation.

\paragraph{Exact evaluation.}
Route probabilities are computed without sampling noise: for each enumerated path $r = (s_0, \ldots, s_T)$, we compute $P_{\mathrm{GFlowNet}}(r) = \prod_{t=0}^{T-1} \PF(s_{t+1}|s_t)$ directly from the policy network. This allows exact KL computation against the analytical target distribution.

\subsection{Per-Experiment Configuration}
\label{sec:appendix_per_exp}

\Cref{tab:hyperparams} lists the hyperparameters for each experiment. All use policy learning rate $10^{-3}$ and $\log Z$ learning rate $10^{-2}$, except the timing runs and the extended-budget runs (80{,}000 steps on the grid, 60{,}000 on Sioux Falls) of Experiment~1, which use the per-objective rates stated in the text. All experiments use the Adam optimizer, ReLU activations, and forward-only TB loss unless otherwise noted.

\begin{table}[width=.99\linewidth,cols=4,pos=h]\centering
\small
\caption{Training hyperparameters per experiment. ``Hidden'' is the MLP hidden dimension, ``Steps'' the maximum training steps, ``$\varepsilon$ end'' the final $\varepsilon$-greedy rate (all start at $0.3$), ``Batch'' trajectories per gradient step, and ``Seeds'' the number of independent random seeds.}
\label{tab:hyperparams}
\setlength{\tabcolsep}{3pt}
\resizebox{\linewidth}{!}{%
\begin{tabular}{@{}llrrrrl@{}}
\toprule
\textbf{Exp.} & \textbf{Network} & \textbf{Hidden} & \textbf{Steps} & \textbf{$\varepsilon$ end} & \textbf{Batch} & \textbf{Seeds} \\
\midrule
1 & Braess, $5{\times}5$ grid & 64 & 5{,}000 & 0.01 & 16 & 3 (42, 123, 7) \\
1 (obj.)  & Braess & 64 & 5{,}000 & 0.01 & 16 & 5 \\
1 (obj., $P_B$ arms) & Braess / $5{\times}5$ grid / Sioux Falls & 64 / 64 / 128 & 5{,}000 / 8{,}000 (80{,}000) / 6{,}000 (60{,}000) & 0.01 & 16 & 5 / 3 / 3 \\
1 (timing) & $5{\times}5$ grid / Sioux Falls & 64 / 128 & 8{,}000 / 6{,}000 & 0.01 & 16 & 1 (42) \\
1 (ext.) & $5{\times}5$ grid / Sioux Falls & 64 / 128 & 80{,}000 / 60{,}000 & 0.01 & 16 & 2 (DB) / 1 (FM) \\
2a & $5{\times}5$ grid & 64 & 5{,}000 & 0.05 & 16 & 3 \\
2b & $5{\times}5$ grid & 128 & 12{,}000 & 0.05 & 16 & 3 \\
2c & Sioux Falls & 128 & 6{,}000 & 0.05 & 32 & 3 (42, 123, 456) \\
2d & $n{\times}n$ grid, $n \leq 25$ & 128 & 4{,}000-40{,}000 (cap) & 0.05 & 256 & 3 (42, 123, 456) \\
3 & $5{\times}5$ 4-dir grid & 128 & 5{,}000 & 0.05 & 16 & 3 \\
4 & $5{\times}5$ grid & 64 & 3{,}000 / 5{,}000 / 12{,}000 & 0.05 & 16 & 10 \\
5 & $n{\times}n$ grid, $n \leq 20$ & 128 & 4{,}000-30{,}000 (cap; 6{,}000 at $3{\times}3$) & 0.05 & 256 & 3 (42, 123, 456) \\
6 & Sioux Falls & 128 & 6{,}000 & 0.05 & 32 & 3 (42, 123, 456) \\
7 (pipeline) & Sioux Falls & 128 & 6{,}000 & 0.05 & 32 & 3 (42, 123, 456) \\
8 & $5{\times}5$ grid & 128 & 6{,}000 (shared) / $3{\times}2{,}000$ (indep.) & 0.05 & 8 & 3 (42, 123, 7) \\
\bottomrule
\end{tabular}}
\end{table}

Experiment~2c appends the accumulated variance $S_t = \sum \sigma_a^2$ along the current route prefix, the exact sufficient statistic of the mean-standard-deviation objective, to the forward-policy input as a scalar feature. Experiment~8 conditions on driver type by feeding the scalar taste parameter $\theta_c$ to both the forward policy and the $\log Z$ head. Shared training uses one conditional model for 6{,}000 gradient steps round-robin across the three contexts, while independent training uses three unconditional models for 2{,}000 steps each, matching the total gradient-step budget.

\paragraph{Experiment 1 (objective comparison).}
The objective comparison sub-experiment trains three GFlowNet variants on the Braess network: Trajectory Balance (TB), Detailed Balance (DB), and Flow Matching (FM).
DB uses per-edge loss $\mathcal{L}_{\text{DB}} = (\log F(s) + \log P_F(s'|s) - \log R_{\text{edge}} - \log F(s') - \log P_B(s|s'))^2$ with per-node learnable log-flow parameters; FM uses per-node loss $\mathcal{L}_{\text{FM}} = (\log \sum F_{\text{in}} - \log \sum F_{\text{out}})^2$.
Both require explicit state flow parameters $\log F(s)$ (one per node), frozen at the destination.
Here $R_{\text{edge}}(s,s') = e^{-\theta c_{s \to s'}}$, $F_{\text{in}}(s) = \sum_{s' \to s} F(s') P_F(s|s')$ and $F_{\text{out}}(s) = F(s)$, so the FM loss contains no reward term and no boundary condition beyond $F(d) = 1$, and its zero-loss set is reward-independent. DB's backward policy is fixed, uniform over parents, $P_B(s|s') = 1/|\mathrm{pred}(s')|$, in the original comparison and the path-count policy $P_B(s|s') = N(s)/N(s')$, with $N(s)$ the number of origin-to-$s$ paths, in the fair comparison of \Cref{sec:exp_1}. The matched control trains TB with the uniform backward policy kept in its loss. These backward-policy arms use the protocol, seeds and learning rates of the corresponding TB and DB runs. On Braess they use 5 seeds, 5{,}000 steps and learning rate $10^{-3}$. On the $5 \times 5$ grid (seed 42) they use seeds 42, 123 and 456, 8{,}000 steps and $5 \times 10^{-3}$ (DB) or $10^{-2}$ (TB). On Sioux Falls OD $(5,21)$ they use the same seeds, 6{,}000 steps and $5 \times 10^{-3}$ (DB) or $10^{-3}$ (TB). The path-count DB arm additionally runs at the extended budgets of Appendix~\ref{sec:appendix_extended_db}, 80{,}000 steps on the grid and 60{,}000 on Sioux Falls. Hidden widths are 64, 64 and 128, the batch is 16, the $\log Z$ learning rate is $10\times$ the policy rate, $\varepsilon$ is annealed from $0.3$ to $0.01$, and evaluation is every 50 steps on Braess and every 100 otherwise. The learned-backward-policy demonstration of Appendix~\ref{sec:appendix_unidentified} replaces the fixed backward policy by a two-layer network over parents of the same hidden width and, for FM, adds the edge reward to the incoming flow, $F_{\text{in}}(s) = \sum_{s' \to s} F(s') P_F(s|s') R_{\text{edge}}(s',s)$.
The robustness checks reported in the main text use the same protocol with learning rates $\{10^{-3}, 5 \times 10^{-3}, 10^{-2}\}$ ($\log Z$ rate $10 \times$) and 3 seeds per rate: hidden width 64 with 8{,}000 steps on the $5 \times 5$ grid, and 128 with 6{,}000 steps on Sioux Falls OD $(5,21)$; the Braess learning-rate-capacity sweep additionally varies hidden width over $\{64, 128\}$.
The timing runs of \Cref{tab:objective_timing} and \Cref{fig:objective_timing} and the extended-budget runs of \Cref{fig:extended_db} use the best-performing rate of this sweep, $10^{-2}$ (TB), $5 \times 10^{-3}$ (DB), and $10^{-2}$ (FM) on the grid and $10^{-3}$ (TB), $5 \times 10^{-3}$ (DB), and $10^{-2}$ (FM) on Sioux Falls, with the $\log Z$ rate $10\times$ in each case, $\varepsilon$ annealed from $0.3$ to $0.01$, and batch 16, evaluated every $50$ steps at the standard budget and every $200$ steps in the extended-budget runs, except the Sioux Falls path-count arm, which keeps every $50$ steps. DB with the path-count backward policy is timed at the DB rate, on the grid at the standard budget (8{,}000 steps) and on Sioux Falls to the extended budget (60{,}000 steps). The extended-budget runs (80{,}000 steps on the grid, 60{,}000 on Sioux Falls, ten times the standard budget) use seeds 42 and 123 for DB, seed 42 for FM, and seeds 42, 123 and 456 for DB with the path-count backward policy.

\paragraph{Experiment 2a (turn penalties).}
The arrival direction $d_{\text{arr}} \in \{\textsc{start}, \textsc{right}, \textsc{down}\}$ is encoded as a 3-dimensional one-hot vector and concatenated to the policy input: $[\mathrm{onehot}(s); \mathrm{onehot}(\text{dest}); \mathrm{onehot}(d_{\text{arr}})]$.
The reward is $\Rew(\traj) = \exp(-\theta C_\traj - \lambda \cdot n_{\mathrm{turns}}(\traj))$ with $\lambda \in \{0, 1.0, 3.0\}$.
A turn is counted whenever the direction of consecutive links changes.

\paragraph{Experiment 2b (road-class diversity).}
Each edge is assigned a road class $\chi(e) \in \{0, 1, 2\}$ with probabilities $(0.5, 0.3, 0.2)$ (seed 42).
The policy input is extended with a bitmask of road classes seen so far (3 bits) and the previous edge's class (3-dimensional one-hot): $[\mathrm{onehot}(s); \mathrm{onehot}(\text{dest}); \mathrm{bitmask}; \mathrm{onehot}(\kappa_{\text{prev}})]$.
The reward is $\Rew(\traj) = \exp(-\theta C_\traj - \beta \cdot |\{\chi(e) : e \in \traj\}|)$ with $\beta \in \{0, 1.0, 2.0, 3.0\}$.

\paragraph{Experiment 3 (multi-OD).}
Four OD pairs on a 4-directional $5 \times 5$ grid with $\theta = 1$: $(0,0){\to}(4,4)$ (70 routes), $(0,0){\to}(2,2)$ (6 routes), $(0,2){\to}(4,4)$ (15 routes), $(2,0){\to}(4,4)$ (15 routes).
A single forward policy $P_F(s'|s, o, d)$ is conditioned on origin and destination via one-hot encoding.
The $\log Z$ estimator is an MLP: $\log Z_\psi(o, d) = \mathrm{MLP}([\mathrm{onehot}(o); \mathrm{onehot}(d)])$ with hidden dimension 32.
Training uses round-robin OD selection: each batch samples trajectories from one OD pair, cycling through all four.
Early stopping triggers when all OD pairs maintain $\mathrm{KL} < 10^{-6}$ for 5 consecutive evaluations.

\paragraph{Experiment 7 (IRL pipeline).}
Experiment~7 trains GFlowNets only in its closing-the-loop stage (Results~4, \Cref{tab:irl_pipeline}), with the Experiment~6 configuration of \Cref{tab:hyperparams}. Its remaining methods test the IRL cost recovery pipeline without a GFlowNet.
Three cost parameterizations are compared:
\begin{itemize}[nosep]
    \item \textbf{Feat-IRL(ff)} (1 parameter): $c(u,v) = w \cdot t^0_{uv} / \sigma_t$, where $\sigma_t$ is the standard deviation of free-flow times across links. Trained with LBFGS (convergence tolerance $10^{-7}$) and $\ell_2$ regularization with weight $10^{-3}$.
    \item \textbf{Feat-IRL(ff,cap)} (2 parameters): $c(u,v) = w_1 \cdot t^0_{uv}/\sigma_t + w_2 \cdot \mathrm{cap}_{uv}/\sigma_c$. Same optimizer and regularization.
    \item \textbf{Neural-IRL} (105 parameters): $c(u,v) = \mathrm{MLP}([t^0_{uv}/\sigma_t;\; \mathrm{cap}_{uv}/\sigma_c])$ with architecture 2-8-8-1 (ReLU hidden, Softplus output). Trained with Adam, cosine annealing ($\eta_0 = 3 \times 10^{-3} \to \eta_{\min} = 10^{-5}$ over 500 steps), and $\ell_2$ regularization with weight $10^{-4}$.
\end{itemize}
All parameterizations use the MaxEnt IRL objective~\citep{ziebart2008maximum}: $\mathcal{L}(\phi) = -\mathbb{E}_{\text{data}}[\log R_\phi(\traj)] + \log Z(\phi)$, where $Z(\phi) = \sum_r \exp(-\theta \sum_{e \in r} c_\phi(e))$ is computed by exact path enumeration.
Features are divided by their standard deviation (without centering) to preserve the additive path-cost structure: $c(r) = \sum_{e \in r} c_\phi(e)$.
For each sample size $N \in \{50, 200, 1000\}$ and 3 seeds, $N$ trajectories per OD pair are drawn from the ground-truth logit distribution.
The \textbf{empirical baseline} estimates route probabilities as $\hat{P}(r) = (\text{count}(r) + \epsilon) / (N + \epsilon |\mathcal{R}_w|)$ with $\epsilon = 10^{-10}$.

\subsection{Baseline Implementations}
\label{sec:appendix_baselines}

All baselines compute exact route distributions on finite DAGs. Implementations are validated by confirming pairwise $\mathrm{KL} = 0$ (to machine precision) among the equivalent methods (Exact Logit, Soft VI, Recursive Logit, MaxEnt RL).

\paragraph{Exact Logit.}
All simple paths from origin to destination are enumerated via depth-first search on the DAG. For each path $r$, $\log R(r) = -\theta \sum_{a \in r} c_a$. The partition function is $\log Z = \mathrm{logsumexp}(\{\log R(r)\}_{r \in \mathcal{R}_w})$. Route probabilities: $P(r) = \exp(\log R(r) - \log Z)$.

\paragraph{Soft Value Iteration.}
Backward induction on the DAG in reverse topological order (Kahn's algorithm). Terminal value $V(d) = 0$; for each non-terminal node: $V(s) = \log \sum_{a \in \mathcal{A}(s)} \exp(-\theta \cdot c_{s \to s'_a} + V(s'_a))$. Transition probabilities: $\pi(s'|s) = \exp(-\theta \cdot c_{s \to s'} + V(s') - V(s))$. Computes in $O(|N| + |A|)$ on a DAG (single pass). This is the MaxEnt RL solution under the identification $\gamma = \alpha = 1$, $r(s,a) = -\theta \cdot c_a$.

\paragraph{Recursive Logit.}
Mathematically identical to Soft VI under the transportation naming convention: the ``inclusive value'' $IV(s) \equiv V(s)$ and link choice probability $P(a|s)$ are computed by the same backward recursion. We implement it separately to verify the three-way equivalence of Corollary~\ref{thm:threeway}.

\paragraph{MaxEnt RL (iterative Bellman).}
Synchronous soft Bellman backups on the full state space (does not exploit DAG structure): initialize $V(s) = 0$, iterate $V_{\text{new}}(s) = \log \sum_a \exp(-\theta c_a + V(s'_a))$ until $\|V_{\text{new}} - V\|_\infty < 10^{-12}$ (maximum 1{,}000 iterations). Converges to the same fixed point as Soft VI but via iteration rather than single-pass backward induction.

\paragraph{Path-Size Logit (PSL).}
Following \citet{benakiva1999discrete}, the PSL correction factor for route $r$ is:
$\mathrm{PS}(r) = \sum_{a \in r} \frac{c_a}{C_r} \cdot \frac{1}{|\{r' \in \mathcal{R}_w : a \in r'\}|},$
where $C_r = \sum_{a \in r} c_a$ is the route cost and the denominator counts how many routes share link $a$.
Route probability: $P_{\mathrm{PSL}}(r) \propto \exp(-\theta C_r + \beta \ln \mathrm{PS}(r))$ with $\beta = 1$.

\paragraph{C-Logit.}
Following \citet{cascetta1996modified}, the commonality factor for route $r$ is:
$\mathrm{CF}(r) = \ln \sum_{r' \in \mathcal{R}_w} \left[\frac{L(r, r')}{\sqrt{C_r \cdot C_{r'}}}\right]^\gamma,$
where $L(r, r') = \sum_{a \in r \cap r'} c_a$ is the shared link cost and $\gamma = 2$.
Route probability: $P_{\mathrm{CL}}(r) \propto \exp(-\theta C_r - \beta \cdot \mathrm{CF}(r))$ with $\beta = 1$.

\paragraph{Recursive Logit with link-pair conditioning.}
For Experiment~2a, the state is augmented to $(s, k)$ where $k$ is the incoming link (or a \textsc{start} token at the origin).
The instantaneous utility becomes $v(s' \mid s, k) = -\theta \cdot c_{s \to s'} - \lambda \cdot \mathbf{1}[\text{direction}(k \to s) \neq \text{direction}(s \to s')]$, and inclusive values $IV(s, k)$ are computed by backward induction on the augmented DAG.
This exactly captures pairwise (turn penalty) non-additivity.

\subsection{Extended-Budget Convergence of DB and FM}
\label{sec:appendix_extended_db}

To test whether the DB and FM plateaus reported in Experiment~1 are artifacts of the iteration budget, we reran the best-tuned DB and FM configurations from the learning-rate sweep at an extended budget of 80{,}000 steps on the $5 \times 5$ grid and 60{,}000 steps on Sioux Falls OD $(5,21)$, with two seeds per network for DB and one for FM, and reran the path-count DB arm of Experiment~1 at the same budgets with seeds 42, 123 and 456. The extended budget (80{,}000 and 60{,}000 steps) confirms the fixed-point reading of \Cref{sec:bg_gflownet}. On the grid, the DB KL divergence averaged over the last 10\% of iterations is $0.215$, against $0.2149$ at the standard budget (8{,}000 steps) and $0.2150$ for the closed-form fixed point of the uniform backward policy (TB reference: the numerical floor, $\mathrm{KL} < 10^{-7}$, reached within the standard budget, \Cref{tab:objective_timing}). On Sioux Falls, DB moves from $0.248$ at the standard budget (6{,}000 steps) to $0.438$ at the extended budget (60{,}000 steps), which is the closed-form value of $0.4387$. The run at the standard budget (6{,}000 steps) had not yet reached its fixed point. FM stays at $1.35$ (grid) and $3.62$ (Sioux Falls), with no reward term in its loss. Neither DB with the uniform policy nor FM reaches $\mathrm{KL} < 10^{-2}$ at either budget, nor can they with these backward policies and boundary conditions. DB with the path-count policy passes $\mathrm{KL} < 10^{-4}$ on the grid at 5{,}500 to 5{,}600 steps and $10^{-7}$ at 7{,}000 to 7{,}800, inside the standard budget (8{,}000 steps). On Sioux Falls it passes $10^{-4}$ at 8{,}300 steps and $10^{-7}$ at 9{,}400 to 10{,}300, past the standard budget (6{,}000 steps). These crossings are the ranges over the three extended-budget seeds; the single timing run of \Cref{tab:objective_timing} crosses $10^{-4}$ at 5{,}950 steps on the grid and 8{,}250 on Sioux Falls. From there the KL divergence holds a median below $3 \times 10^{-7}$ on both networks, with excursions above $10^{-4}$ at about 3\% of the grid evaluations and 9\% of the Sioux Falls evaluations. The excursions last one to four evaluations and reach $1.5 \times 10^{-3}$ and $8.2 \times 10^{-3}$, so a single final value is a draw from that band (grid $< 10^{-7}$, $3.7 \times 10^{-7}$ and $5.4 \times 10^{-6}$, Sioux Falls $< 10^{-7}$, $4.0 \times 10^{-7}$ and $2.4 \times 10^{-5}$).

\begin{figure}[width=.99\linewidth,cols=4,pos=t]
\centering
\begin{subfigure}[b]{0.48\textwidth}
    \centering
    \includegraphics[width=\textwidth]{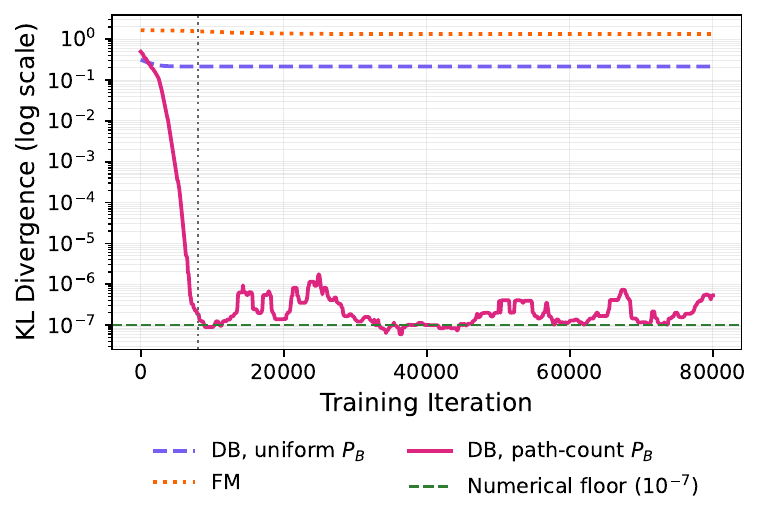}
    \caption{$5 \times 5$ grid: KL divergence}
    \label{fig:extended_db_a}
\end{subfigure}
\hfill
\begin{subfigure}[b]{0.48\textwidth}
    \centering
    \includegraphics[width=\textwidth]{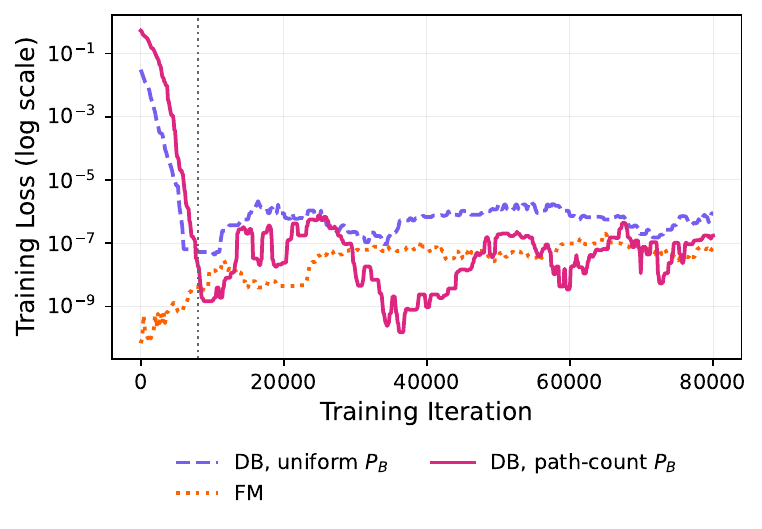}
    \caption{$5 \times 5$ grid: training loss}
    \label{fig:extended_db_b}
\end{subfigure}
\\[1ex]
\begin{subfigure}[b]{0.48\textwidth}
    \centering
    \includegraphics[width=\textwidth]{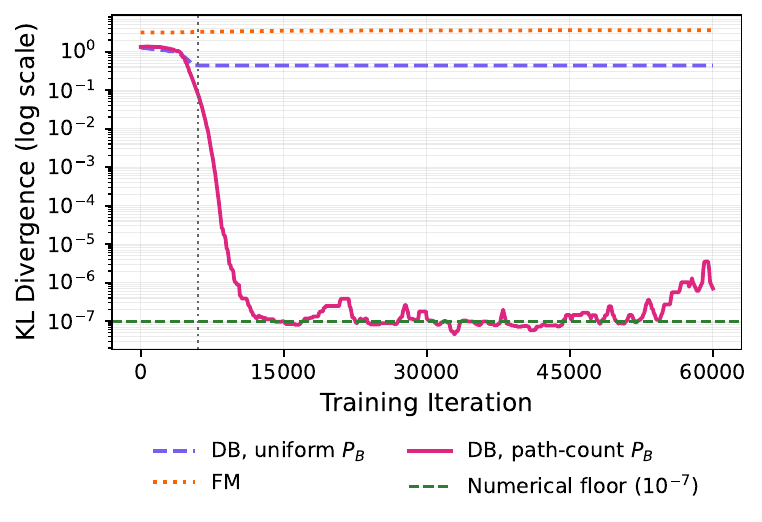}
    \caption{Sioux Falls $(5,21)$: KL divergence}
    \label{fig:extended_db_c}
\end{subfigure}
\hfill
\begin{subfigure}[b]{0.48\textwidth}
    \centering
    \includegraphics[width=\textwidth]{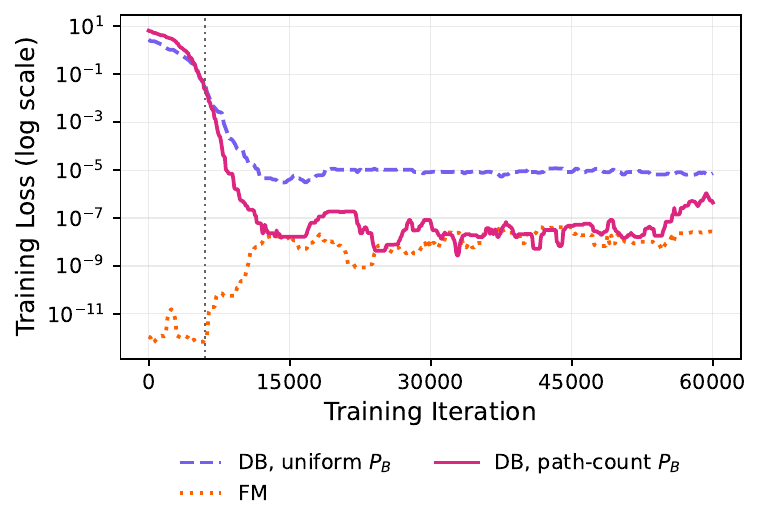}
    \caption{Sioux Falls $(5,21)$: training loss}
    \label{fig:extended_db_d}
\end{subfigure}
\caption{\textbf{Extended-budget convergence of the best-tuned DB and FM configurations, with DB under the path-count backward policy.} Training loss (each objective's own residual) and KL divergence from the exact logit distribution on the $5 \times 5$ grid (80{,}000 steps) and Sioux Falls OD $(5,21)$ (60{,}000 steps). Each curve is the median over seeds, two for DB with the uniform backward policy, one for FM and three for the path-count arm, and the loss curves are smoothed by a rolling median over 51 evaluations. The vertical dotted line marks the standard budget (8{,}000 and 6{,}000 steps). The dashed horizontal line marks the numerical floor of the exact evaluator ($10^{-7}$), which TB reaches within the standard budget on both networks (\Cref{tab:objective_timing}).}
\label{fig:extended_db}
\end{figure}

\Cref{fig:extended_db} plots training loss and KL divergence separately. The DB training loss falls by more than four orders of magnitude while the KL divergence settles, so the run has converged, to the fixed point that the uniform backward policy determines rather than to the target. For the path-count arm the loss and the KL divergence fall together, so the gap between the uniform and the path-count DB curves is the backward policy. These extended runs were executed in parallel and are used only for plateau verification, never for timing. The wall-clock measurements of \Cref{tab:objective_timing} come exclusively from the strictly sequential timing phase described there.

\subsection{Zero Loss Away from the Target: DB with a Learned Backward Policy}
\label{sec:appendix_unidentified}

\begin{figure}[width=.99\linewidth,cols=4,pos=t]
\centering
\begin{subfigure}[b]{0.48\textwidth}
    \centering
    \includegraphics[width=\textwidth]{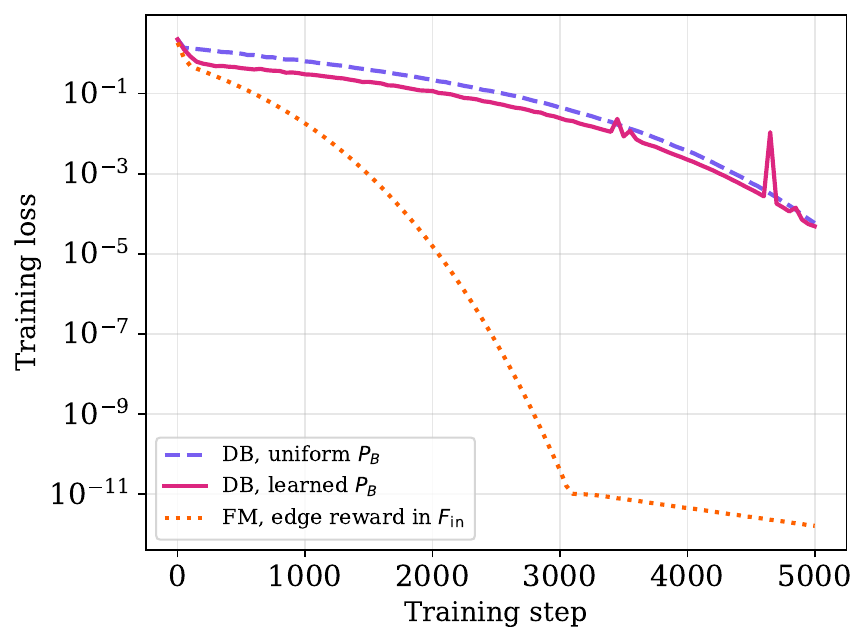}
    \caption{Training loss}
    \label{fig:unidentified_loss}
\end{subfigure}
\hfill
\begin{subfigure}[b]{0.48\textwidth}
    \centering
    \includegraphics[width=\textwidth]{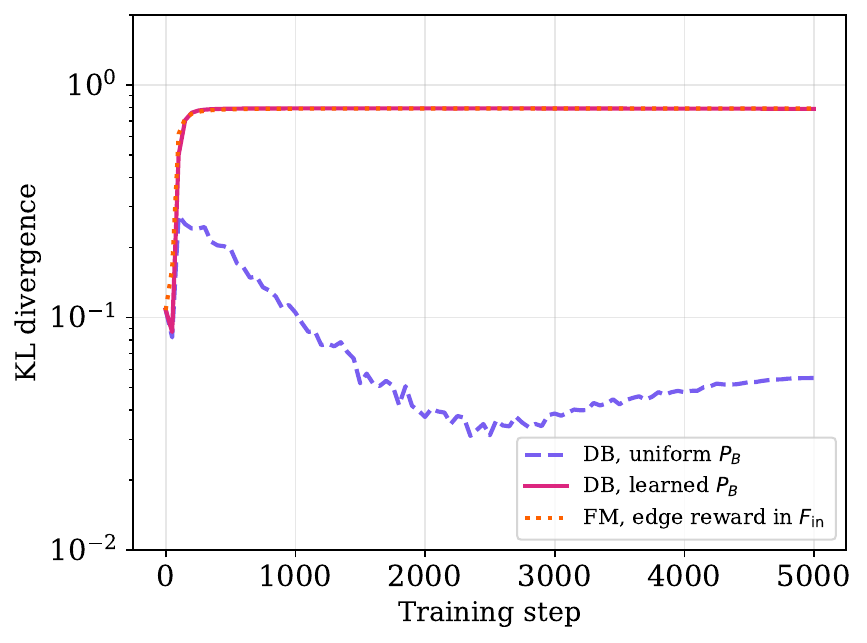}
    \caption{KL divergence}
    \label{fig:unidentified_kl}
\end{subfigure}
\caption{\textbf{Zero loss away from the target on the Braess network.} DB with a learned backward policy and FM with the edge reward in its incoming flow, mean of 5 seeds, next to DB with the uniform backward policy. (a)~Training loss, each objective's own residual. (b)~KL divergence from the exact logit distribution, floored at $10^{-8}$ for display.}
\label{fig:unidentified}
\end{figure}

On the sequential construction any forward policy admits a backward policy and a state flow that satisfy the DB condition on every edge, and likewise satisfies the FM condition once the edge reward is folded into the incoming flow. \Cref{fig:unidentified} shows the consequence in training. With the backward policy a two-layer network over parents, DB on Braess reaches a loss of $4.9 \times 10^{-5}$ at $\mathrm{KL} = 0.790$ on all five seeds (range $0.788$ to $0.792$), and FM with the edge reward in its incoming flow reaches a loss of $1.6 \times 10^{-12}$ at $\mathrm{KL} = 0.792$ (range $0.789$ to $0.794$). On the $5 \times 5$ grid the corresponding values are $0.801$ and $2.51$ (3 seeds). Both objectives are satisfied to numerical precision at policies far from the target, and the policy they settle on is set by the initialization and the optimizer rather than by the reward. DB with the uniform backward policy, shown for reference, converges to the closed-form fixed point of Experiment~1. The protocol is that of Appendix~\ref{sec:appendix_per_exp}.

\subsection{Stopping-Rule Comparison}
\label{sec:appendix_stopping}

This section supports the stopping rule of Experiment~4 (\Cref{sec:exp_6}). Unless stated otherwise,
counts are over the $110$ plain-TB runs at the $12{,}000$-step horizon (eleven values of $\theta$, ten seeds
each). Every rule considered is causal: the decision at evaluation $i$ uses the run's history up to $i$ only,
so it can be applied while training rather than selected afterwards. We separate \emph{oracle} rules, which
read the exact KL and therefore require the enumerated route set, from \emph{deployable} rules, which read
only quantities the trainer already computes and could be applied on a network where exact KL is
unavailable.

\paragraph{Rule families.}
Training to the horizon gives $92$ of $110$ reliable runs. Every threshold rule, oracle and deployable
alike, gives $110$ of $110$. The deployable rules do not pay for their lack of ground truth: stopping when
the TB loss has been below $10^{-5}$ for three consecutive evaluations gives a median final KL below the
numerical floor and a worst seed of $9.9 \times 10^{-7}$, two orders of magnitude better than the
oracle rule's worst seed, because a loss threshold is conservative and stops slightly after the KL first
crosses. The relative-improvement plateau rules that are standard in the early-stopping literature~\citep{morgan1990generalization, prechelt1998early, goodfellow2016deep} give only
$87$ and $91$ of $110$, the first leaving a worst seed of $1.3 \times 10^{1}$, because a curve that has been
at exact zero for thousands of steps has no remaining improvement to measure.

\paragraph{Robustness to the threshold.}
The choice of threshold is not doing the work. Every threshold from $10^{-4}$ to $10^{-8}$, at every
persistence from $1$ to $10$ evaluations, gives $110$ of $110$; only a threshold as loose as $10^{-2}$
degrades. We fix $\tau = 10^{-5}$ with three evaluations' persistence, inside that plateau. The
persistence guard is there because the logged loss is a single batch of $16$ trajectories and is therefore
noisy.

\paragraph{One-sided evidence.}
Across all $330$ plain-TB runs behind \Cref{fig:v9_kl_theta} (every $\theta$ at each of the
$3{,}000$-, $5{,}000$- and $12{,}000$-step budgets), the rule fired on $213$, and every one of those met
the $\mathrm{KL} < 10^{-4}$ criterion: no run in the grid passed the rule and then turned out to be unreliable.
It errs in the safe direction instead, declining $117$ runs of which $26$ would in fact have passed. A
decline therefore means that the horizon was too short to establish convergence under this conservative rule,
not that the returned distribution is inaccurate. This is evidence from the present grid, not a guarantee for
untested networks.



\end{document}